\pdfoutput=1
\RequirePackage{fix-cm}
\documentclass{article}

\PassOptionsToPackage{numbers}{natbib}
\usepackage[final]{neurips_2025}

\usepackage[utf8]{inputenc} %
\usepackage[T1]{fontenc}    %
\AtBeginDocument{\DeclareFontShape{T1}{cmtt}{b}{n}{<->ssub*cmtt/m/n}{}}
\usepackage{hyperref}       %
\usepackage{url}            %
\usepackage{booktabs}       %
\usepackage{amsfonts}       %
\usepackage{amsmath}
\usepackage{nicefrac}       %
\usepackage{microtype}      %
\usepackage{xcolor}         %
\usepackage{algorithm}
\usepackage{algorithmic}
\usepackage{enumitem}
\usepackage{subcaption}
\usepackage{placeins}
\usepackage{needspace}
\usepackage{tabularx}
\usepackage{graphicx}
\usepackage{listings}
\usepackage{cleveref}
\usepackage{tikz}
\usepackage{pgfplots}
\pgfplotsset{compat=1.18}
\usetikzlibrary{arrows.meta}
\definecolor{piink}{HTML}{111111}
\definecolor{piseries}{HTML}{474747}
\definecolor{pimuted}{HTML}{636363}
\definecolor{pihair}{HTML}{C9C9C9}
\definecolor{piraised}{HTML}{F3F3F3}
\definecolor{piaccent}{HTML}{FF6B1A}
\definecolor{piinfra}{HTML}{4A9EFF}
\colorlet{pibar}{piseries!45}
\colorlet{piaccentink}{piaccent!65!black} %
\let\PIsavedttdefault\ttdefault
\ifdefined\pdftexversion
  \usepackage{plex-mono}
  \newcommand{\PIseries}{medium}
  \newcommand{\picaps}[1]{\textls[120]{\MakeUppercase{#1}}}
\else
  \usepackage[textmd]{plex-mono}
  \newcommand{\PIseries}{m}
  \newcommand{\picaps}[1]{\MakeUppercase{#1}}
\fi
\edef\PIfamily{\ttdefault}
\let\ttdefault\PIsavedttdefault
\newcommand{\pifont}{\fontfamily{\PIfamily}\fontseries{\PIseries}\selectfont}
\newcommand{\piplotfont}{\pifont\fontsize{6.6}{8}\selectfont}
\tikzset{
  pi/.style={x=1pt,y=1pt,text=piink,
    font=\piplotfont,
    every node/.style={inner sep=0pt}},
  pi box/.style={draw=pihair,line width=.5pt},
  pi raised/.style={fill=piraised,draw=none},
  pi accent/.style={fill=piaccent,draw=none},
  pi infra/.style={draw=piinfra,fill=piinfra!10,line width=.6pt},
  pi off/.style={draw=pihair,line width=.5pt,dash pattern=on 1pt off 1.5pt},
  pi name/.style={font=\pifont\fontseries{b}\fontsize{7}{8.4}\selectfont,text height=5pt,text depth=1.4pt},
  pi desc/.style={font=\pifont\fontsize{6}{7.2}\selectfont,text=pimuted,text height=4.4pt,text depth=1.2pt},
  pi caps/.style={font=\pifont\fontsize{5.6}{6.8}\selectfont,text=pimuted,text height=4pt,text depth=1pt},
  pi label/.style={font=\pifont\fontsize{6}{7.2}\selectfont,text=piseries},
  pi arrow/.style={-{Straight Barb[length=3pt,width=3.6pt]},line width=.6pt,draw=piseries},
  pi both/.style={{Straight Barb[length=3pt,width=3.6pt]}-{Straight Barb[length=3pt,width=3.6pt]},line width=.6pt,draw=piseries},
  pi mark/.style={rectangle,fill=piink,minimum size=3.4pt},
  pi step/.style={fill=piink,text=white,minimum size=6.6pt,
    font=\pifont\fontseries{b}\fontsize{5.4}{6}\selectfont},
  pi compact/.style={pi,pi name/.append style={font=\pifont\fontseries{b}\fontsize{6.6}{7.8}\selectfont}},
}

\tikzset{
  pi panel/.style={font=\pifont\fontseries{b}\fontsize{7.6}{9}\selectfont,text=piink,inner sep=0pt,text height=5.6pt,text depth=1.6pt},
  pi tick/.style={font=\piplotfont,text=pimuted,inner sep=1pt},
  pi rule/.style={draw=piseries!65,line width=.45pt},
  pi curve/.style={line width=1pt,line join=round},
  pi frontier/.style={draw=pimuted,line width=.8pt,dash pattern=on 3pt off 2pt},
  pi point/.style={circle,inner sep=0pt,minimum size=5.4pt,fill=piseries,draw=white,line width=.6pt},
  pi focus/.style={pi point,rectangle,rotate=45,fill=piaccent,minimum size=6pt},
}
\pgfplotsset{
  pi axis/.style={
    scale only axis,axis lines=left,axis line style={pi rule,-},
    tick style={pi rule},tick align=outside,major tick length=2pt,minor tick length=0pt,
    tick label style={pi tick},label style={pi tick},xlabel style={yshift=-2pt},
    every axis title/.style={pi panel,at={(0,1)},anchor=south west,yshift=6pt},
    scaled ticks=false,/pgf/number format/1000 sep={},
    /pgf/number format/assume math mode=true,
    clip mode=individual,
  },
}

\usepackage{amssymb}
\AddToHook{cmd/section/before}{\FloatBarrier\Needspace{13\baselineskip}}
\AddToHook{cmd/subsection/before}{\FloatBarrier\Needspace{10\baselineskip}}
\AddToHook{cmd/subsubsection/before}{\FloatBarrier}
\definecolor{tagstruct}{HTML}{B03A2E}
\definecolor{tagchan}{HTML}{1F5FAD}
\definecolor{tagfield}{HTML}{4E7A27}
\lstdefinestyle{int4}{breakatwhitespace=false,columns=fullflexible,keepspaces=true,escapeinside={(*}{*)},literate=
  {<|begin_of_sentence|>}{{\textcolor{tagstruct}{<|begin\_of\_sentence|>}}}{21}
  {</|environment|>}{{\textcolor{tagstruct}{</|environment|>}}}{16}
  {<|environment|>}{{\textcolor{tagstruct}{<|environment|>}}}{15}
  {<|return|>}{{\textcolor{tagstruct}{<|return|>}}}{10}
  {</|system|>}{{\textcolor{tagchan}{</|system|>}}}{11}
  {<|system|>}{{\textcolor{tagchan}{<|system|>}}}{10}
  {</|user|>}{{\textcolor{tagchan}{</|user|>}}}{9}
  {<|user|>}{{\textcolor{tagchan}{<|user|>}}}{8}
  {</|tool|>}{{\textcolor{tagchan}{</|tool|>}}}{9}
  {<|tool|>}{{\textcolor{tagchan}{<|tool|>}}}{8}
  {</|name|>}{{\textcolor{tagfield}{</|name|>}}}{9}
  {<|name|>}{{\textcolor{tagfield}{<|name|>}}}{8}
  {</|content|>}{{\textcolor{tagfield}{</|content|>}}}{12}
  {<|content|>}{{\textcolor{tagfield}{<|content|>}}}{11}
  {</|metadata|>}{{\textcolor{tagfield}{</|metadata|>}}}{13}
  {<|metadata|>}{{\textcolor{tagfield}{<|metadata|>}}}{12}
  {</|arg|>}{{\textcolor{tagfield}{</|arg|>}}}{8}
  {<|arg|>}{{\textcolor{tagfield}{<|arg|>}}}{7}
}

\usepackage{makecell}

\definecolor{ggreen}{HTML}{68DB7C}
\definecolor{oorange}{HTML}{FFA94D}
\definecolor{bblue}{HTML}{4DABF7}

\newcommand{\INTELLECT}{\textsc{INTELLECT-4}}

\newcommand{\pirepo}[2]{\texorpdfstring{\href{https://github.com/PrimeIntellect-ai/#1}{\texttt{#2}}}{#2}}
\newcommand{\primerl}{\pirepo{prime-rl}{prime-rl}}
\newcommand{\verifiers}{\pirepo{verifiers}{verifiers}}
\newcommand{\renderers}{\pirepo{renderers}{renderers}}
\newcommand{\nanorlm}{\pirepo{nano-rlm}{nano-rlm}}

\newcommand{\primeagent}{\texorpdfstring{\href{https://github.com/PrimeIntellect-ai/prime-agent}{Prime Agent}}{Prime Agent}}
\DeclareRobustCommand{\ctag}[1]{\ifcsname int4tag@\detokenize{#1}\endcsname\textcolor{\csname int4tag@\detokenize{#1}\endcsname}{\texttt{<\textbar #1\textbar>}}\else\texttt{<\textbar #1\textbar>}\fi}
\expandafter\def\csname int4tag@environment\endcsname{tagstruct}
\expandafter\def\csname int4tag@return\endcsname{tagstruct}
\expandafter\def\csname int4tag@system\endcsname{tagchan}
\expandafter\def\csname int4tag@user\endcsname{tagchan}
\expandafter\def\csname int4tag@tool\endcsname{tagchan}
\expandafter\def\csname int4tag@name\endcsname{tagfield}
\expandafter\def\csname int4tag@content\endcsname{tagfield}
\expandafter\def\csname int4tag@metadata\endcsname{tagfield}
\expandafter\def\csname int4tag@arg\endcsname{tagfield}
\expandafter\def\csname int4tag@\detokenize{begin\_of\_sentence}\endcsname{tagstruct}
\expandafter\def\csname int4tag@\detokenize{end\_of\_sentence}\endcsname{tagstruct}

\title{\INTELLECT: Technical Report}
\author{Prime Intellect}

\begin{document}

\vspace*{-10pt}
{\centering\hspace{0.32cm}\includegraphics[width=0.12\textwidth]{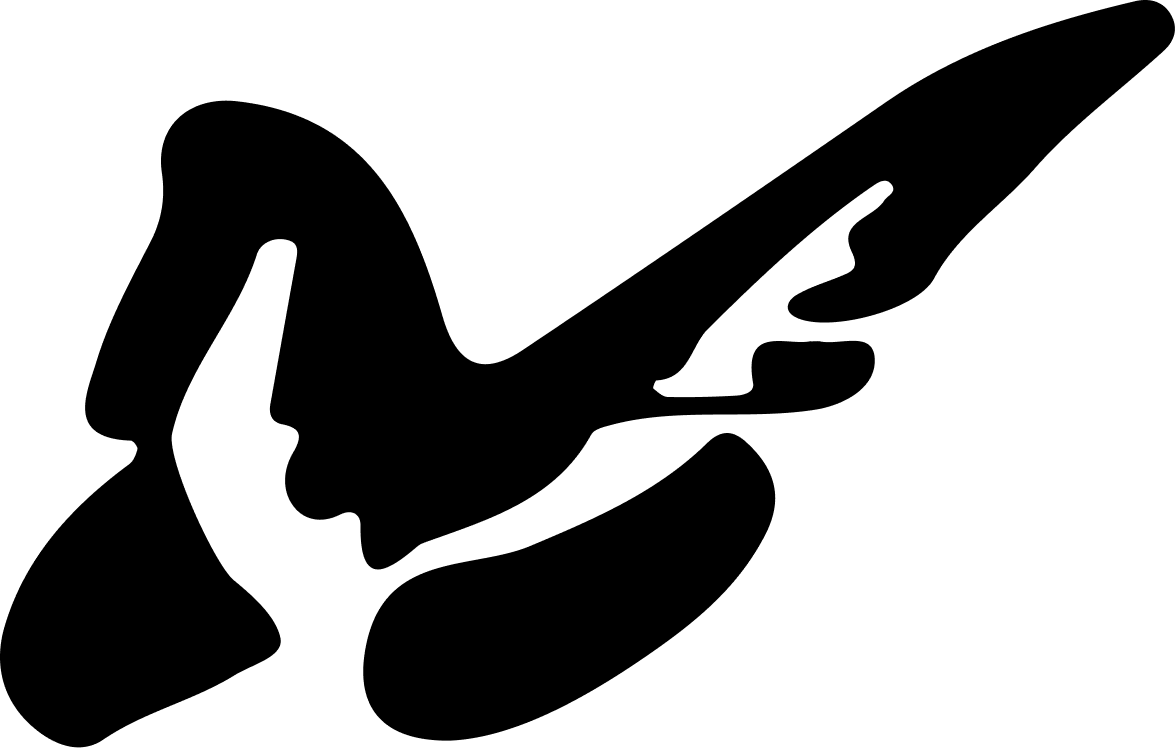}\par}
\vspace{4pt}

\maketitle
\vspace{-8pt}

\begin{abstract}
How well open-weight models handle long-running agentic work depends on co-designing post-training data, environments, agent harnesses, and reinforcement learning (RL) infrastructure. We present \INTELLECT, a 284B-parameter Mixture-of-Experts model post-trained from DeepSeek-V4-Flash-Base on a single unified stack spanning data generation, supervised fine-tuning, asynchronous RL (1{,}130 steps, 9.5 days on 456 B200 GPUs), and evaluation. We open-source the model weights on \href{https://huggingface.co/PrimeIntellect/INTELLECT-4}{Hugging Face} alongside the core stack: \primerl, \verifiers, and \primeagent. We train \INTELLECT\ in \primeagent, so it operates natively as a recursive language model (RLM): writing Python in a persistent kernel, calling tools from code, compacting context beyond the context window, and delegating subtasks to sub-agents. Across 14 agentic benchmarks covering coding, knowledge work, and frontier environments, \INTELLECT\ outperforms DeepSeek-V4-Flash-0731 (post-trained from the same base model) on 13 of 14 suites, ranks first overall and on seven individual suites among six evaluated open-weight models, and defines the overall score-versus-inference-cost Pareto frontier. In cross-harness evaluations holding \INTELLECT\ weights fixed, model-harness co-training pays off directly: running natively as an RLM inside \primeagent\ places \INTELLECT\ at the top of the pass-rate versus cost frontier over external harnesses.
\end{abstract}

\vspace{6pt}
\begin{figure}[!ht]
\centering
\begin{tikzpicture}[
  score/.style={font=\piplotfont,text=piseries,inner sep=0pt,align=center},
  selected/.style={font=\piplotfont\bfseries,text=piaccentink},
  leg/.style={font=\pifont\fontsize{5.6}{6.8}\selectfont,text=piseries,inner sep=0pt},
]
  \pgfplotsset{benchmark axis/.style={pi axis,width=104pt,height=128pt,
    yticklabel={\pgfmathprintnumber{\tick}\%},clip=false}}
  \newcommand{\evalpoint}[6][pi point]{%
    \node[#1] (#2) at (axis cs:#3,#4) {};
    \node[score,#6] at (#2.center) {#5\\\pgfmathprintnumber[fixed,fixed zerofill,precision=1]{#4}\%};}

  \begin{axis}[benchmark axis,name=overall,title={Overall},
    xmin=0.55,xmax=1.82,xtick={0.6,1.0,1.4,1.8},xticklabels={0.6,1.0,1.4,1.8},
    ymin=39,ymax=57,ytick={40,45,50,55},ylabel={Mean benchmark score}]
    \evalpoint[pi focus]{ours}{0.841357}{54.3228}{INTELLECT-4}{selected,above=5pt,xshift=4pt}
    \evalpoint{glm}{1.025757}{49.3410}{GLM-5.3F}{right=5pt,align=left,yshift=4pt}
    \evalpoint{ds}{0.752170}{47.9941}{DS-V4}{right=5pt,align=left,yshift=-3pt}
    \evalpoint{small}{1.617611}{53.9705}{Inkling 2S}{above=5pt,xshift=-7pt}
    \evalpoint{mini}{0.708392}{40.8968}{Inkling 2M}{right=5pt,align=left}
    \evalpoint{beam}{0.922972}{45.3193}{Beam 1.0}{right=5pt,align=left,yshift=-2pt}
    \draw[pi frontier] (mini) -- (ds) (ds) -- (ours);
  \end{axis}
  \begin{axis}[benchmark axis,name=coding,title={Coding},
    at={(overall.south east)},anchor=south west,xshift=25pt,
    xmin=0.8,xmax=5.9,xtick={1,2,3,4,5},xticklabels={1,2,3,4,5},
    ymin=29,ymax=48,ytick={30,35,40,45},
    xlabel={Theoretical inference cost per episode}]
    \evalpoint[pi focus]{ours}{1.758604}{43.1900}{INTELLECT-4}{selected,above=5pt,xshift=6pt}
    \evalpoint{glm}{3.661885}{45.0320}{GLM-5.3F}{above=5pt,xshift=6pt}
    \evalpoint{ds}{1.433886}{37.7540}{DS-V4}{right=5pt,align=left}
    \evalpoint{small}{5.367682}{45.8080}{Inkling 2S}{below=9pt,xshift=-10pt,align=right}
    \evalpoint{mini}{1.891225}{31.0480}{Inkling 2M}{right=5pt,align=left}
    \evalpoint{beam}{1.248234}{34.5940}{Beam 1.0}{right=5pt,align=left}
    \draw[pi frontier] (beam) -- (ds) (ds) -- (ours) (ours) -- (glm) (glm) -- (small);
  \end{axis}
  \begin{axis}[benchmark axis,name=knowledge,title={Knowledge Work},
    at={(coding.south east)},anchor=south west,xshift=25pt,
    xmin=0.18,xmax=0.70,xtick={0.2,0.35,0.5,0.65},xticklabels={0.2,0.35,0.5,0.65},
    ymin=47,ymax=65,ytick={50,55,60,65}]
    \evalpoint[pi focus]{ours}{0.402786}{62.0286}{INTELLECT-4}{selected,above=5pt}
    \evalpoint{glm}{0.357142}{54.5286}{GLM-5.3F}{right=5pt,align=left,yshift=-4pt}
    \evalpoint{ds}{0.401893}{56.5571}{DS-V4}{right=5pt,align=left,yshift=4pt}
    \evalpoint{small}{0.620970}{59.8143}{Inkling 2S}{above=5pt,xshift=-5pt}
    \evalpoint{mini}{0.237171}{48.6000}{Inkling 2M}{right=5pt,align=left}
    \evalpoint{beam}{0.536020}{50.0571}{Beam 1.0}{above=5pt,xshift=6pt}
    \draw[pi frontier] (mini) -- (glm) (glm) -- (ds) (ds) -- (ours);
  \end{axis}

  \node[leg,anchor=south] at ([xshift=-10pt,yshift=24pt]coding.north) {%
    \tikz[baseline=-1.7pt]{\node[pi focus,minimum size=4.6pt]{};}\hspace{3pt}%
    {\bfseries\color{piaccentink}INTELLECT-4}\hspace{7pt}%
    \tikz[baseline=-1.7pt]{\node[pi point,minimum size=4.4pt]{};}\hspace{3pt}%
    DeepSeek-V4-Flash-0731\hspace{1.8pt}\textperiodcentered\hspace{1.8pt}GLM-5.3 Flash\hspace{1.8pt}\textperiodcentered\hspace{1.8pt}Inkling 2 Small\hspace{1.8pt}\textperiodcentered\hspace{1.8pt}Inkling 2 Mini\hspace{1.8pt}\textperiodcentered\hspace{1.8pt}Beam 1.0\hspace{7pt}%
    \tikz[baseline=-1.7pt]{\draw[pi frontier] (0,0) -- (10pt,0);}\hspace{3pt}%
    Pareto};
\end{tikzpicture}
\caption{\textbf{Mean benchmark score versus theoretical per-episode inference cost.} Unweighted mean score from \Cref{tab:benchmarks} against architecture-based episode cost $(0.25\,N_{\text{in}} + N_{\text{out}})\times P_{\text{active}} \times \alpha$ (geometric mean across full-token suites; \Cref{subsec:eval-setup}); dashed curves trace the Pareto frontier.}
\label{fig:benchmarks-pareto}
\end{figure}
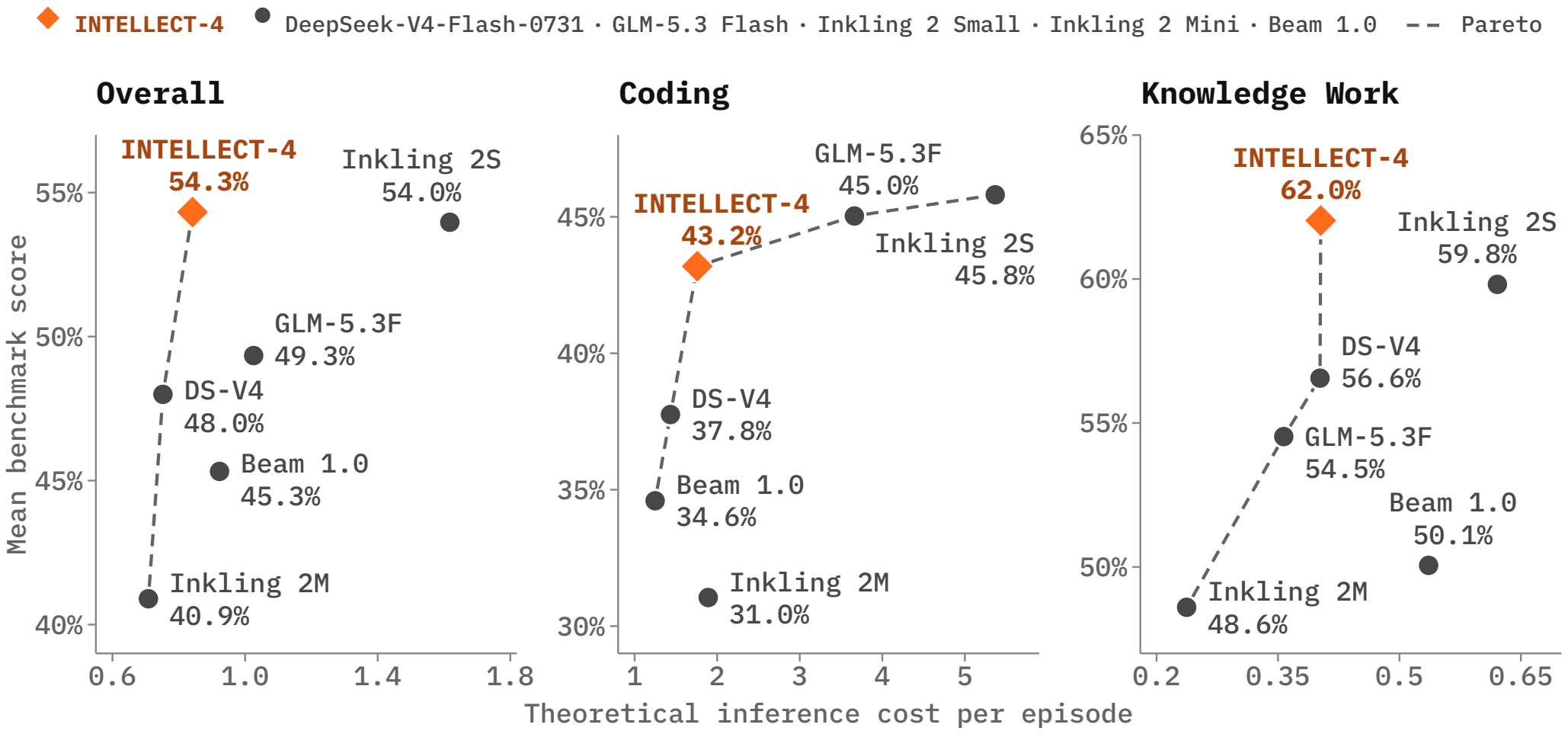

\newpage

\begingroup
\setlength{\parskip}{0pt}
\setcounter{tocdepth}{2}
\tableofcontents
\endgroup
\setcounter{tocdepth}{2}

\newpage

\section{Introduction}
\label{sec:introduction}
We present \INTELLECT, the fourth model in our INTELLECT series~\cite{jaghouar2024intellect1,primeintellectteam2025intellect2,primeintellectteam2025intellect3}. It is a Mixture-of-Experts (MoE) model with 284B total and 13B active parameters, post-trained from DeepSeek-V4-Flash-Base~\cite{deepseekai2026v4} for long-running agentic work. It has a context window of 1M tokens and supports three reasoning efforts: \texttt{low}, \texttt{high}, and \texttt{max}.

A growing number of capable models are released with open weights, but the post-training systems and data pipelines behind them usually remain proprietary~\cite{deepseekai2026v4,qwen3technicalreport,kimiteam2025k2,5team2025glm45agenticreasoningcoding,openai2025gptoss120bgptoss20bmodel,nvidia2025nemotron3,thinkingmachines2026inkling,reflection2026beam,mistral2025mistral3}. To enable reproducible agentic post-training, we release the \INTELLECT\ weights alongside a comprehensive technical description of the training infrastructure and data pipelines that produced them.

\begin{figure}[!ht]
\centering
\begin{tikzpicture}[pi]
  \newcommand{\pistep}[6]{%
    \draw[#1] (#2,66) rectangle (#3,102);
    \node[pi caps,anchor=west] at (#2+5,94.5) {\picaps{#4}};
    \node[pi name,anchor=west] at (#2+5,83.5) {#5};
    \node[pi desc,anchor=west] at (#2+5,73.5) {#6};}
  \foreach \a/\b in {114/170,180/244,328/392}
    \fill[pi raised] (\a,10) rectangle (\b,62);
  \pistep{pi box}{0}{104}{01 base}{DeepSeek-V4-Flash-Base}{284B-A13B MoE, 1M context}
  \pistep{pi box}{114}{170}{02 train}{SFT}{}
  \pistep{pi box}{180}{244}{03 train}{Async RL}{>5M rollouts}
  \draw[pi accent] (254,66) rectangle (318,102);
  \node[pi caps,anchor=west,text=white] at (259,94.5) {\picaps{04 model}};
  \node[pi name,anchor=west,text=white] at (259,83.5) {INTELLECT-4};
  \pistep{pi box}{328}{392}{05 eval}{Evaluation}{}
  \foreach \a/\b in {104/114,170/180,244/254,318/328}
    \draw[pi arrow] (\a,84) -- (\b,84);
  \draw[pi box] (114,124) rectangle (244,156);
  \node[pi caps,anchor=west] at (119,148.5) {\picaps{data}};
  \node[pi name,anchor=west] at (119,138) {Data Factory};
  \node[pi desc,anchor=west] at (119,129) {builds tasks, filters traces};
  \draw[pi arrow] (142,124) -- (142,102);
  \node[pi label,anchor=east] at (137,113) {SFT trajectories};
  \draw[pi arrow] (212,124) -- (212,102);
  \node[pi label,anchor=west] at (217,113) {RL tasks};
  \node[pi caps,anchor=east] at (104,57) {\picaps{built with}};
  \foreach \y/\name/\cols in {
      46/{\href{https://github.com/PrimeIntellect-ai/prime-rl}{prime-rl}}/{142,212,360},
      36/{\href{https://github.com/PrimeIntellect-ai/verifiers}{verifiers} environments}/{212,360},
      26/{\href{https://github.com/PrimeIntellect-ai/nano-rlm}{nano-rlm}, \href{https://github.com/PrimeIntellect-ai/prime-agent}{Prime Agent}}/{212,360},
      16/{Prime Sandboxes}/{212,360}}{
    \node[pi label,anchor=east,text height=4.4pt,text depth=1.2pt] at (104,\y) {\name};
    \foreach \x in \cols \node[pi mark] at (\x,\y) {};
  }
\end{tikzpicture}
\caption{\textbf{Unified post-training stack.} We post-train DeepSeek-V4-Flash-Base with SFT and then asynchronous RL. Each part of the pipeline runs on our stack, and many components are open source: \primerl\ runs training and evaluation, agents execute \verifiers\ environments and Prime Sandboxes in arbitrary harnesses, including our open-source RLM-native harnesses \nanorlm\ and \primeagent.}
\label{fig:full-stack}
\end{figure}
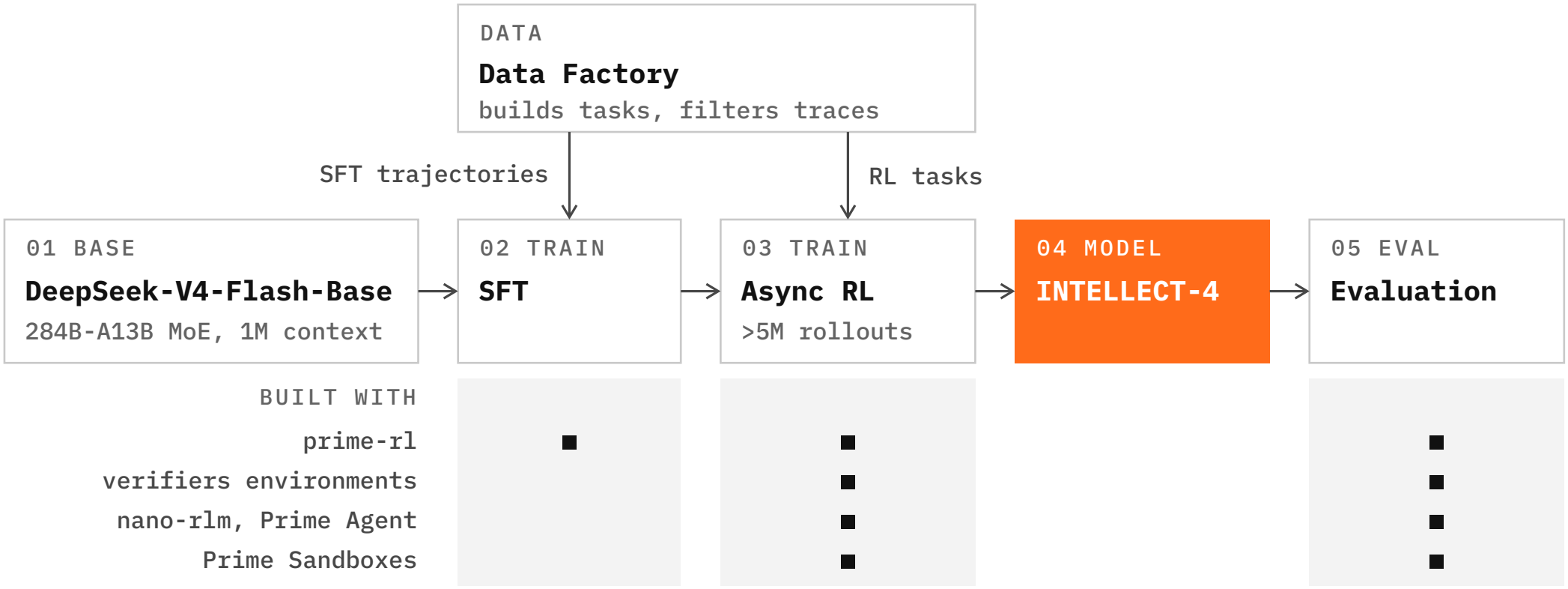

Agentic capabilities arise primarily from post-training~\cite{deepseekai2025deepseekr1,kimiteam2025k2}, which requires realistic tasks, reliable verifiers, an effective execution harness, and RL infrastructure capable of sustaining long-horizon rollouts. We post-train \INTELLECT\ in two stages (\Cref{fig:full-stack}): SFT on 136B tokens followed by asynchronous RL on approximately 21{,}400 verifiable agentic tasks with more than 20{,}000 concurrent rollouts. Our automated data-generation and curation pipeline (\emph{Data Factory}, \Cref{subsec:data-factory}) produces both the SFT trajectories and the RL tasksets.

We release the model weights on \href{https://huggingface.co/PrimeIntellect/INTELLECT-4}{Hugging Face}. We also open-source much of the stack behind them: \primerl\ runs both training and evaluation, both run their agent rollouts on \verifiers~\cite{brown2025verifiers}, and our RLM-native~\cite{zhang2025rlm} harnesses \primeagent~\cite{karten2026prime} and \nanorlm\ run inside those rollouts. Together with our GPU clusters and Prime Sandboxes, this stack comprises our unified post-training platform (\href{https://www.primeintellect.ai/blog/introducing-model-factory}{Model Factory}~\cite{primeintellect2026modelfactory}).

In the remainder of this report, we detail the system architecture, post-training recipe, and empirical evaluation of \INTELLECT.

First, we describe our post-training infrastructure (\Cref{sec:infra}). \primerl\ connects three components that we built for long-horizon agentic RL. The \emph{trainer} runs on B200 GPUs with FSDP2, 8-way context and expert parallelism, and our own modeling code for DeepSeek-V4. Its MoE layers use a custom Mega MoE training kernel with least-loaded expert parallelism (LLEP), and it trains with MXFP8 quantization-aware training. The \emph{inference} fleet runs vLLM on B200 GPUs with data and expert parallelism. It disaggregates prefill and decode, transfers the KV cache in both directions so that about 99\% of prompt tokens are reused across turns, and uses speculative decoding. It delivers $3.37\times$ the output throughput per GPU of vLLM's default setup on identical hardware. \emph{Agent orchestration} schedules tasks onto pools of environment workers, which run \verifiers\ environments under any harness. Each rollout runs in its own microVM sandbox, which checkpoints the running rollout so that it resumes mid-episode after a restart. Data Factory, Prime Sandboxes, and our GPU clusters complete the infrastructure (\Cref{subsec:data-factory,subsec:sandboxes,subsec:model-factory}).

Then, we describe our post-training recipe (\Cref{sec:intellect-4-training}). The SFT dataset has 5.2M sequences (74B tokens), and the RL mix has about 21{,}400 calibrated, verifiable tasks. We train with several harnesses and focus on the RLM harness \nanorlm, the training counterpart of \primeagent, so that the model learns programmatic tool calling, sub-agent delegation, and context compaction. A renderer that is safe against prompt injection keeps the agent and its environment apart (\Cref{subsubsec:harness,subsubsec:renderer}). SFT trains on 136B tokens, and RL trains on more than 5M rollouts and 0.6T tokens. Exact score centering and router replay keep it stable throughout: the trainer--sampler mismatch KL stays below $0.007$ over more than 1{,}000 steps, with rollouts up to 64 steps stale.

\begin{figure}[!ht]
\centering
\input{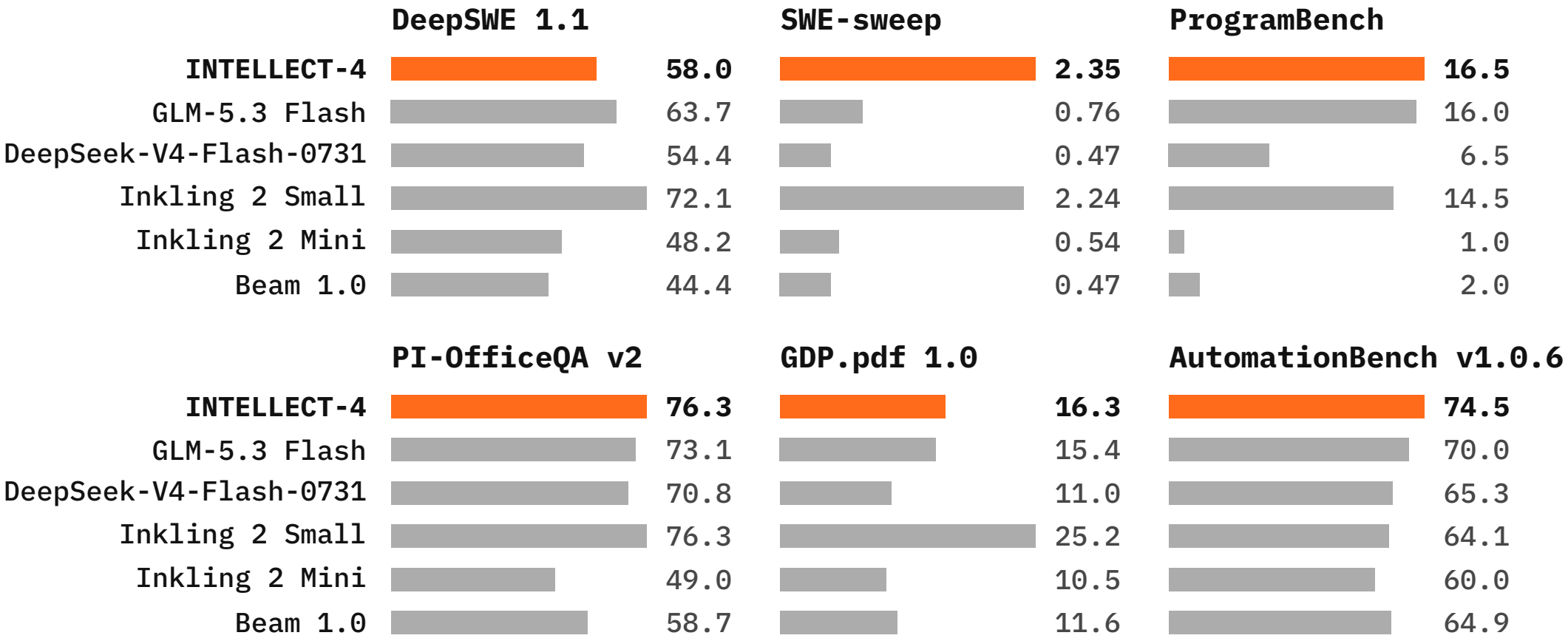}
\caption{\textbf{Benchmark highlights.} Scores (higher is better) for \INTELLECT\ and recent open-weight models across six representative suites. Each panel uses its own scale; see \Cref{tab:benchmarks} for all 14 suites.}
\label{fig:highlights}
\end{figure}

Finally, we evaluate \INTELLECT\ (\Cref{sec:evaluations}). Our results in \Cref{fig:highlights} and \Cref{tab:benchmarks} compare \INTELLECT\ (evaluated with \primeagent) against DeepSeek-V4-Flash-0731 (post-trained from the same underlying base model) and four other open-weight models across 14 benchmarks spanning software engineering, knowledge work, and frontier agentic tasks. \INTELLECT\ outperforms DeepSeek-V4-Flash-0731 on 13 of 14 benchmarks and ranks first across all six models on seven suites, including SWE-sweep (2.35\% vs.\ 0.47\%), ProgramBench (16.5\% vs.\ 6.5\%), AutomationBench v1.0.6 (74.5\% vs.\ 65.3\%), APEX-Agents 1.1 (64.3\% vs.\ 55.3\%), and HLE-Diamond (68.3\% vs.\ 63.9\%), while placing second on RuneScapeBench (5.19) and FutureSim (0.117).

\section{Post-Training Infrastructure}
\label{sec:infra}

We train \INTELLECT\ with agentic RL at scale. More than $20{,}000$ rollouts run in parallel across 456 B200 GPUs, and a 284B-parameter MoE learns from them at $256\mathrm{k}$ context. A single rollout can span hundreds of thousands of tokens and run for up to 48 hours. With synchronous RL, GPUs would sit idle until the slowest rollout finishes.

\begin{figure}[!ht]
  \centering
  \begin{tikzpicture}[pi]
  \tikzset{pi name/.append style={font=\pifont\fontseries{b}\fontsize{6.3}{7.6}\selectfont}}
  \newcommand{\picomp}[5]{%
    \draw[#1] (#2,#3-10) rectangle (#2+56,#3+10);
    \ifx\relax#5\relax
      \node[pi name] at (#2+28,#3) {#4};
    \else
      \node[pi name] at (#2+28,#3+3.4) {#4};
      \node[pi desc] at (#2+28,#3-4.4) {#5};
    \fi}
  \newcommand{\pioff}[3]{%
    \draw[pi off] (#1,#2-10) rectangle (#1+56,#2+10);
    \node[pi name,text=pihair] at (#1+28,#2) {#3};}
  \node[pi caps,anchor=west] at (0,120) {\picaps{sft}};
  \picomp{pi infra}{32}{120}{trainer}{SFT loss}
  \pioff{108}{120}{orchestrator}
  \pioff{184}{120}{env workers}
  \pioff{260}{120}{router}
  \pioff{336}{120}{engines}
  \node[pi caps,anchor=west] at (0,72) {\picaps{rl}};
  \picomp{pi infra}{32}{72}{trainer}{RL loss}
  \picomp{pi box}{108}{72}{orchestrator}{}
  \picomp{pi box}{184}{72}{env workers}{}
  \picomp{pi box}{260}{72}{router}{}
  \picomp{pi infra}{336}{72}{engines}{}
  \draw[pi arrow] (108,72) -- (88,72);
  \node[pi label] at (98,57) {batch refs};
  \draw[pi both] (164,72) -- (184,72);
  \node[pi label] at (174,57) {tasks, scores};
  \draw[pi arrow] (240,72) -- (260,72);
  \node[pi label] at (250,57) {model calls};
  \draw[pi arrow] (316,72) -- (336,72);
  \draw[pi arrow] (212,82) -- (212,94) -- (60,94) -- (60,82);
  \node[pi label,fill=white,inner sep=1.5pt] at (136,94) {samples};
  \draw[pi arrow] (60,62) -- (60,48) -- (364,48) -- (364,62);
  \node[pi label,fill=white,inner sep=1.5pt] at (212,48) {weights};
  \node[pi caps,anchor=west] at (0,16) {\picaps{eval}};
  \pioff{32}{16}{trainer}
  \picomp{pi box}{108}{16}{orchestrator}{}
  \picomp{pi box}{184}{16}{env workers}{}
  \picomp{pi box}{260}{16}{router}{}
  \picomp{pi infra}{336}{16}{engines}{}
  \draw[pi both] (164,16) -- (184,16);
  \node[pi label] at (174,1) {tasks, scores};
  \draw[pi arrow] (240,16) -- (260,16);
  \node[pi label] at (250,1) {model calls};
  \draw[pi arrow] (316,16) -- (336,16);
  \draw[pi infra] (300,137) rectangle ++(8,5);
  \node[pi caps,anchor=west] at (311,139.5) {\picaps{gpu}};
  \draw[pi box] (344,137) rectangle ++(8,5);
  \node[pi caps,anchor=west] at (355,139.5) {\picaps{cpu}};
\end{tikzpicture}
  \caption{\textbf{\primerl\ components and how they compose.} Each row runs a subset of the same five components. The trainer and inference engines run on GPUs, while the orchestrator, environment workers, and router run on CPUs. SFT runs only the trainer. In RL, the orchestrator dispatches tasks to environment workers, whose agents query the model through the router. The trainer fetches samples from environment workers and batch references from the orchestrator, then broadcasts updated weights to the inference engines. Evaluation runs the same rollouts without a trainer.}
  \label{fig:prime-rl-modes}
\end{figure}
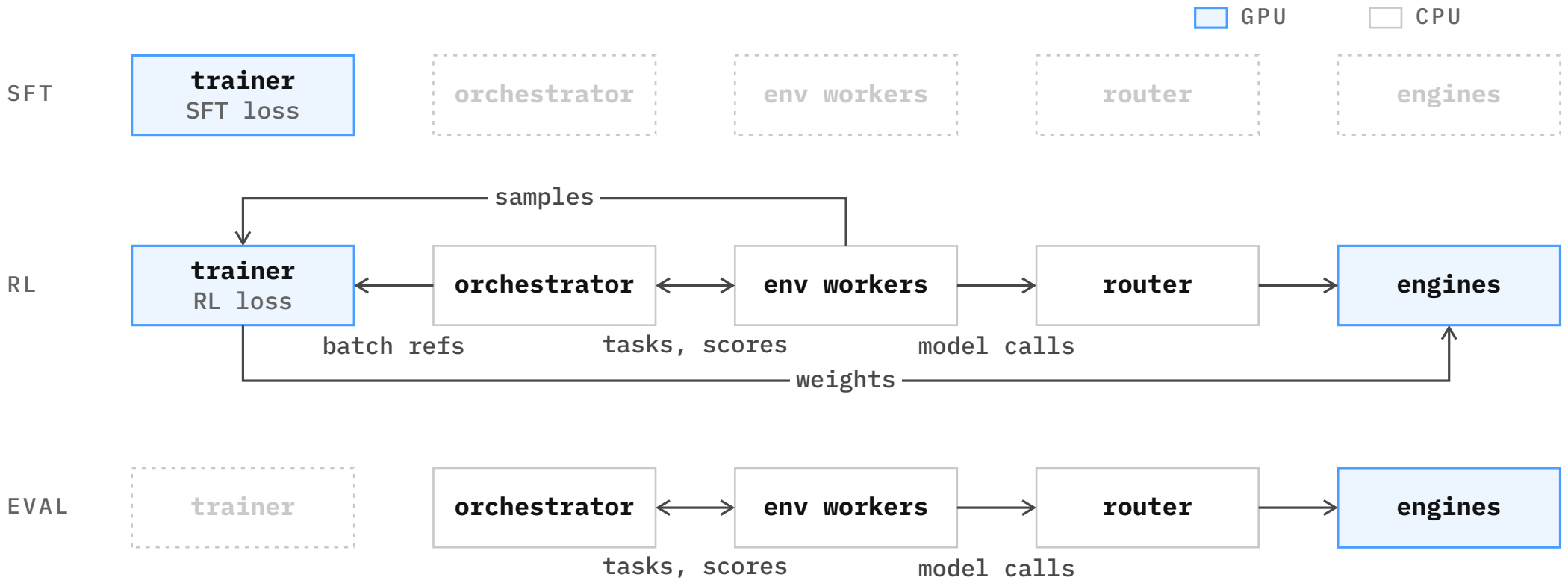

The components described in this section form our unified post-training platform (\href{https://www.primeintellect.ai/blog/introducing-model-factory}{Model Factory}~\cite{primeintellect2026modelfactory}). At its center is \primerl, which decouples inference, training, and orchestration so that each runs asynchronously at its own pace. The same components compose into SFT, RL, and evaluation runs (\Cref{fig:prime-rl-modes}): SFT runs only the trainer, RL runs all of them, and evaluation runs the rollout loop without the trainer.

The rest of this section goes from software to hardware. \Cref{subsec:prime-rl} describes \primerl: the asynchronous RL loop, inference, the trainer, and weight broadcast. \Cref{subsubsec:agent-orchestration} describes how \verifiers\ environments and our harnesses run tens of thousands of agent rollouts concurrently. \Cref{subsec:sandboxes,subsec:model-factory} cover the CPU and GPU infrastructure underneath. \Cref{subsec:data-factory} describes Data Factory, which builds our training data on the same stack.

\subsection{Training and Evaluation (\primerl)}
\label{subsec:prime-rl}

\subsubsection{The Asynchronous RL Loop}
\label{subsubsec:primerl-overview}

Agentic RL couples three workloads with distinct computational and latency profiles. Inference generates tokens for thousands of long-lived agent sessions, each of which returns to the same growing context dozens of times. Environments execute tool calls in sandboxes, where a single command can run for seconds or for hours. The trainer consumes finished trajectories of up to $256\mathrm{k}$ tokens and updates a 284B-parameter MoE. A synchronous loop forces all three to move at the pace of the slowest rollout, and in agentic RL the slowest rollout can take hours. Asynchronous RL systems overlap generation and training instead~\cite{fu2025areallargescaleasynchronousreinforcement,piche2025pipelinerl}. We built \primerl\ around this principle: \emph{decouple every subsystem and let each one run asynchronously at its own pace}.

\begin{figure}[!ht]
  \centering
  \begin{tikzpicture}[pi compact]
  \newcommand{\picomp}[6]{%
    \draw[#1] (#2,#3) rectangle ++(#4,20);
    \ifx\relax#6\relax
      \node[pi name] at (#2+#4/2,#3+10) {#5};
    \else
      \node[pi name] at (#2+#4/2,#3+13.4) {#5};
      \node[pi desc] at (#2+#4/2,#3+5.6) {#6};
    \fi}
  \fill[pi raised] (0,12) rectangle (104,100);
  \node[pi caps,anchor=west] at (6,92) {\picaps{inference \textperiodcentered\ vllm}};
  \picomp{pi box,fill=white}{10}{62}{84}{router}{session-sticky}
  \picomp{pi infra}{10}{22}{36}{prefill}{}
  \picomp{pi infra}{58}{22}{36}{decode}{}
  \draw[pi arrow] (28,62) -- (28,42);
  \draw[pi arrow] (76,62) -- (76,42);
  \draw[pi both] (46,32) -- (58,32);
  \node[pi label] at (52,16.5) {KV over NIXL};
  \picomp{pi box}{156}{118}{90}{orchestrator}{adaptive concurrency}
  \foreach \d in {6,3}
    \draw[pi box,fill=white] (156+\d,62+\d) rectangle ++(90,20);
  \picomp{pi box,fill=white}{156}{62}{90}{env workers}{}
  \node[pi caps,anchor=west] at (250,90) {\picaps{\texttimes\ N}};
  \picomp{pi box}{156}{14}{90}{sandbox}{isolated microVM}
  \picomp{pi infra}{312}{62}{80}{trainer}{FSDP2 \textperiodcentered\ EP \textperiodcentered\ CP}
  \draw[pi arrow] (186,118) -- (186,88);
  \node[pi step] at (186,102) {1};
  \node[pi label,anchor=east] at (181,102) {task};
  \draw[pi both] (156,72) -- (94,72);
  \node[pi step] at (130,72) {2};
  \node[pi label] at (130,80.5) {model calls};
  \draw[pi both] (201,62) -- (201,34);
  \node[pi step] at (201,48) {3};
  \node[pi label,anchor=west] at (206,48) {tool calls};
  \draw[pi arrow] (222,88) -- (222,118);
  \node[pi step] at (222,102) {4};
  \node[pi label,anchor=west] at (227,102) {score, ref};
  \draw[pi arrow] (246,128) -- (352,128) -- (352,82);
  \node[pi step] at (290,128) {5};
  \node[pi label] at (290,135.5) {batch refs};
  \draw[pi arrow] (252,72) -- (312,72);
  \node[pi step] at (282,72) {6};
  \node[pi label] at (282,80.5) {samples};
  \draw[pi arrow] (352,62) -- (352,4) -- (52,4) -- (52,12);
  \node[pi step] at (290,4) {7};
  \node[pi label,anchor=south] at (290,9) {weights over NCCL};
  \draw[pi infra] (300,141) rectangle ++(8,5);
  \node[pi caps,anchor=west] at (311,143.5) {\picaps{gpu}};
  \draw[pi box] (344,141) rectangle ++(8,5);
  \node[pi caps,anchor=west] at (355,143.5) {\picaps{cpu}};
\end{tikzpicture}
  \caption{\textbf{Overview of the \INTELLECT\ RL stack.} (1)~The orchestrator assigns a task to an environment worker. (2)~The worker's agent harness streams model calls to the inference fleet, where a sticky router keeps each agent session on one prefill/decode pair and prefill reads the previous turn's KV back from decode over NIXL. (3)~The harness routes tool calls to an isolated sandbox. (4)~The worker scores the episode, keeps the token-level sample, and returns only a score and a reference. (5)~The orchestrator sends the trainer a batch of references. (6)~Each trainer rank pulls its own samples from the workers. (7)~The trainer broadcasts new weights to inference over NCCL, and the engines resume their in-flight sessions after the transfer.}
  \label{fig:infra-overview}
\end{figure}
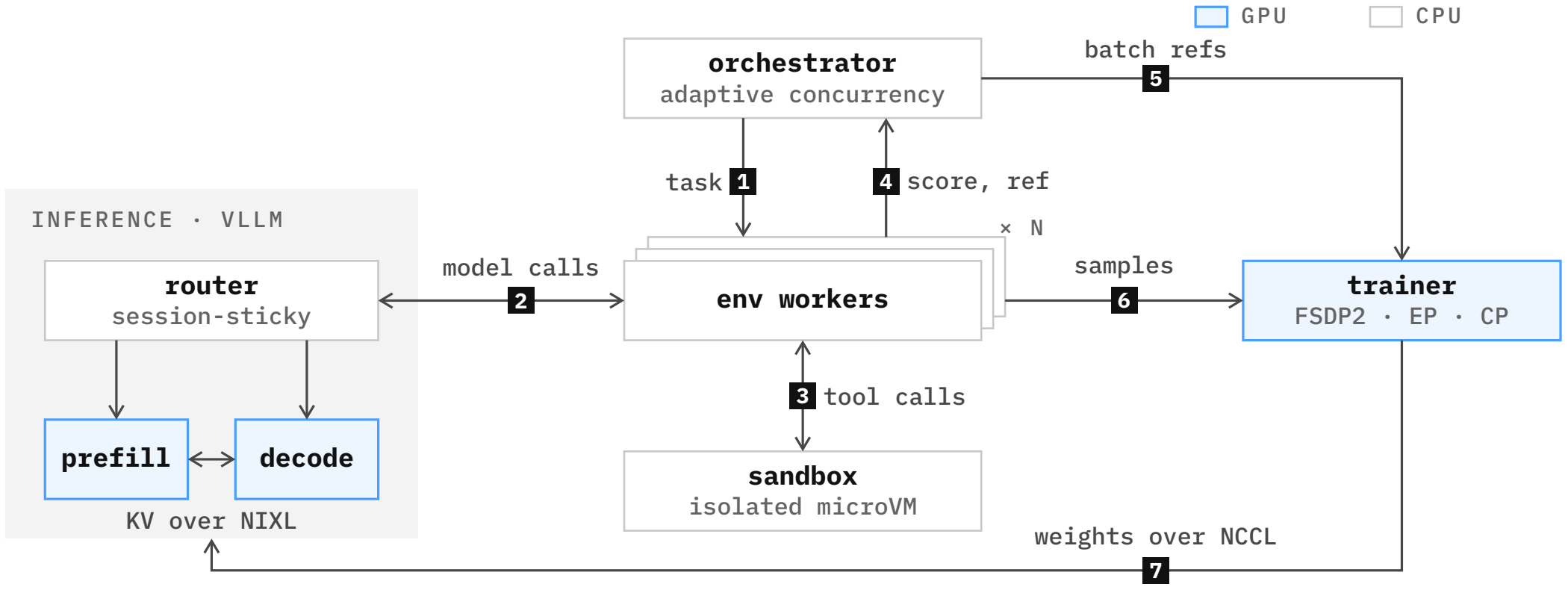

\Cref{fig:infra-overview} shows the resulting system. Four components make up a run: an inference fleet, a trainer, pools of environment workers backed by Prime Sandboxes, and a lightweight orchestrator that connects them.

The orchestrator assigns a task to an environment worker (1). The worker runs an agent harness that opens an \emph{agent session} against the inference fleet and streams model calls turn by turn (2), while the agent's tool calls execute in an isolated sandbox (3). When the episode ends, the worker scores it, keeps the token-level sample locally, and returns only a score and a reference to the orchestrator (4). The orchestrator assembles a batch of references (5), each trainer rank pulls the samples it needs directly from the workers (6), and after the optimizer step the trainer broadcasts new weights to the inference fleet (7).

No stage in this loop waits for another. Inference keeps generating while the trainer steps, the trainer keeps stepping while slow rollouts continue, and a weight update only pauses the engines briefly before generation resumes under the new policy. Decoupling also lets us size each subsystem independently: for \INTELLECT\ we run 264 inference GPUs, split into 13 prefill and 20 decode nodes, against 192 trainer GPUs, and keep more than 20{,}000 rollouts in flight.

Asynchrony makes training off-policy, since a rollout may span many weight updates before it reaches the trainer. Rather than forcing synchrony back into the system, we bound it. We tag each rollout with the policy version that dispatched it and drop any rollout dispatched more than 64 steps before the current one, and we correct the remaining mismatch in the loss (\Cref{subsubsec:loss}). This bound lets hours-long agentic episodes complete without stalling the trainer or discarding slow trajectories.

The rest of this subsection follows the loop: serving long-lived agent sessions (\Cref{subsubsec:inference}), training on $256\mathrm{k}$-token trajectories (\Cref{subsubsec:trainer}), and getting fresh weights to inference (\Cref{subsubsec:weight-broadcast}). \Cref{subsubsec:agent-orchestration} then covers how we keep tens of thousands of agents running concurrently, while \Cref{subsubsec:harness} details the RLM harness itself alongside our model and renderer design.

\subsubsection{Inference}
\label{subsubsec:inference}

\newcommand{\ladSessA}{400}  %
\newcommand{\ladSessB}{1{,}300}
\newcommand{\ladTputA}{462}  %
\newcommand{\ladTputB}{992}
\newcommand{\ladTputC}{1{,}343}
\newcommand{\ladTputD}{1{,}561}
\newcommand{\ladRelB}{2.15}  %
\newcommand{\ladRelC}{2.90}
\newcommand{\ladRelD}{3.37}
\newcommand{\ladRelBD}{1.57} %
\newcommand{\ladStepB}{2.15} %
\newcommand{\ladStepC}{1.35}
\newcommand{\ladStepD}{1.16}
\newcommand{\ladPA}{10.9}      %
\newcommand{\ladPB}{21.9}
\newcommand{\ladPC}{13.7}
\newcommand{\ladPD}{9.4}

\begin{figure}[!ht]
\centering
\begin{tikzpicture}[pi]
  \tikzset{
    pi small/.style={font=\pifont\fontsize{5.4}{6.6}\selectfont\frenchspacing,text=piseries},
    pi line/.style={font=\pifont\fontsize{5.4}{6.6}\selectfont\frenchspacing,text=pimuted}}
  \newcommand{\pibox}[7]{%
    \draw[#1] (#2,#3) rectangle (#4,#5);
    \node[pi name,anchor=base west] at (#2+5,#5-9) {#6};
    \node[pi desc,anchor=base west] at (#2+5,#5-17) {#7};}
  \newcommand{\pilines}[3]{%
    \node[pi line,anchor=north west,align=left] at (#1+5,#2-14) {#3};}

  \pibox{pi box}{0}{104}{130}{126}{agent session S, turn t+1}{X-ACP-Agent-Session-ID}
  \draw[pi arrow] (48,104) -- (48,92);
  \pibox{pi box}{0}{70}{130}{92}{router}{sticky, least-loaded}
  \draw[pi infra] (0,0) rectangle (78,54);
  \node[pi name,anchor=base west] at (5,45) {prefill};
  \pilines{0}{54}{computes only the\\appended tokens\\of turn t+1\\[2pt]\textasciitilde 99\% of prompt\\tokens reused}
  \draw[pi infra] (134,0) rectangle (240,54);
  \node[pi name,anchor=base west] at (139,45) {decode};
  \pilines{134}{54}{keeps KV of finished turns\\(480 s lease per session)\\[2pt]MXFP8 \textperiodcentered\ FP8 KV \textperiodcentered\ DSpark\\routes table per KV slot (R3)\\sampling-support capture}
  \draw[pi arrow] (24,70) -- (24,54);
  \node[pi step] at (24,62) {1};
  \node[pi small,anchor=west] at (30,62) {new turn};
  \draw[pi arrow] (134,36) -- (78,36);
  \node[pi step] at (106,36) {2};
  \node[pi small,anchor=south] at (106,41) {KV of turn t};
  \node[pi small,anchor=north] at (106,31.5) {NIXL read-back};
  \draw[pi arrow] (78,12) -- (134,12);
  \node[pi step] at (106,12) {3};
  \node[pi small,anchor=north] at (106,7.5) {KV of turn t+1};
  \draw[pi arrow] (216,54) -- (216,81) -- (130,81);
  \node[pi step] at (216,66) {4};
  \node[pi small,anchor=east,align=right] at (210,66) {tokens, support,\\decode routes};
  \node[pi step] at (142,81) {5};
  \node[pi small,anchor=south west,align=left] at (137,86) {router merges\\prefill + decode routes};

  \node[pi caps,anchor=base west] at (262,121) {\picaps{output tok/s per gpu}};
  \node[pi small,anchor=base west] at (262,112) {1 prefill + 2 decode nodes, 24 B200};
  \foreach \y/\len/\name/\val/\rel/\col in {
      90/23.7/{vLLM P/D with R3}/\ladTputA/1.00/pibar,
      68/50.8/{+ bidirectional KV transfer}/\ladTputB/\ladRelB/pibar,
      46/68.8/{+ routes in the KV cache}/\ladTputC/\ladRelC/pibar,
      24/80/{+ host-path optimizations}/\ladTputD/\ladRelD/piaccent}{
    \node[pi label,text=piink,anchor=base west] at (262,\y+2) {\name};
    \fill[color=\col] (262,\y-8) rectangle ++(\len,6);
    \node[pi label,anchor=base east] at (392,\y-7)
      {{\fontseries{b}\selectfont\color{piink}\val}\hspace{4pt}\rel\texttimes};
  }
  \node[pi small,anchor=base west] at (262,4) {sessions: \ladSessA\ $\to$ \ladSessB};
  \node[pi small,anchor=base west] at (262,-3.5) {p90 turn latency: \ladPA\,s $\to$ \ladPD\,s};
\end{tikzpicture}
\caption{\textbf{Serving one agent session.} The router keeps each session on one prefill/decode pair. Decode keeps each finished turn's KV under a lease, and prefill reads it back over NIXL so it computes only the newly appended tokens. Right: output tokens per second per GPU as we add each optimization (Table~\ref{tab:inference-ablation}).}
\label{fig:inference}
\end{figure}
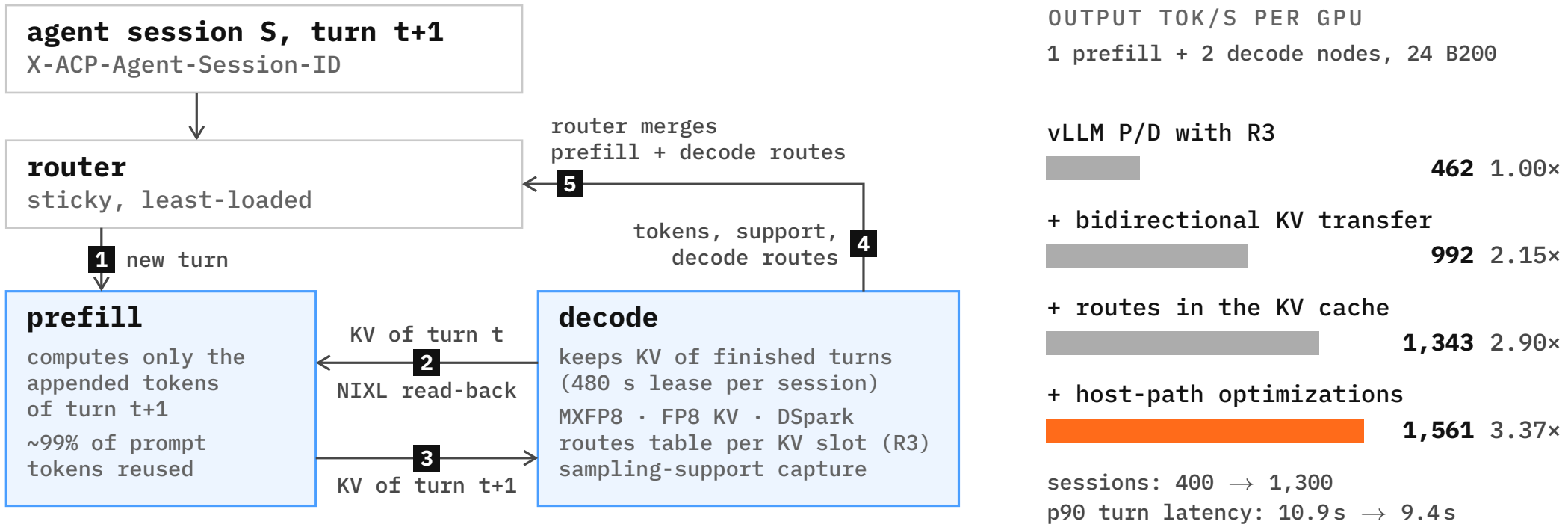

We serve rollouts with vLLM~0.34~\cite{kwon2023vllm}, extended in \primerl\ for long multi-turn agentic sessions: roughly $75\mathrm{k}$ context tokens per request, hundreds of turns per trajectory, and more than $20{,}000$ trajectories in flight. \Cref{fig:inference} shows how we serve one agent session.

\paragraph{Disaggregated prefill/decode.}
Prefill and decode run on separate nodes: 13 for prefill and 20 for decode (264 GPUs in total). Each node runs one engine per GPU with data and expert parallelism across its 8 GPUs. Separating the two phases~\cite{zhong2024distserve,patel2023splitwise} prevents long agentic prompts from stalling sequences that are decoding on the same engine. A custom router fronts all engines with a sticky least-loaded policy: a session's first turn lands on the least-loaded prefill and decode engines, and subsequent turns return to the same pair, where they can reuse the KV cache of earlier turns~\cite{zheng2024sglang}.

\paragraph{Bidirectional KV transfer.}
Disaggregated serving normally moves the KV cache in one direction, from prefill to decode, so prefill must recompute the tokens that decode generated in earlier turns. We employ bidirectional KV transfer~\cite{nadampalli2026bidirectional} in vLLM, which lets prefill read the KV cache of the previous turn back from decode and compute only the new tokens. We also extend it to work with speculative decoding, so that only the KV cache of accepted tokens is reused. As a result, roughly 99\% of prompt tokens are reused across turns.

\paragraph{Adaptive concurrency.}
The best number of rollouts in flight changes during training, because a rollout needs little memory and compute at first and more as its context grows. Instead of fixing this number, a controller sets a cap on it from two engine metrics. The first is decode throughput, which shows whether more rollouts still produce more tokens. The second is the \emph{queued share}: the number of requests waiting in an engine queue relative to the number of rollouts in flight. It counts turns that wait for prefill and requests that wait for a KV transfer before decode, so one number covers the pressure on both sides. Rollouts that are running tools do not wait in a queue, so they count as spare capacity.

The controller follows four rules. While queues are short, it raises the cap quickly and slows down as the queued share approaches its target. Once the load is steady, it tries slightly higher and lower caps: it keeps a higher cap only if throughput rises enough to justify the extra staleness, and a lower cap only if throughput falls much less than the load. When queues grow too long, or throughput drops well below the best value seen at the same load, it lowers the cap and, in severe cases, cancels some rollouts. Finally, when rollouts finish faster than the trainer can use them, it stops raising the cap, so that finished rollouts do not become stale while they wait. Appendix~\ref{app:inference-concurrency} gives the thresholds.

\paragraph{Precision and speculative decoding.}
We quantize weights online to MXFP8, store the KV cache in FP8, and compute the LM head and router logits in FP32 to stay numerically close to the trainer for routing decisions. To accelerate decoding, we use speculative decoding~\cite{leviathan2022speculative,chen2023speculative} and train a DSpark~\cite{dspark} drafter on a mix of our SFT data and early rollouts from the model itself. With three draft tokens per step, it reaches an average acceptance length of about 2.38 and increases overall throughput by 19\%.

\paragraph{Sampling-support capture.}
We sample with top-$p$~\cite{holtzman2019curious} 0.99 and keep at most 512 tokens per position with top-$k$~\cite{fan2018hierarchical}. The trainer needs this exact set of tokens and their log-probabilities to compute importance ratios and center scores (Section~\ref{subsubsec:loss}). We record both on the GPU inside the sampling step, without synchronizing with the host (Appendix~\ref{app:inference-support}), at a cost of only about 2\% of output throughput. Truncated sampling more than offsets this overhead: it increases speculative-decoding acceptance by 12\%, yielding a 6\% net gain in output throughput over untruncated sampling.

\paragraph{Near-zero-overhead router replay.}
We train with Rollout Routing Replay (R3)~\cite{ma2026r3}: inference returns the experts routed for each token and the trainer replays those routes, reducing trainer--inference mismatch KL by 60\%.
vLLM's R3 path relies on per-request host bookkeeping every step, costing 20\% of decode throughput on a single node. We instead store routes alongside the KV cache: a Triton kernel recorded inside the CUDA graph writes each MoE layer's routing output into a table indexed by KV slot, and a request's routes are gathered once upon completion. Decode throughput with R3 then remains within 1\% of standard decoding, and prefix-cache hits reuse stored routing indices without additional computation.

\paragraph{Host-path optimizations.}
vLLM hashes prompts and tracks cache blocks on the CPU, inside the engine process. For long prompts this is slow: with DeepSeek-V4-Flash, a $75\mathrm{k}$-token prompt needs about $19{,}000$ hashes. The eight engines on a node run in lockstep, so a delay in one engine stalls all of them. We move prompt hashing to a separate process, synchronize the engines through shared memory, and process cache blocks in bulk, with bitwise identical results (Appendix~\ref{app:inference-host}). On a decode node, these changes halve the engine step time, from 42.2\,ms to 20.1\,ms. In the full disaggregated setup, they raise throughput by $\ladStepD\times$ and lower p90 turn latency from $\ladPC$\,s to $\ladPD$\,s (Table~\ref{tab:inference-ablation}).

\begin{table}[!ht]
\centering
\caption{\textbf{Inference ablation.} Ablation of inference optimizations over vLLM's default setup on identical hardware: one prefill and two decode nodes (24 B200) serving multi-turn sessions with R3 and truncated sampling. vLLM runs at the highest load it sustains and our configurations at production load.}
\label{tab:inference-ablation}
\small
\renewcommand{\arraystretch}{1.12}
\setlength{\tabcolsep}{0pt}
\begin{tabular*}{\linewidth}{@{\extracolsep{\fill}}lccccc@{}}
\toprule
& & Output & \multicolumn{2}{c}{Relative output} & Turn latency \\
\cmidrule(lr){4-5}
Configuration & Sessions & tok/s/GPU & vs.\ vLLM & vs.\ previous & p90 (s) \\
\midrule
vLLM P/D with R3$^{*}$ & \ladSessA & \ladTputA & 1.00 & -- & \ladPA \\
+ bidirectional KV transfer~\cite{nadampalli2026bidirectional} & \ladSessB & \ladTputB & \ladRelB & \ladStepB & \ladPB \\
+ routes in the KV cache & \ladSessB & \ladTputC & \ladRelC & \ladStepC & \ladPC \\
+ host-path optimizations & \ladSessB & \ladTputD & \textbf{\ladRelD} & \ladStepD & \ladPD \\
\bottomrule
\end{tabular*}

\par\smallskip
\begin{minipage}{\linewidth}
\raggedright\footnotesize
$^{*}$vLLM P/D sustains about \ladSessA\ sessions on this hardware, where it already reaches its throughput ceiling. Beyond about 500 sessions, prefill saturates and turns queue for several minutes, evicting cached prefixes so nearly every turn recomputes its full context (about $72\mathrm{k}$ tokens). Reading the prior turn's KV back from decode avoids the recompute and keeps queues short, allowing the same GPUs to sustain \ladSessB\ sessions.
\end{minipage}
\end{table}

On top of vLLM with bidirectional KV transfer, storing routes in the KV cache and optimizing the host path together provide an extra $\ladRelBD\times$ output throughput per GPU. They also cut p90 turn latency from $\ladPB$\,s to $\ladPD$\,s at the same \ladSessB\ concurrent sessions (Table~\ref{tab:inference-ablation}). Compared with vLLM's default setup,\footnote{vLLM 0.34 (November 2026) with one-way KV transfer and the R3 support for disaggregated serving that was released in version 0.35 (Appendix~\ref{app:inference-setup}).} our full configuration delivers $\ladRelD\times$ the output per GPU at more than $3\times$ the concurrent sessions and lower p90 turn latency. In production, with 13 prefill and 20 decode nodes instead of the benchmark's $1{:}2$ split, the deployment generates about $1{,}750$ output tokens/s per GPU across all 264 inference GPUs ($2{,}900$ per decode GPU).

\subsubsection{Trainer}
\label{subsubsec:trainer}
The trainer runs on 24 nodes (192 B200 GPUs) and consumes batches of 2{,}048 to 4{,}096 rollouts (4{,}096 for most of the run) in groups of 16 or 32, packed to $256\mathrm{k}$ tokens per sequence. Three constraints shape its design: sequences that do not fit on one GPU, a 284B MoE whose expert load shifts from step to step, and a policy that must stay numerically close to the MXFP8 inference fleet.

\paragraph{Parallelism.} We use HSDP across trainer islands of eight B200 nodes. We use PyTorch's FSDP2 API (\texttt{fully\_shard})~\cite{zhao2023fsdp} to shard parameters, gradients, and optimizer state within each replica. Each optimizer step accumulates gradients across micro-batches, so we run the cross-replica gradient all-reduce only after the last micro-batch's backward pass. Expert and context parallelism are both constrained to be within a node, sequestering communication to high-bandwidth NVLink domains: both are 8-way, over the same eight GPUs. For DeepSeek-V4's sparse attention, ranks exchange only a small halo of per-token tensors and all-gather the much smaller compressed entries, instead of all-gathering the full sequence. A cuDNN-fused compressor for Compressed Sparse Attention (CSA) and Heavily Compressed Attention (HCA), together with fused RoPE kernels, keeps attention off the critical path. Appendix~\ref{app:context-parallel} describes our context parallelism in more detail. We train with Muon~\cite{jordan2024muon} at a learning rate of $2\times10^{-6}$. With full activation checkpointing on all 43 layers and no CPU offload, peak memory stays at about 152\,GiB per GPU throughout the run.

\paragraph{Micro-batch balancing.} Every data-parallel rank must finish its micro-batches before the optimizer step, so one overloaded rank delays all 192 GPUs. We pack rollouts into $256\mathrm{k}$-token micro-batches without truncating them and assign the micro-batches to ranks by their training FLOPs, not their token counts, because the cost of sparse attention does not grow linearly with sequence length. Every rank computes the same plan on its own, in the background while the trainer processes the previous step (Appendix~\ref{app:microbatch}).

\paragraph{Mega MoE with LLEP.} We run the MoE layers with Mega MoE~\cite{sieg2026megamoe}, a persistent kernel that fuses dispatch, expert GEMMs, and combine, in MXFP8 for both the forward and the backward pass. Expert load in RL is uneven and shifts with the data mix, so a plain expert-parallel layout waits on its most loaded rank. Least-Loaded Expert Parallelism (LLEP)~\cite{nguyen2026llep} rebalances work across ranks inside the kernel: it runs up to 5.3$\times$ faster than Mega MoE under extreme imbalance and uses up to 3.4$\times$ smaller buffers, freeing memory for longer sequences. When benchmarked on the real-world skewness of DeepSeek-V4-Flash, it speeds up the MoE layers by $1.22\times$ on average on Blackwell GPUs in MXFP8~\cite{nguyen2026fusing} (Appendix~\ref{app:fused-llep}).

\paragraph{MXFP8 training.} During SFT, we use MXFP8~\cite{rouhani2023microscaling} quantization-aware training (QAT)~\cite{jacob2017quantization}: the forward pass runs in MXFP8 and the backward pass in BF16. We additionally use stochastic rounding~\cite{gupta2015limited} to quantize the weights, so each weight keeps its value in expectation. This matters because DeepSeek-V4-Flash~\cite{deepseekai2026v4flashbase} releases most weights in FP8, so our FP32 master weights start on the FP8 grid, where rounding to nearest would discard most small updates, as concurrent work also finds in RL post-training~\cite{gao2026bf16,nazemi2026closing,wang2026draw,behric2026stochastic,minimax2026m4} (Appendix~\ref{app:sft-rounding}). All ranks share the rounding seed at each step, so every copy of a weight is quantized identically. During RL, we turn off stochastic rounding to reduce the variance of the trainer--inference mismatch, which costs little once SFT has moved the weights off the grid.

\paragraph{Sampler replay.} The trainer replays what inference did. It replays each token's routed experts (R3), and it renormalizes its logits over the exact recorded support of each sampled token (\Cref{subsubsec:loss}). Because gradients only flow through that support, our chunked LM head skips the dense full-vocabulary softmax backward on replayed tokens.

Over more than 1{,}000 steps, the trainer processed a median of 944k tokens/s globally and 4.9k tokens/s per GPU in forward and backward. The per-GPU rate equals 22.5\% MFU against the dense BF16 peak of a B200 including attention FLOPs (17.4\% with the $6N$ estimate).

\subsubsection{Weight Broadcast}
\label{subsubsec:weight-broadcast}

After each optimizer step, the trainer sends the new policy to all inference GPUs. The trainer master rank and every inference GPU share one NCCL group, so one broadcast reaches the whole fleet directly.

\paragraph{Layer-by-layer streaming.} The trainer holds its weights sharded across ranks. It sends them one decoder layer at a time: the ranks gather the full tensors of the layer, and rank 0 converts them to the checkpoint layout that vLLM loads and broadcasts them in buckets of at most 512\,MB. The ranks cast weights to BF16 before the gather. The few parameters that the base checkpoint stores in FP32, such as the attention sinks and the hyper-connection weights, stay in FP32. Because only one layer exists in full at a time, the trainer needs memory for the largest layer, not for the whole 284B model.

\paragraph{Online requantization.} Each engine loads every layer as it arrives through vLLM's layerwise reload, which quantizes it to MXFP8 in place (\Cref{subsubsec:inference}). An engine therefore holds at most one layer in high precision, and the trainer does not need to know the serving format.

\paragraph{Pausing without dropping sessions.} Before the transfer, the orchestrator pauses every engine. A paused engine keeps its in-flight requests and their KV cache, so agent sessions continue under the new policy where they stopped instead of restarting. Tokens of one turn can therefore come from more than one policy version, which is one source of the off-policy gap in \Cref{subsubsec:primerl-overview}. Prefill engines pause before decode engines, because a prefill engine waits until decode has pulled the KV blocks that it still holds, and a paused decode engine never pulls them. The trainer starts the broadcast only after every engine acknowledges the pause, so no engine generates with a partial update. The transfer takes about 43\,s.

\subsection{Agent Rollouts (\verifiers)}
\label{subsubsec:agent-orchestration}

\begin{figure}[!ht]
\centering
\begin{tikzpicture}[pi compact]
  \newcommand{\picomp}[6]{%
    \draw[#1] (#2,#3) rectangle ++(#4,20);
    \ifx\relax#6\relax
      \node[pi name] at (#2+#4/2,#3+10) {#5};
    \else
      \node[pi name] at (#2+#4/2,#3+13.4) {#5};
      \node[pi desc] at (#2+#4/2,#3+5.6) {#6};
    \fi}
  \picomp{pi box}{60}{152}{180}{orchestrator}{adaptive concurrency \textperiodcentered\ references only}
  \fill[pi raised] (0,76) rectangle (320,136);
  \node[pi caps,anchor=west] at (6,128) {\picaps{env workers}};
  \node[pi caps,anchor=east] at (314,128) {\picaps{one pool per environment}};
  \picomp{pi box,fill=white}{8}{88}{64}{env worker}{}
  \picomp{pi box,fill=white}{78}{88}{64}{env worker}{}
  \picomp{pi box,fill=white}{148}{88}{64}{env worker}{}
  \draw[pi box,fill=white] (226,84) rectangle (312,118);
  \node[pi name] at (269,110) {rollout store};
  \node[pi desc] at (269,100.5) {tokens \textperiodcentered\ logprobs};
  \node[pi desc] at (269,92) {masks \textperiodcentered\ routed experts};
  \draw[pi arrow] (212,98) -- (226,98);
  \picomp{pi infra}{340}{88}{52}{trainer}{}
  \draw[pi box] (0,0) rectangle (320,56);
  \node[pi caps,anchor=west] at (6,9) {\picaps{prime sandboxes \textperiodcentered\ one microvm per rollout}};
  \foreach \i in {0,...,8}
    \draw[pi box,fill=white] (8+34*\i,20) rectangle ++(28,20) node[pi desc,midway] {vm};
  \draw[pi arrow] (110,152) -- (110,108);
  \node[pi step] at (110,144) {1};
  \node[pi label,anchor=east] at (105,144) {task};
  \foreach \x in {56,124,192}
    \draw[pi both] (\x,88) -- (\x,40);
  \node[pi step] at (192,66) {2};
  \node[pi label,anchor=west] at (197,66) {tool calls / results};
  \draw[pi arrow] (180,108) -- (180,152);
  \node[pi step] at (180,144) {3};
  \node[pi label,anchor=west] at (185,144) {score + reference};
  \draw[pi arrow] (312,98) -- (340,98);
  \node[pi step] at (326,98) {4};
  \node[pi label,anchor=north] at (366,84) {ranks pull};
\end{tikzpicture}
\caption{\textbf{Agent rollouts.} (1)~The orchestrator assigns a task to an environment worker. (2)~The worker runs the harness, which acts on its own Prime Sandbox microVM through tool calls. (3)~The worker grades the rollout, keeps the sample in the rollout store of its pool, and returns only a score and a reference. (4)~Trainer ranks pull the samples they need from the rollout store.}
\label{fig:orchestration}
\end{figure}
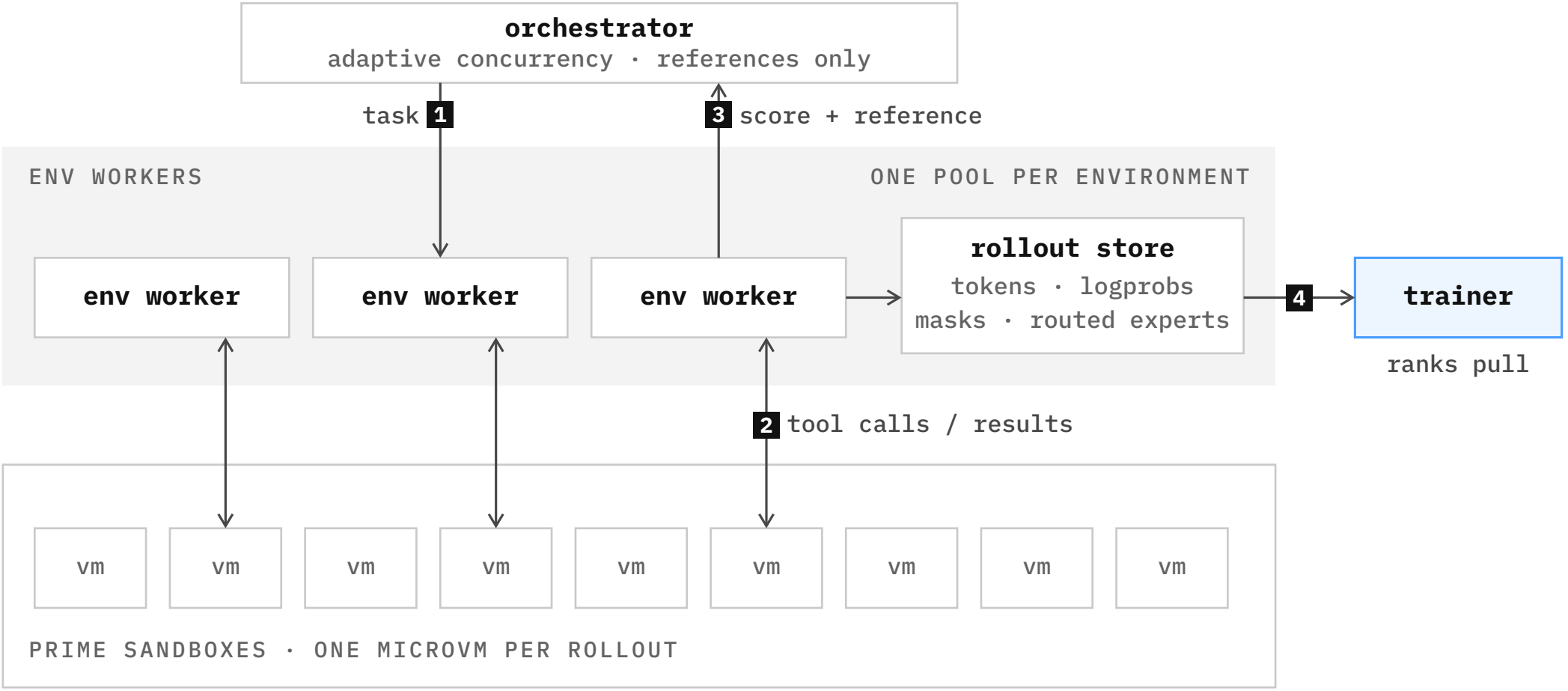

Keeping hundreds of inference GPUs busy with long agentic rollouts requires tens of thousands of agents running at the same time. In \primerl, the orchestrator schedules tasks under the adaptive concurrency cap (\Cref{subsubsec:inference}) and sends them to pools of environment workers, which run the rollouts (\Cref{fig:orchestration}).

Each environment is a \verifiers~\cite{primeintellect2026verifiersv1} environment. It splits into a \emph{taskset}, which defines the tasks, tools, and scoring, and a \emph{harness}, which is the agent program that solves a task, such as \nanorlm\ or Codex. Any taskset runs under any compatible harness. An environment can also script several agents, for example a solver and a judge, and each agent run adds one trace to the episode~\cite{primeintellect2026multiagent}.

\begin{figure}[!ht]
\centering
\begin{tikzpicture}[pi compact]
  \newcommand{\picomp}[6]{%
    \draw[#1] (#2,#3) rectangle ++(#4,22);
    \node[pi name] at (#2+#4/2,#3+14.4) {#5};
    \node[pi desc] at (#2+#4/2,#3+6) {#6};}
  \draw[pi box] (0,0) rectangle (104,122);
  \node[pi caps,anchor=west] at (6,114) {\picaps{prime sandbox}};
  \picomp{pi box,fill=white}{8}{74}{88}{harness}{nano-rlm \textperiodcentered\ codex}
  \picomp{pi box,fill=white}{8}{24}{88}{relay}{retries \textperiodcentered\ holds}
  \draw[pi both] (52,74) -- (52,46);
  \node[pi label,anchor=west] at (56,60) {localhost};
  \node[pi desc,anchor=west] at (8,9) {tools run here};
  \fill[pi raised] (134,0) rectangle (290,122);
  \node[pi caps,anchor=west] at (140,114) {\picaps{env worker}};
  \picomp{pi box,fill=white}{142}{78}{140}{interception server}{stop \textperiodcentered\ intercept \textperiodcentered\ tool gate}
  \picomp{pi box,fill=white}{142}{42}{140}{renderer}{extends prior token ids}
  \picomp{pi box,fill=white}{142}{6}{140}{trace}{message graph \textperiodcentered\ tokens}
  \draw[pi arrow] (212,78) -- (212,64);
  \draw[pi arrow] (212,42) -- (212,28);
  \node[pi caps,anchor=west] at (316,114) {\picaps{inference}};
  \picomp{pi box}{316}{78}{76}{router}{session-sticky}
  \picomp{pi infra}{316}{42}{76}{vLLM}{token-in, token-out}
  \draw[pi arrow] (354,78) -- (354,64);
  \draw[pi both] (96,35) -- (119,35) |- (142,89);
  \node[pi step] at (119,62) {1};
  \node[pi label,anchor=north] at (119,30) {tunnel};
  \node[pi step] at (222,71) {2};
  \draw[pi arrow] (282,58) -- (300,58) |- (316,89);
  \node[pi step] at (300,74) {3};
  \draw[pi arrow] (316,50) -- (282,50);
  \node[pi step] at (300,50) {4};
  \node[pi step] at (222,35) {5};
\end{tikzpicture}
\caption{\textbf{One model call of an agent rollout.} (1)~The harness calls its model API on localhost. The relay in the sandbox forwards the call through a tunnel to the interception server in the environment worker. (2)~The interception server runs the per-turn hooks of the task, and the renderer extends the token ids of the previous turn. (3)~The router keeps the session on one engine. (4)~The engine returns token ids and log-probabilities. (5)~The turn joins the trace, and the reply goes back to the harness.}
\label{fig:rollout-path}
\end{figure}
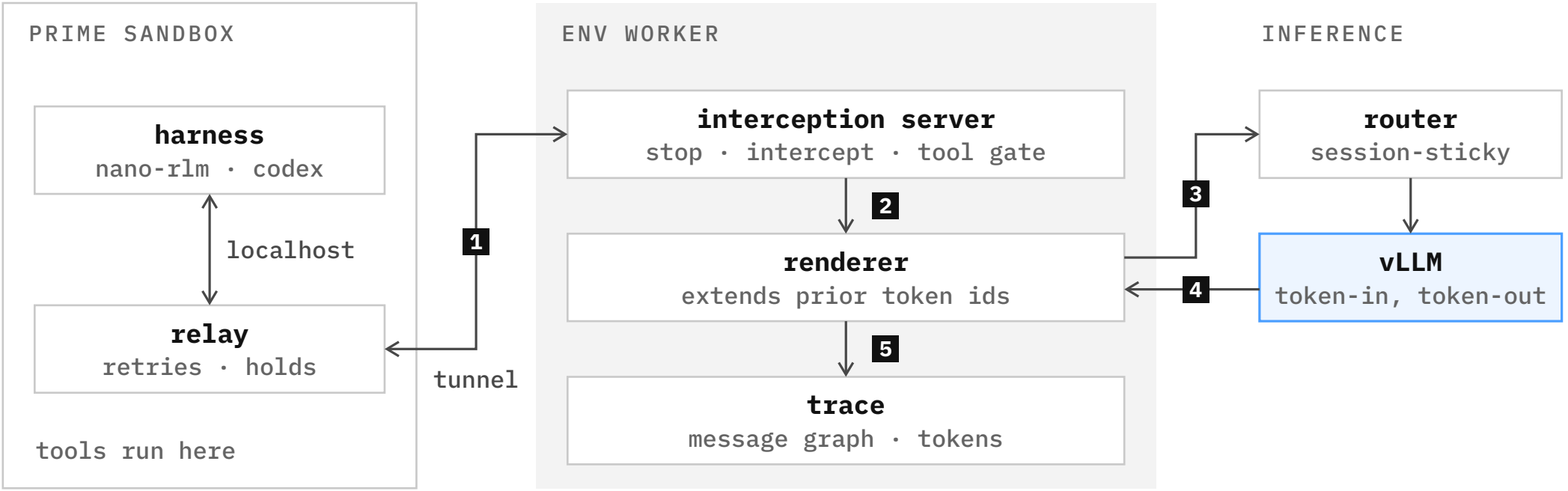

\Needspace{18\baselineskip}
\paragraph{Rollout infrastructure.} \verifiers\ makes no assumptions about what happens inside a harness, so it observes the rollout at the one interface that every harness shares: its model API (\Cref{fig:rollout-path}). The harness runs in its own Prime Sandbox and sends each model call to a relay on localhost. The relay forwards the call through a tunnel to an interception server in the environment worker. The interception server renders the call into token ids, sends it to the inference router with the session id, and returns the reply to the harness. The harness never sees token ids, but the trace records the exact token ids, log-probabilities, and routed experts of every turn. Because the environment worker builds the trace outside the sandbox, the agent cannot change its own trace.

\paragraph{One sample per branch.} A trace is a graph of messages, and each path from the root to a leaf is a \emph{branch}: one linear context of one agent. Each branch becomes one training sample. A new branch starts only where the context really diverges, at a compaction or a sub-agent call. A plain multi-turn rollout must therefore stay one branch, which requires that every prompt extends the previous turn token for token. The renderer guarantees this (\Cref{subsubsec:renderer}). With full re-rendering through a chat template, 64 SWE rollouts with Qwen3.5-35B-A3B broke 32 times and gave 77 samples, each of which recomputes its prefix in the trainer. With the renderer, they gave no breaks and 64 samples~\cite{primeintellect2026renderers}.

\paragraph{Per-turn hooks.} Because every turn passes through the interception server, a taskset can act on the rollout turn by turn. A \emph{stop} hook ends a rollout before the next model call, for example at a turn or token limit or when the agent has finished its task. An \emph{intercept} hook rewrites messages before the model or the harness sees them. Harnesses also ask the interception server before they execute a tool call, so a hook can block a tool call and return a replacement result. We use this for monitors that check each tool output and remove leaked solutions before they reach the agent~\cite{brand2026auditingpublicevals}. The environment worker also streams every new turn to the orchestrator, so we can watch rollouts live.

\paragraph{Agentic judging.} Deterministic graders such as unit tests are often too narrow: a test can assert one implementation detail and give zero reward to a valid solution. For such tasks, an agentic judge grades the solver~\cite{primeintellect2026multiagent}. After the solver finishes, a judge agent works in the solver's sandbox, or in a fresh sandbox with the solver's artifacts. It reads the solver trace, runs code to check the solution, and writes a verdict for each rubric criterion. The rubric for SWE tasks counts test tampering, hard-coded outputs, and special cases as not solved, and the final patch includes any edits to test files. A judge can also mark a task as defective, which removes it from training.

\paragraph{Pass-by-reference.} A batch holds thousands of rollouts of up to $256\mathrm{k}$ tokens each, so sending every sample through the orchestrator would concentrate memory and network traffic in one process. Sample bodies (tokens, log-probabilities, masks, routed experts) therefore stay in a rollout store next to each pool. The orchestrator handles only references and summaries, and each trainer rank fetches the bodies it needs. Orchestrator memory does not grow with rollout length.

\paragraph{Rollout checkpoints.}\label{subsubsec:fault-tolerance} Rollouts can run for up to 48 hours, so restarting them on every resume would waste days of generation. With each trainer checkpoint, the orchestrator also checkpoints its rollout pipeline. It saves a memory snapshot of every running sandbox together with the host-side state of its rollout, such as the trace and pending tool results. New model calls wait during the snapshot, so no reply crosses it. On resume, every process in the sandbox continues where it stopped, its model calls go to the new environment worker, and any open call is sent again. Finished agents of a multi-agent episode replay their saved traces. Saves take $30$\,s at the median and $136$\,s at p95.

\paragraph{Live configuration updates.} The control API in \primerl\ lets us change many settings while the run continues, without tearing it down. Examples are the data mixture and the length penalty weights (\Cref{subsubsec:length-penalty}). Checkpoints record these changes, so a resumed run persists them.

\subsection{CPU Infrastructure (Prime Sandboxes)}
\label{subsec:sandboxes}

In agentic RL, the sandbox holds the state that the agent acts on and isolates each rollout from all others. INTELLECT-3~\cite{primeintellectteam2025intellect3} trained with over $4{,}000$ concurrent sandboxes. To scale further, we rebuilt Prime Sandboxes~\cite{barabonkov2026sandboxes} on bare-metal machines across multiple data center providers, and both post-training and evaluation use it through \verifiers. During \INTELLECT\ training, it peaked at over $60{,}000$ concurrent sandboxes, served more than 80 million sandboxes in total, and completed over 200 million lifecycle operations (Appendix~\ref{app:sandboxes}).

\paragraph{Full virtual machines.} Each sandbox is a Linux microVM running under Cloud Hypervisor~\cite{cloudhypervisor}, with its own guest kernel and hardware-level isolation. Docker, systemd, background services, and nested virtualization therefore work as on a real machine.

\paragraph{Fast starts at scale.} Rollouts arrive in bursts over shifting images, about 2 million starts per day. Workers pull lifecycle operations (creates, snapshots, deletes) from the control plane, and placement scores only a small sample of candidate nodes per create, preferring nodes that already hold the image. With lazy image loading and cached post-boot VM snapshots, the system supports over $7{,}000$ creations per minute, and 95\% of starts during training restored a snapshot instead of booting from scratch (Appendix~\ref{app:sandboxes}).

\paragraph{Primitives for training and evaluation.} \INTELLECT\ post-training and evaluation rely on three sandbox primitives exposed through \verifiers. With \emph{network firewalling}, sandboxes boot with open egress so trusted setup code can install dependencies, and the harness applies the task's egress policy (open, deny-all, allowlist, or denylist) before the agent starts; offline tasks thus block external lookups and benchmark cheating in both training and evaluation (\Cref{sec:evaluations}). With \emph{pause and resume}, a snapshot saves a running microVM's memory and disk to object storage, so an interrupted rollout resumes mid-episode on the same or another node (\Cref{subsubsec:fault-tolerance}); training produced over 1.5 million snapshots. With \emph{private networking}, multi-service environments such as Docker Compose tasks run each service in its own sandbox on a shared private network with internal DNS, gang-scheduled onto one host so that traffic between services stays local; training created about $160{,}000$ such networks, with a median of three sandboxes each.

\subsection{Model Factory}
\label{subsec:model-factory}

We run every GPU workload of the pipeline on \href{https://www.primeintellect.ai/blog/introducing-model-factory}{Model Factory}~\cite{primeintellect2026modelfactory}, our platform for training and serving models on shared GPU clusters. RL training and the inference behind RL, data generation, and evaluation all run through it.

\paragraph{Scheduling.} A single command-line interface manages the compute and moves GPUs between workloads. The same cluster can therefore generate data, train a model, and serve its checkpoints for evaluation.

\paragraph{Reliability.} Health checks monitor every node. When a node fails, Model Factory replaces it and restarts the affected jobs from their latest checkpoint.

\Needspace{18\baselineskip}
\subsection{Data Factory}
\label{subsec:data-factory}
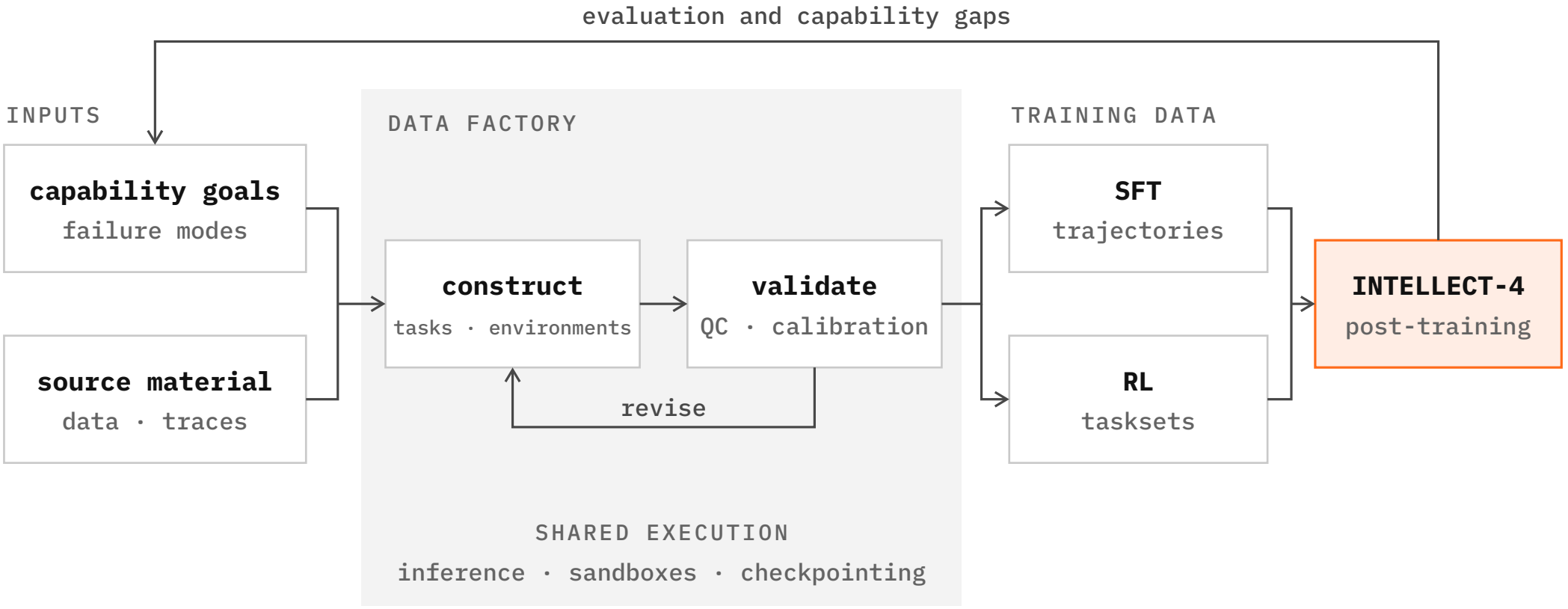
\begin{figure}[ht]
    \centering

    \begin{tikzpicture}[pi compact]
      \newcommand{\dfcomp}[6]{%
        \draw[#1] (#2,#3) rectangle ++(#4,32);
        \node[pi name] at (#2+#4/2,#3+20) {#5};
        \node[pi desc] at (#2+#4/2,#3+10) {#6};
      }
    
      \node[pi caps,anchor=west] at (0,123)
        {\picaps{inputs}};
    
      \dfcomp{pi box}{0}{84}{76}
        {capability goals}{failure modes}
    
      \dfcomp{pi box}{0}{36}{76}
        {source material}{data \textperiodcentered\ traces}
    
      \fill[pi raised] (90,0) rectangle (241,130);
      \node[pi caps,anchor=west] at (96,121)
        {\picaps{data factory}};
    
      \dfcomp{pi box,fill=white}{96}{60}{64}
        {construct}{{\fontsize{5.0}{6.2}\selectfont tasks \textperiodcentered\ environments}}
    
      \dfcomp{pi box,fill=white}{172}{60}{64}
        {validate}{QC \textperiodcentered\ calibration}
    
      \draw[pi arrow,-] (76,100) -- (84,100)
        -- (84,52) -- (76,52);
      \draw[pi arrow] (84,76) -- (96,76);
    
      \draw[pi arrow] (160,76) -- (172,76);
    
      \draw[pi arrow] (204,60) -- (204,45)
        -- (128,45) -- (128,60);
      \node[pi label] at (166,50) {revise};
    
      \node[pi caps] at (165.5,18)
        {\picaps{shared execution}};
      \node[pi desc] at (165.5,8)
        {inference \textperiodcentered\
         sandboxes \textperiodcentered\
         checkpointing};
    
      \node[pi caps,anchor=west] at (253,123)
        {\picaps{training data}};
    
      \dfcomp{pi box}{253}{84}{65}
        {SFT}{trajectories}
    
      \dfcomp{pi box}{253}{36}{65}
        {RL}{tasksets}
    
      \draw[pi arrow] (236,76) -- (246,76)
        |- (253,100);
      \draw[pi arrow] (246,76)
        |- (253,52);
    
      \dfcomp{draw=piaccent,fill=piaccent!12,line width=.6pt}{330}{60}{62}
        {INTELLECT-4}{post-training}
    
      \draw[pi arrow,-] (318,100) -- (324,100)
        -- (324,52) -- (318,52);
      \draw[pi arrow] (324,76) -- (330,76);
    
      \draw[pi arrow] (361,92) -- (361,142)
        -- (38,142) -- (38,116);
      \node[pi label] at (199.5,148)
        {evaluation and capability gaps};
    
    \end{tikzpicture}

    \caption{\textbf{Data Factory architecture.}
    Unified pipeline for generating, validating, and curating
    RL environments and SFT trajectories. Feedback from validation
    and downstream model evaluation guides subsequent environment and
    task generation.}

    \label{fig:data-factory}
\end{figure}

Our SFT and RL data was curated in-house by our automated environment and task generation pipeline (\emph{Data Factory}, \Cref{fig:data-factory}), which shares the inference and sandbox infrastructure described in \Cref{subsec:prime-rl,subsec:sandboxes}. Data Factory provides shared components for trace analysis, failure-mode mining, environment synthesis, task generation, and quality control. These components support task synthesis across software engineering, terminal administration, enterprise knowledge work, web search, and hardware design.

\paragraph{Task creation.}
Our data pipelines are designed around target capabilities and the failure modes observed in model behavior. Pipelines can compose domain-specific seeding with automated task generation to produce realistic environments, taxonomies, instructions, and corresponding verifiers.

We decompose task construction into specialized stages, including task proposal, implementation, independent execution, and review. Separating authoring from validation allows independent agents to identify defects that the original author may not anticipate, such as ambiguous instructions, missing dependencies, inconsistent states, and incomplete or overly restrictive tests. Detected defects are routed back to the relevant construction stage for revision. Feedback accumulated across generation cycles enables the pipelines to refine both individual tasks and the underlying task generation strategies over time.

\paragraph{Difficulty calibration.}
Even well-constructed and reliably verified tasks may provide limited learning signals if they are too easy or too difficult for the current policy. Policy-matched difficulty calibration therefore matters for rollout efficiency, as zero-variance reward groups provide no reward-derived learning signal under group-relative RL objectives.

Data Factory uses our inference stack to calibrate task difficulty empirically through repeated solver rollouts under reference policies. By measuring difficulty relative to the reference policy, harness, and reasoning effort, we curate training mixtures that balance task diversity and difficulty while maintaining informative learning signal. For synthetic SWE tasks, this calibration yields three difficulty bands (\Cref{tab:swe-difficulty}).

Difficulty calibration is an ongoing process rather than a
one-time filtering step. As the policy improves, previously
challenging tasks may become saturated, while
unsolved tasks may become solvable.

\paragraph{Verifier design and quality control.}
Our data pipelines prioritize task validity and reward reliability. Our pipelines combine deterministic checks, model-based audits, and analysis of rollouts to identify overly permissive or restrictive graders, ambiguous instructions, unsolvable tasks, environment deficiencies, and discrepancies between intended behavior and rewards. We use these findings to filter out or repair tasks, graders, and environments and iteratively improve the underlying pipeline itself.

To mitigate reward hacking, we prioritize verification against observable outcomes and final environment state rather than the agent's self-reported success. Wherever applicable, hidden tests, reference artifacts, and privileged grading state are isolated from the solver. Leakage checks, adversarial testing, and semantic audits help identify information leakage and exploitable dependencies between intended task objective and the implemented reward function.

\paragraph{Durable workflow execution.}
Large-scale data generation campaigns are long-running, with
environment construction, auditing, and calibration imposing
varying demands on inference and sandbox resources. Data Factory orchestrates these workloads as asynchronous, dependency-aware workflows with independent concurrency controls.

Checkpointing intermediate results and execution state enables recovery from failures without repeating completed work, while supporting mid-run pipeline adjustments. Versioned task specifications, environment artifacts, and solver trajectories ensure traceability and reproducibility of validation and calibration results. Appendix~\ref{app:data-factory} describes the underlying job system.

\paragraph{Training data-generation agents.}
Because Data Factory is built on the same rollout engine used for large-scale training and evaluation, trajectories collected during environment construction can be repurposed to evaluate and train the data-generation agents themselves.

Environment construction is itself a verifiable task: artifacts produced by a builder agent can be assessed through downstream execution, verifier audits, and independent solver rollouts. Successful construction trajectories provide supervision for SFT, while verifiable outcomes provide a basis for reinforcement learning on the data generation process itself.

\section{\INTELLECT\ Training}
\label{sec:intellect-4-training}

\subsection{Model, Renderer, and RLM Harness}

\subsubsection{Base model selection}
\label{subsubsec:base-model}

\begin{figure}[!ht]
\centering
\begingroup
\tikzset{
  loss panel/.style={pi,x=3.24pt,y=1420pt,font=\piplotfont},
  post/.style={pi point,rectangle,fill=piseries!55},
  point label/.style={anchor=west,inner sep=.65pt},
  end label/.style={point label,anchor=east},
}
\newcommand{\losssegment}[3]{%
  \foreach \tick in {#3}{
    \draw[pi rule] (7,\tick) -- ++(-2pt,0);
    \node[pi tick,left=3pt] at (7,\tick) {\tick};
  }
  \draw[pi rule] (7,#1) -- (7,#2);
}
\newcommand{\lossaxes}[7]{%
  \losssegment{#2}{#3}{#4}
  \draw[pi rule] (7,#2) -- (58,#2);
  \foreach \tick in {10,20,...,50}{
    \draw[pi rule] (\tick,#2) -- ++(0,-2pt);
    \node[pi tick,below=3pt] at (\tick,#2) {\tick};
  }
  \node[pi tick,below=13pt] at (32.5,#2) {Active parameters (B)};
  \draw[pi rule] (7,#3) ++(-2.5pt,-1.3pt) -- ++(5pt,2.6pt);
  \begin{scope}[shift={(0,{#3-#5})},yshift=6pt]
    \losssegment{#5}{#5+0.018}{#6}
    \draw[pi rule] (7,#5) ++(-2.5pt,-1.3pt) -- ++(5pt,2.6pt);
    \node[post] at (12,#7) {};
    \node[point label] at (15,#7) {Inkling Small (#7)};
    \node[pi panel,anchor=south west]
      at ([yshift=6pt]7,{#5+0.018}) {UncheatableEval #1 (bits/byte)};
  \end{scope}
}
\newcommand{\modelpoints}{%
  \foreach \key in {step,super,trinity,pro,ultra} \node[pi point] at (\key) {};
  \node[pi focus] at (flash) {};
  \node[post] at (inkling) {};
  \node[post] at (jul) {};
  \node[point label,xshift=6.6pt] at (trinity) {Trinity Large};
  \node[point label,xshift=4pt] at (inkling) {Inkling};
  \node[point label,xshift=6.6pt,yshift=4pt,text=piaccentink] at (flash) {\bfseries DeepSeek-V4-Flash};
}
\begin{tikzpicture}[loss panel]
  \lossaxes{All}{0.465}{0.552}{0.48,0.50,0.52,0.54}{1.046}{1.05,1.06}{1.05684}
  \coordinate (step) at (11,0.52340);
  \coordinate (super) at (12,0.51498);
  \coordinate (flash) at (13,0.49185);
  \coordinate (trinity) at (13,0.53934);
  \coordinate (pro) at (49,0.47635);
  \coordinate (ultra) at (55,0.48370);
  \coordinate (inkling) at (41,0.54551);
  \coordinate (jul) at (13,0.51971);
  \draw[pi frontier] (step) -- (super) -- (flash) -- (pro);
  \modelpoints
  \node[point label,xshift=13.2pt,yshift=5pt] at (step) {Step 3.5 Flash};
  \node[point label,xshift=6.6pt] at (jul) {DeepSeek-V4-Flash-0731};
  \node[point label,xshift=9.9pt,yshift=-4pt] at (super) {Nemotron 3 Super};
  \node[end label,yshift=-7pt] at (pro) {DeepSeek-V4-Pro};
  \node[end label,xshift=-4pt,yshift=3pt] at (ultra) {Nemotron 3 Ultra};
\end{tikzpicture}\hfill
\begin{tikzpicture}[loss panel]
  \lossaxes{Code}{0.265}{0.352}{0.28,0.30,0.32,0.34}{0.486}{0.49,0.50}{0.49288}
  \coordinate (step) at (11,0.32210);
  \coordinate (super) at (12,0.31088);
  \coordinate (flash) at (13,0.29833);
  \coordinate (trinity) at (13,0.34561);
  \coordinate (pro) at (49,0.28496);
  \coordinate (ultra) at (55,0.28270);
  \coordinate (inkling) at (41,0.32935);
  \coordinate (jul) at (13,0.29309);
  \draw[pi frontier] (step) -- (super) -- (flash) -- (pro) -- (ultra);
  \modelpoints
  \node[point label,xshift=13.2pt] at (step) {Step 3.5 Flash};
  \node[point label,xshift=9.9pt] at (super) {Nemotron 3 Super};
  \node[point label,xshift=4pt,yshift=-14pt] at (jul) {DeepSeek-V4-Flash-0731};
  \node[end label,xshift=18pt,yshift=13pt] at (pro) {DeepSeek-V4-Pro};
  \node[end label,yshift=-7pt] at (ultra) {Nemotron 3 Ultra};
\end{tikzpicture}%
\endgroup
\caption{\textbf{Base model selection.} Active parameters approximate compute per token. The dashed line traces the base models' Pareto frontier. The orange diamond marks DeepSeek-V4-Flash-Base. Squares show post-trained checkpoints. Both $y$-axes break below Inkling Small.}
\label{fig:base-models}
\end{figure}
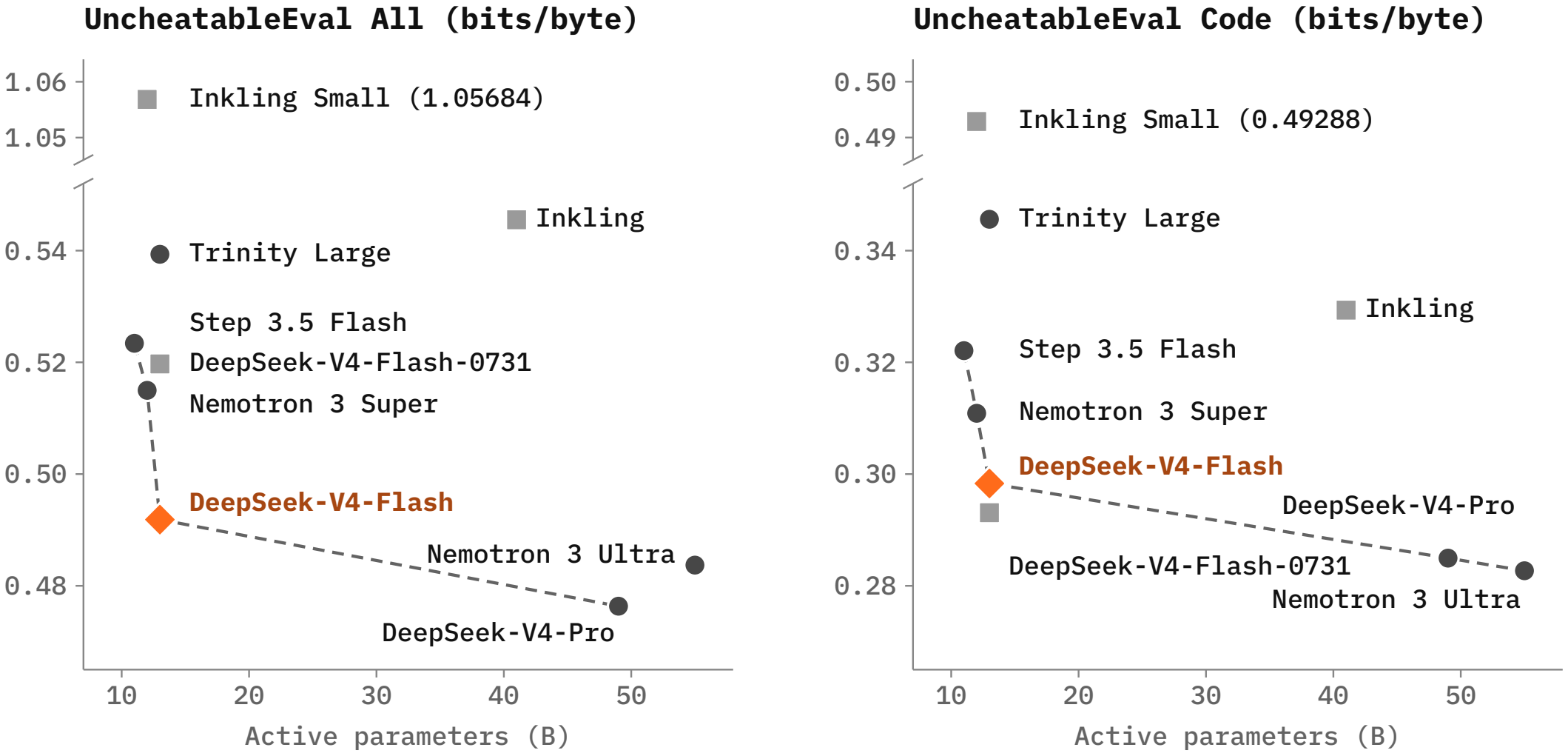

We test each base model on next-token prediction, its pretraining objective, without requiring instruction following or tool use. \href{https://huggingface.co/datasets/Jellyfish042/UncheatableEval-2026-10}{UncheatableEval}~\cite{tan2026uncheatable} samples recent arXiv papers, GitHub code, and other new material to limit overlap with pretraining data. We report loss in bits per byte to compare models with different tokenizers. Among base models with similar active parameter counts, DeepSeek-V4-Flash-Base has the lowest held-out loss (\Cref{fig:base-models}), so we choose it for post-training.

\Needspace{15\baselineskip}
\subsubsection{Renderer}
\label{subsubsec:renderer}

The renderer defines the token-level serialization of interactions between \INTELLECT\ and its environment, enforcing structural separation between agent outputs and environment observations. This has two goals: to make the model more adversarially robust, and to make it a more coherent agent that can handle rich interactions with its environment.

\begin{figure}[!ht]
\centering
\providecolor{tagstruct}{HTML}{B03A2E}
\providecolor{tagchan}{HTML}{1F5FAD}
\providecolor{tagfield}{HTML}{4E7A27}
\begin{tikzpicture}[pi]
  \tikzset{pi body/.style={font=\pifont\fontsize{5.4}{7}\selectfont\frenchspacing,text=piink}}
  \newcommand{\ro}[1]{{\fontseries{b}\selectfont #1}}
  \newcommand{\ch}[1]{\textcolor{tagchan}{\fontseries{b}\selectfont #1}}
  \newcommand{\ky}[1]{\textcolor{tagfield}{#1}}
  \newcommand{\st}[1]{\textcolor{tagstruct}{#1}}
  \newcommand{\rs}[1]{\textcolor{pimuted}{#1}}
  \newcommand{\sep}{\textperiodcentered}
  \newcommand{\msg}[4]{%
    \draw[pi box,fill=white] (#1,#3) rectangle (#2,#3+12);
    \node[pi body,anchor=base west] at (#1+5,#3+4) {#4};}
  \newcommand{\turn}[6]{%
    \fill[pi raised] (#1,#3) rectangle (#2,#3-27);
    \node[pi body,anchor=base west] at (#1+5,#3-6.5) {#4};
    \node[pi body,anchor=base west] at (#1+5,#3-14.5) {#5};
    \node[pi body,anchor=base west] at (#1+5,#3-22.5) {#6};}
  \newcommand{\envblock}[2]{%
    \draw[draw=tagstruct,line width=.5pt] (202,#1) rectangle (392,#2);
    \node[pi body,anchor=base west] at (207,#1-6.5) {\st{<|environment|>}};}

  \node[pi caps,anchor=base west] at (0,-6) {\picaps{role-based \sep\ chat completions}};
  \node[pi caps,anchor=base west] at (202,-6) {\picaps{intellect-4 renderer}};
  \node[pi caps,anchor=base east] at (392,-6)
    {\textcolor{tagstruct}{\picaps{structure}}\quad
     \textcolor{tagchan}{\picaps{channel}}\quad
     \textcolor{tagfield}{\picaps{field}}};

  \msg{0}{190}{-32}{\ro{system} You are a research agent. Tools: bash, search}
  \msg{0}{190}{-47}{\ro{user} Is our pinned torch version supported?}
  \turn{0}{190}{-55}{\ro{assistant}}
    {reasoning\_content: "Check both in parallel."}
    {tool\_calls: [bash(command), search(query)]}
  \msg{0}{190}{-108}{\ro{tool} torch==2.4.1}
  \msg{0}{190}{-123}{\ro{tool} Supported: 2.6, 2.7, 2.8}
  \msg{0}{190}{-138}{\ro{user} Also check CUDA.}
  \turn{0}{190}{-146}{\ro{assistant}}
    {reasoning\_content: "2.4.1 is out of support."}
    {content: "No: torch 2.4.1 is no longer supported."}

  \envblock{-10}{-51}
  \msg{206}{388}{-32}{\ch{system} You are a research agent. Tools: \ky{bash}, \ky{search}}
  \msg{206}{388}{-47}{\ch{user}\sep\ky{alice} Is our pinned torch version supported?}
  \turn{202}{392}{-55}{\rs{Check both in parallel.}}
    {\ch{tool}\sep\ky{bash}(command) \ch{tool}\sep\ky{search}(query)}
    {\st{<|return|>}}
  \envblock{-86}{-142}
  \msg{206}{388}{-108}{\ch{tool}\sep\ky{bash} torch==2.4.1}
  \msg{206}{388}{-123}{\ch{tool}\sep\ky{search} Supported: 2.6, 2.7, 2.8}
  \msg{206}{388}{-138}{\ch{user}\sep\ky{bob} Also check CUDA.}
  \turn{202}{392}{-146}{\rs{2.4.1 is out of support.}}
    {\ch{user} No: torch 2.4.1 is no longer supported.}
    {\st{<|return|>}}
\end{tikzpicture}
\caption{\textbf{Role-based messages vs.\ the \INTELLECT\ renderer.} The same episode as role-based messages in the Chat Completions style (left) and as rendered by the \INTELLECT\ renderer (right). The renderer groups environment items into blocks, keys each item to a specific tool or user, and leaves the agent turn untagged until \ctag{return} to prevent cut-off reasoning. \Cref{lst:renderer-episode} shows the exact token sequence.}
\label{fig:renderer}
\end{figure}
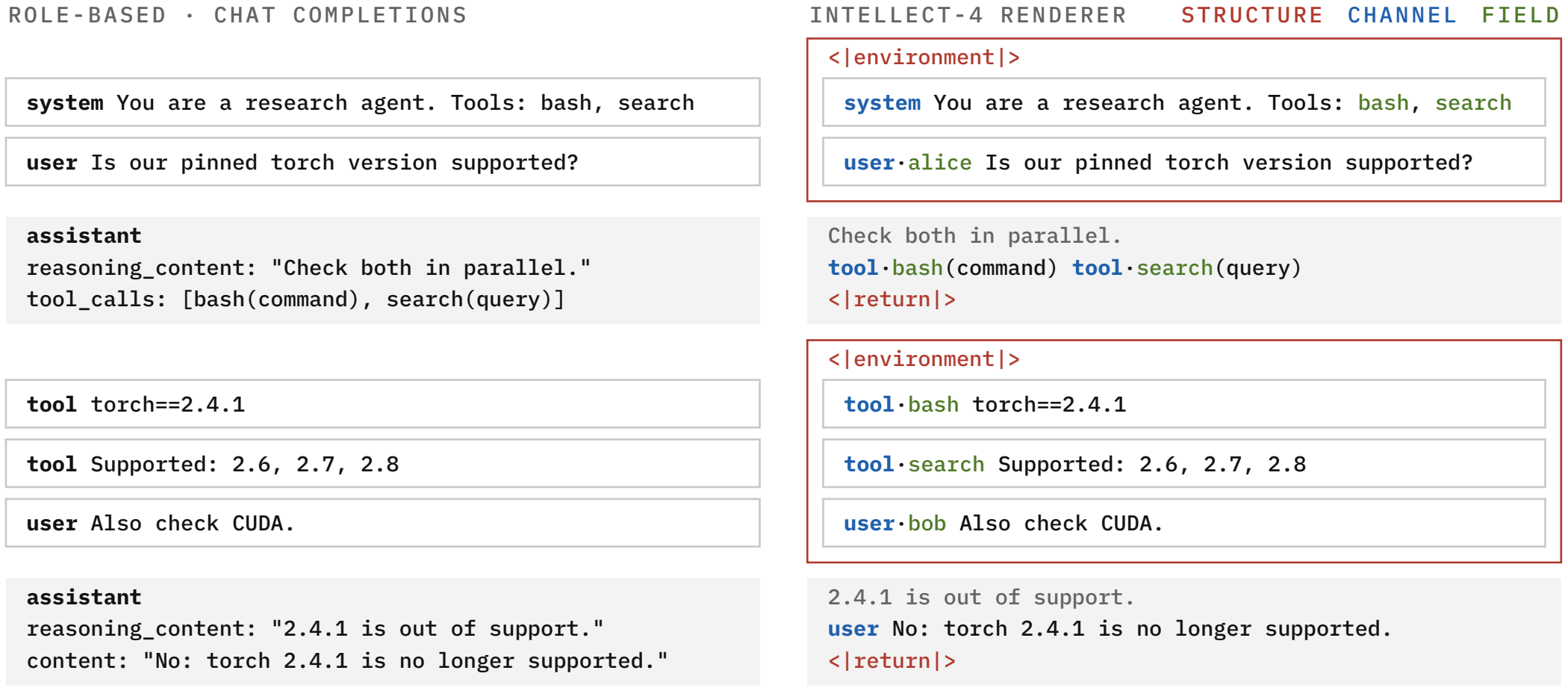

The renderer structures a conversation like an XML document, with three kinds of tags. \textcolor{tagstruct}{Structure} tags separate the agent from its environment: at the top level, \ctag{environment} blocks alternate with agent turns, and \ctag{return} ends each agent turn. \textcolor{tagchan}{Channel} tags (\ctag{system}, \ctag{user}, \ctag{tool}) mark whom an item comes from or goes to. \textcolor{tagfield}{Field} tags (\ctag{name}, \ctag{content}, \ctag{metadata}, \ctag{arg}) hold the parts of each item. A conversation is therefore a tree with an explicit structure, not a flat stream of role-prefixed messages (\Cref{fig:renderer}). Each tag is a single special token that takes a reserved slot of the base model's vocabulary and is trained from scratch (\Cref{tab:chat-tokens}).

We implement the renderer in Python with the \renderers\ library instead of a Jinja chat template. It takes standard Chat Completions messages as input and returns token IDs and a loss mask directly, rather than a string that is tokenized afterwards. Three design choices follow from the two goals above.

\paragraph{Agent--environment isolation.} Everything that the agent did not generate goes into an \ctag{environment} block. The agent turn itself has no opening tag, so its untagged text is reasoning. The system channel is one-way. The user and tool channels are two-way: the environment sends user messages and tool outputs, and the agent answers with \ctag{user} messages and \ctag{tool} calls. A \ctag{name} tag keys each item to a specific user or tool. One environment block can group items from several channels and keys, so parallel tool outputs and messages from several users arrive together (\Cref{lst:renderer-episode}).

\paragraph{Prompt-injection safety.} Separating prompts from data is a known defense against prompt injection~\cite{chen2024struq}, and our renderer enforces a separation at the token level. User messages and tool outputs can contain any text, including strings that look like special tags. Only the renderer can emit structural tokens, and it encodes all content as plain text. A literal \ctag{return} inside a tool output, for example, never becomes the control token (\Cref{lst:chat-injection}), so content cannot inject structure into the conversation. A Jinja template renders to a string that is tokenized afterwards, so it cannot give this guarantee.

\paragraph{Append-only rendering.} A rendered conversation only grows at its end: the renderer never adds, removes, or rewrites earlier tokens. It keeps the reasoning of every earlier turn in context and puts no whitespace between tags. Each prompt is therefore an exact prefix of the next one, so long agentic episodes tokenize incrementally and every turn reuses the prefix cache of the previous one.

The renderer is designed for multi-party agentic workflows involving concurrent users, peer agents, tools, and asynchronous events. In that setting, many users, peer agents, tools, and events act on the agent at the same time, often in parallel. Keyed channels already express several users and parallel tool calls. The same structure extends to channels for peer agents and for events such as timers, and to keys on the agent's own messages, so that the agent can address a specific user or agent. Harnesses, environments, and inference servers, including ours, exchange conversations through the OpenAI Chat Completions schema, which has fixed roles and no recipient field. Encoding the missing structure in message content would break the injection guarantee. These channels therefore need a co-design of the common API schemas, not only of the renderer. Supporting these channels broadly will require standardizing API schemas with first-class sender, recipient, and event fields across model providers, inference engines, and harnesses.

\subsubsection{Agent Harness}
\label{subsubsec:harness}

\begin{figure}[!ht]
\centering
\begin{tikzpicture}[pi compact,
    component/.style={pi box,fill=white},
    detail/.style={pi label,text=pimuted,align=center}]
  \draw[pi infra] (0,94) rectangle (96,218);
  \node[pi name] at (48,209) {Inference};
  \node[pi desc] at (48,200) {Sticky KV per agent};
  \draw[component] (5,167) rectangle (91,192);
  \node[pi name] at (48,184) {Session router};
  \node[pi desc] at (48,175) {X-ACP-Agent-Session-ID};
  \draw[pi arrow] (48,167) -- (48,153);
  \draw[component] (5,120) rectangle (91,153);
  \node[pi name] at (48,145) {vLLM engines};
  \node[detail] at (48,132) {Chat Completions SSE\\Idempotency-Key};
  \node[detail] at (48,107) {Supervisor pool:\\4 concurrent calls};

  \fill[pi raised] (0,0) rectangle (96,80);
  \node[pi name,anchor=west] at (5,71) {verifiers};
  \node[pi desc,anchor=east] at (91,71) {ACP host};
  \draw[component] (5,30) rectangle (91,62);
  \node[pi name] at (48,54) {Semantic DAG + trace};
  \node[detail] at (48,41) {Visualize forks, train\\on failed compaction};
  \node[detail] at (48,15) {10M token cap\\format\_violation: $-1$};

  \fill[pi raised] (120,166) rectangle (276,218);
  \node[pi name,anchor=west] at (125,210) {Root agent};
  \node[pi desc,anchor=east] at (271,210) {Depth 0: ipython, wait};
  \draw[pi both] (191,187) -- (205,187);
  \draw[pi box] (120,63) rectangle (276,146);
  \node[pi name,anchor=west] at (125,138) {SessionTreeSupervisor};
  \node[pi desc,anchor=east] at (271,138) {Central kernel};
  \foreach \x/\y/\w/\name/\body in {
      158/187/66/RLMEngine/{Model loop, log,\\compaction},
      238/187/66/IPython kernel/{Persistent state,\\editing, PTC},
      160/116/71/Capability broker/{Unix socket,\\rlm.* syscalls},
      236/116/71/Scheduler/{4-slot depth FIFO\\10M token budget},
      160/83/71/Inbox + sleep/{Pull, wait(),\\wake on events},
      236/83/71/Watches + DAG/{Agent, job, path,\\causal edges}}{
    \draw[component] (\x-\w/2,\y-15) rectangle ++(\w,30);
    \node[pi name] at (\x,\y+7) {\name};
    \node[detail] at (\x,\y-5) {\body};
  }
  \fill[pi raised] (120,0) rectangle (276,43);
  \node[pi name,anchor=west] at (125,35) {Managed execution};
  \node[pi desc,anchor=east] at (271,35) {Survives restarts};
  \foreach \x/\name/\body in {148/Shell jobs/{rlm.shell\\16 MiB},
      198/Services/{Detached\\daemons},248/{MCP/search}/{Isolated\\keys}}{
    \draw[component] (\x-23,4) rectangle (\x+23,28);
    \node[pi name] at (\x,22) {\name};
    \node[detail] at (\x,12) {\body};
  }

  \fill[pi raised] (306,0) rectangle (396,218);
  \node[pi name] at (351,209) {Sub-agents};
  \node[pi desc] at (351,200) {Depth 1 to max\_depth};
  \foreach \y/\mode/\body in {
      163/One-shot/{Answers, posts\\agent.completed,\\then exits},
      100/Persistent/{Sleeps with no slot,\\wakes on send/steer}}{
    \draw[component] (311,\y-29) rectangle (391,\y+29);
    \node[pi name] at (351,\y+20) {\mode};
    \node[pi label,anchor=west] at (315,\y+5) {RLMEngine};
    \draw[pi both] (351,\y+5) -- (362,\y+5);
    \node[pi label,anchor=east] at (387,\y+5) {Kernel};
    \node[detail] at (351,\y-13) {\body};
  }
  \node[pi name] at (351,56) {N concurrent agents};
  \node[detail] at (351,29) {Separate kernels\\and ledgers\\[3pt]Shared workspace,\\Git guard\\[3pt]Cleanup on parent exit};

  \draw[pi both] (96,185) -- (120,185) node[midway,pi step] {1};
  \node[pi label] at (108,194) {SSE};
  \node[pi label] at (108,176) {turns};
  \draw[pi both] (158,166) -- (158,146) node[midway,pi step] {2};
  \node[pi label,anchor=west,align=left] at (164,156) {slots, wake,\\notices};
  \draw[pi both] (238,166) -- (238,146);
  \node[pi label,anchor=west,align=left] at (243,156) {rlm.*\\syscalls};
  \draw[pi arrow] (276,115) -- (306,115) node[midway,pi step] {3};
  \node[pi label,align=center] at (291,129) {spawn,\\steer};
  \draw[pi arrow] (306,90) -- (276,90);
  \node[pi label] at (291,97) {reports};
  \node[pi label] at (291,83) {rlm.*};
  \draw[pi arrow] (190,63) -- (190,43);
  \draw[pi arrow] (206,43) -- (206,63);
  \node[pi step] at (198,53) {4};
  \node[pi label,anchor=east] at (186,53) {jobs, daemons, MCP};
  \node[pi label,anchor=west] at (210,53) {events, outputs};
  \draw[pi both] (96,71) -- (120,71) node[midway,pi step] {5};
  \node[pi label] at (108,80) {DAG};
  \node[pi label] at (108,62) {config};
  \draw[pi arrow,dashed] (351,218) -- (351,232) -- (48,232) -- (48,218);
  \node[pi step] at (198,232) {6};
  \node[pi label] at (198,240) {Sub-agent SSE calls: one sticky KV prefix per session};
\end{tikzpicture}
\caption{\textbf{\nanorlm\ architecture.}
\textbf{(1)}~The root agent sends its model calls through the session-sticky router and runs code in its persistent IPython kernel.
\textbf{(2)}~The engine and the kernel both connect to a central supervisor, which schedules model calls, tracks the token budget, and delivers notices.
\textbf{(3)}~The supervisor starts and steers sub-agents and routes their reports to the inbox of their parent.
\textbf{(4)}~Background jobs, services, and tools that need credentials run under the supervisor, so they outlive cells and kernel restarts.
\textbf{(5)}~\verifiers\ configures the rollout and collects the trace of all agents.
\textbf{(6)}~Each sub-agent sends its model calls under its own session ID, so every agent keeps its own KV prefix.}
\label{fig:rlm-architecture}
\end{figure}
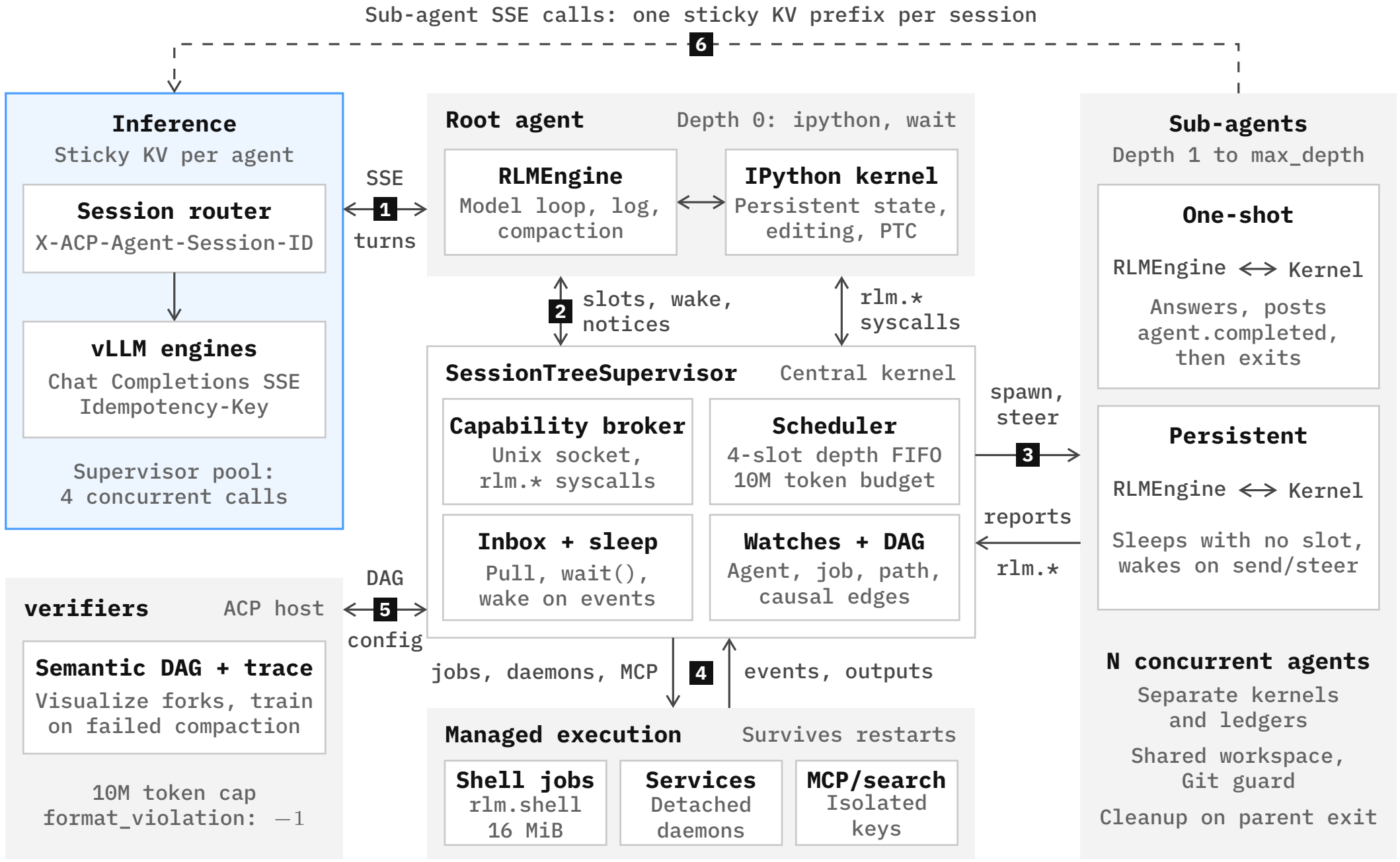

\INTELLECT\ is co-trained natively for \primeagent~\cite{karten2026prime}, our recursive language model (RLM) harness~\cite{zhang2025rlm} for long-horizon work (\Cref{subsec:eval-harness}). During training in \verifiers, we run \nanorlm, the lightweight training counterpart of \primeagent\ that shares the same persistent Python kernel, programmatic tool calling, and recursive sub-agent design while omitting interactive consumer features, alongside additional harnesses so the policy generalizes across tool interfaces. \Cref{fig:rlm-architecture} shows the core design, and Appendix~\ref{app:harness} gives the full interface and default limits.

\Needspace{7\baselineskip}
\paragraph{Architecture: agents as processes, supervisor as kernel.}
\nanorlm\ treats agents like user processes and coordinates them with one central supervisor, which plays the role of an operating system kernel~\cite{mei2024aios}:
\begin{itemize}
    \item \emph{Engine:} runs the model loop of one agent, including retries and context compaction, and records the conversation in an append-only log. API keys and other secrets stay in the engine and never enter a Python kernel.
    \item \emph{Persistent IPython kernel:} each agent has its own kernel. Variables, imports, loaded data, and helper functions survive across turns and context compactions.
    \item \emph{Central supervisor:} lives outside every Python kernel, so its state survives kernel crashes and compactions. It owns the sub-agents and their inboxes, background jobs and services, and the tools that need credentials, such as web search and MCP servers. It also schedules the model calls of all agents. Code in a kernel reaches the supervisor through a small asynchronous Python API.
\end{itemize}
For environments that need a hard separation between harness and task, \nanorlm\ also supports \emph{split execution}. The engines, credentials, and supervisor stay on the harness side, while kernels, jobs, and services run inside the task container or VM. The agent loop therefore continues even if a tool call crashes the execution environment, for example by running out of memory.

\paragraph{Programmatic tool calling.}
The model sees only two native tools: \texttt{ipython}, which runs Python code, and \texttt{wait}, which pauses until something happens. It makes at most one native tool call per step. All other tools are Python functions inside the persistent kernel, so the model acts by writing code~\cite{wang2024codeact}:
\begin{itemize}
    \item \emph{Built-in tools:} file editing and shell commands are available by default. Web search and page fetching are optional and follow the same interface.
    \item \emph{On-demand MCP tools:} the supervisor connects to all attached MCP servers and indexes their tools without putting the tool schemas into the prompt. The model searches this index from Python and loads only the tools it needs. Server addresses and credentials never reach the kernel.
    \item \emph{Tool packages and skills:} Python packages installed on the host add more functions, and skill folders advertise workflow instructions in the system prompt.
\end{itemize}
In a single step, the model can write loops, parse large outputs, apply several edits, or run many tools and sub-agents concurrently. Intermediate results stay in Python variables instead of passing through the context window. Programmatic sub-agent invocation enables \nanorlm\ to parallelize independent subtasks across long-horizon workflows.

\paragraph{Recursive sub-agents and agent-to-agent communication.}
Any agent can start a sub-agent with one Python call, up to a maximum depth. A sub-agent has its own engine, kernel, and conversation. It shares the workspace with its parent and runs concurrently with it. All agents of a rollout share a pool of four slots for model calls. Agents closer to the root go first, and an agent that runs a tool or waits does not hold a slot. This bounds the number of concurrent model calls from one rollout while many agents still make progress.

Sub-agents have two lifetimes. A one-shot sub-agent runs until its final answer, reports it to the inbox of its parent, and exits. A persistent sub-agent becomes idle after it answers. It keeps its conversation and its live kernel, holds no inference slot, and wakes up when follow-up work arrives.

Communication follows the parent--child hierarchy, with no direct messages between siblings. A parent can queue an instruction for a child, or steer it at its next step without interrupting running code. A child can send findings, blockers, or questions to its parent before it finishes. A parent can also inspect the history of a running child, collect its result, or cancel it together with its descendants.

\paragraph{Event-driven execution, sleep/wake, inbox, and watches.}
Long-horizon tasks often run sub-agents, test suites, builds, and servers in the background. Instead of making the model spend turns on polling loops, the supervisor delivers events in three ways:
\begin{itemize}
    \item \emph{Pull-based inbox:} every agent has an inbox. When a new event arrives, the supervisor adds only a short notice with the number of unread events to the conversation. The model then reads the events it needs, so large outputs do not flood the context.
    \item \emph{Sleep and wake:} when nothing can be done until background work finishes, an agent calls \texttt{wait} and goes to sleep, which frees its kernel and its inference slot. A new event or an instruction from its parent wakes it immediately.
    \item \emph{Subscriptions:} an agent can watch a sub-agent, a background job, or a file path. The supervisor then sends short references to new activity instead of the raw content. A parent can use this to monitor and steer long-running children.
\end{itemize}
Background jobs end with the agent that owns them. Detached services survive the end of the session, for tasks that are graded against a running server.

\paragraph{Context compaction and unbounded horizon.}
Long tasks outgrow any context window. Shortly before the window is full, \nanorlm\ therefore compacts the conversation: the model writes a handoff summary and continues in a fresh context that starts from it. The Python kernel, the sub-agents, and all background work stay alive. The full conversation also stays on disk, so the model can look up earlier turns and exact tool outputs from Python. There is no fixed limit on the number of compactions, so a rollout is bounded by its token budget and not by the context window. If a reply runs into the end of the window, \nanorlm\ keeps the partial reply, compacts immediately, and asks the summary to record where the reply stopped.

The compaction request preserves the active tool definitions, so each summary stays trainable as a direct sequence extension. When headroom is tight, it trims older context progressively (Appendix~\ref{app:harness-compaction}). Training on summaries with RL has also been shown to help long-horizon agents~\cite{li2026compactionrl,lu2025summarization}. In training, the model gets a single attempt at each summary: an unusable summary ends the rollout as a format violation with reward $-1$ (\Cref{subsubsec:length-penalty}) while keeping those tokens trainable so the policy learns to compact reliably on its first attempt.

\paragraph{Tracing and bounded rollouts.}
Every model call carries the ID of its agent session. The router uses this ID to keep each agent on its own prefill/decode pair (Section~\ref{subsubsec:inference}). \nanorlm\ also reports how calls relate to each other across sub-agents, messages, and compactions, so \verifiers\ can rebuild and visualize a multi-agent rollout as one graph. To keep large-scale rollouts bounded, all agents of a rollout share one token budget. Failed model calls are retried, and a crashed kernel restarts without losing the state of the supervisor.

\subsection{Training Data and Environments}
\label{subsec:environments-data}

\INTELLECT\ post-training uses two datasets built on shared executable environments (\Cref{subsec:data-factory}): a collection of supervised fine-tuning (SFT) trajectories and a training mixture of verifiable RL tasksets. The SFT trajectories span \texttt{low}, \texttt{high}, and \texttt{max} reasoning efforts, while RL samples the same tasksets across all three efforts. The SFT dataset also incorporates trajectories from external-contributor environments developed through the Prime Intellect RL Residency fellowship~\cite{muller2026residency} (Appendix~\ref{app:sft-residency}).

\subsubsection{Supervised Fine-Tuning Data}
\label{subsubsec:data-sft}

The SFT dataset contains $5{,}257{,}333$ training sequences across $202$ tasksets and $375$ \texttt{\{taskset, harness, effort\}} subsets. Formatted with the \INTELLECT\ renderer (\Cref{subsubsec:renderer}), it totals $74.0\,\mathrm{B}$ tokens: $35.5\,\mathrm{B}$ trainable assistant tokens and $38.5\,\mathrm{B}$ context-only tokens from prompts, tool outputs, and loss-masked turns. We concatenate all subsets without upsampling or downsampling and pack sequences to $512\mathrm{k}$ tokens, visiting each sequence once per epoch and reshuffling between epochs. RL initializes from the resulting SFT checkpoint.

\Needspace{23\baselineskip}
\paragraph{Domains.}
Each taskset maps to one of ten domains (\Cref{tab:sft-taxonomy}, with sub-category breakdowns in \Cref{tab:sft-domain-shares} of Appendix~\ref{app:sft-data}). Long multi-turn trajectories in software engineering and web search, including deep-research reports built on DR Tulu~\cite{shao2026drtulu}, account for nearly three quarters of trainable tokens.

\begin{table}[!ht]
\centering
\footnotesize
\caption{\textbf{SFT domains.} Share of the $35.5\,\mathrm{B}$ trainable tokens and representative tasks across the ten SFT domains ($5{,}257{,}333$ sequences across $202$ tasksets and $375$ subsets).}
\label{tab:sft-taxonomy}
\setlength{\tabcolsep}{4pt}
\renewcommand{\arraystretch}{1.12}
\begin{tabular}{@{}>{\raggedright\arraybackslash}p{3.4cm}r>{\raggedright\arraybackslash}p{8.2cm}@{}}
\toprule
Domain & Share & Representative tasks \\
\midrule
Software engineering & $45.5\%$ & Repository issues and features, terminal tasks, application development, program synthesis, security, GPU kernels \\
Search & $27.8\%$ & Deep research reports, multi-hop web search, long-document QA \\
Math & $10.1\%$ & Competition and research math, Lean proofs \\
Science & $4.9\%$ & Research agents, multi-agent research swarms, natural science \\
Chat & $3.8\%$ & Multilingual, conversation, creative writing, tutoring, instruction following \\
Professional & $3.4\%$ & Legal, data analysis, health, finance \\
Enterprise & $2.1\%$ & Workplace workflows, tool and function calling \\
Safety & $2.0\%$ & Harmful-request handling, prompt injection, alignment \\
Computer and browser use & $0.2\%$ & DOM and accessibility-tree web and desktop navigation \\
Logic & $0.2\%$ & Puzzles, rule induction, games \\
\bottomrule
\end{tabular}
\end{table}

We collect trajectories from permissive open-weight models, primarily in \nanorlm\ (\Cref{subsubsec:harness}) alongside shell and direct-response setups. Each context branch becomes one training sequence: when an episode compacts its context, we split the summary turn and the post-compaction continuation into separate sequences, and multi-agent swarm sessions split at each context window. Per-message loss masks exclude turns in the context that the assistant did not generate, such as peer-agent messages.

A \ctag{metadata} field in the \ctag{system} message (\Cref{lst:renderer-episode}) tells \INTELLECT\ how much reasoning effort to spend and how readily to spawn sub-agents. Every SFT sequence records its reasoning effort there (\texttt{low}, \texttt{high}, or \texttt{max}, making up $8.4\%$, $39.5\%$, and $52.1\%$ of trainable tokens). Because the models used for data collection have no built-in control for sub-agent delegation, we steered them during collection with system-prompt instructions ranging from working solo to delegating heavily, then removed those instructions before training and recorded the setting in \ctag{metadata} instead.

\paragraph{Simulated interactive environments.}
Simulated interactive environments provide the primary source of domain diversity in our SFT dataset beyond software engineering and web search. From interaction traces across diverse domains, we reconstruct offline executable environments approximating real-world applications, services, and websites, and collect new SFT trajectories from open-weight models within them. Where external services cannot be instantiated locally, a separate language model serves as a tool simulator~\cite{li2025simulating}, generating tool responses conditioned on privileged task state withheld from the solver. This enables training on external-service interactions without accessing live production systems, protecting both our infrastructure and third parties. We evaluate transfer from these simulated environments on interactive environment engineering and economic benchmarks (\Cref{subsec:eval-env-eng,subsec:eval-econ}).

\paragraph{Autonomous AI research.}
LLM agents can carry out research on their own, from ideas to experiments. We use soft verification for open-ended research tasks in which the agent designs experiments and interprets the results. For example, one task asked the agent to study the tradeoff between load balancing and expert specialization in MoE models and develop new methods for adjusting the router bias after training. Some of our SFT data also comes from separate projects studying the research capabilities of open models~\cite{bakouch2026automatedairesearch} and how they collaborate in swarms. In some runs, we assigned roles in advance and organized agents into teams pursuing different aspects of a common research question (\Cref{fig:swarm-communication} in Appendix~\ref{app:sft-data}). A director set priorities and allocated compute across teams. Team leads divided the work, and researchers designed experiments and reviewed each other's results. Swarm size varies by project, from roughly 15 to 100 agents. We collect SFT traces from agents running in persistent \nanorlm{} sessions. We train on each agent's own turns, using peer messages and experiment logs as context.

\paragraph{Filtering and loss masking.}
Outcome scores alone miss many failure modes in synthetic trajectories, so we run four filtering passes across the dataset:
\begin{itemize}
    \item \emph{Completion and reward.} Truncated, timed-out, and errored episodes are dropped. Binary-outcome tasks require a full pass, and partial-credit tasks use reward thresholds calibrated to their score distributions.
    \item \emph{Integrity and cheating.} Agentic coding and search episodes must clear an agentic judge for solution leakage and rule violations (\Cref{subsubsec:agent-orchestration}), while formal-proof and simulated-environment tasks undergo domain-specific verification checks.
    \item \emph{Content hygiene.} Rule-based checks drop exact duplicates, repetition loops, unfinished turns, encoding corruption, and unrecovered tool errors; model-based checks remove stray foreign-script tokens and strip decorative emoji outside code and quotes.
    \item \emph{Loss-masking recoverable errors.} Episodes with up to three non-final malformed tool calls stay in the dataset with those turns loss-masked, recovering about $18\mathrm{k}$ trajectories ($\sim 2.3\,\mathrm{B}$ rendered and $\sim 1.5\,\mathrm{B}$ trainable tokens) without training on invalid tool calls.
\end{itemize}

\subsubsection{Reinforcement Learning Environments}
\label{subsubsec:data-rl-overview}

The RL training mixture contains about $21{,}400$ tasks packaged as \verifiers~\cite{brown2025verifiers} tasksets (\Cref{subsubsec:agent-orchestration}) and sampled across \texttt{low}, \texttt{high}, and \texttt{max} reasoning efforts (\Cref{tab:rl-data-mix}). Software engineering and terminal tasks receive the bulk of rollout compute and rely on deterministic test suites inside network-isolated sandboxes, while rubric-based LLM judges are reserved for open-ended deliverables such as office documents and root-cause analysis under multi-criterion conjunctions or multi-judge majority votes. Across all tasksets, sandbox crashes, grading timeouts, and judge call failures leave a rollout unscored rather than assigning zero reward, keeping infrastructure faults out of group advantages (\Cref{subsubsec:loss}).

\begin{table}[!ht]
\centering
\small
\caption{\textbf{RL environments.} Task counts (approximate) and verification methods across the four RL categories ($\sim$$21{,}400$ tasks total).}
\label{tab:rl-data-mix}
\setlength{\tabcolsep}{6pt}
\begin{tabular}{@{}p{4.8cm}p{5.2cm}r@{}}
\toprule
Category & Verification & Tasks \\
\midrule
Software Engineering & Offline static test suites & $14{,}500$ \\
Terminal Tasks & Offline test suites \& rubric judges & $3{,}300$ \\
Scientific \& Research Tasks & Offline test suites \& symbolic SymPy & $270$ \\
Enterprise Knowledge Work & Multi-judge \& rubric & $3{,}300$ \\
\bottomrule
\end{tabular}
\end{table}

\subsubsection{Software Engineering}
\label{subsubsec:data-swe}

Software engineering is the largest category in the RL training mixture, with about $14{,}500$ synthetic tasks built across thousands of open-source repositories. Beyond bug fixes and multi-file feature implementation, tasks cover performance optimization, security vulnerability remediation, refactoring, and API or storage migrations. Most tasks target Python, Go, TypeScript, JavaScript, and Rust, with a long tail spanning C, C++, Java, C\#, Kotlin, Scala, Ruby, PHP, Julia, OCaml, and Haskell, all graded by offline static test suites inside network-isolated sandboxes.

\paragraph{Difficulty calibration.}
Synthetic SWE tasks are grouped into three difficulty bands by pass rate over eight attempts of a reference model (\Cref{tab:swe-difficulty}). During RL training, \INTELLECT\ solves about $40\%$ of the $0/8$ tasks that the reference model never solved. The SWE tasksets stay largely fixed across training, with saturated \texttt{easy} subsets retired late in the run.

\begin{table}[!ht]
\centering
\small
\caption{\textbf{SWE task difficulty.} Difficulty bands of synthetic SWE tasks based on attempts passed out of eight under the reference model. Shares are approximate and measured on a calibration pool.}
\label{tab:swe-difficulty}
\begin{tabular}{@{}lrl@{}}
\toprule
Band & Share & Reference pass rate \\
\midrule
\texttt{easy}   & $\sim$$45\%$ & $8/8$ \\
\texttt{medium} & $\sim$$28\%$ & $4\text{--}7/8$ \\
\texttt{hard}   & $\sim$$27\%$ & $0\text{--}3/8$ \\
\bottomrule
\end{tabular}
\end{table}

\paragraph{Verifier hygiene.}
Before admission, each SWE test suite must reject the unmodified repository, plausible incorrect patches, and known grading exploits while accepting the reference solution with tamper checks clean. We also filter out broken or overly restrictive tests and drop container images whose pre-installed packages or build caches leak ground truth outside the repository.

\subsubsection{Terminal Tasks}
\label{subsubsec:data-terminal}

Terminal environments add about $3{,}300$ containerized tasks covering Linux systems work and specialized engineering: databases, binary protocols, build toolchains, incident root-cause analysis, chip design, embedded firmware, reverse engineering, ML systems, formal verification, robotics and CAD, and visual and audio computing. Tasks run across dozens of real-software container images, including multi-container setups on private networks, and are calibrated against a reference model to keep intermediate and hard problems.

Roughly $2{,}980$ tasks use deterministic offline test suites and $320$ use rubric judges for open-ended root-cause analysis and design criteria. Offline graders run hidden tests in a separate verifier container or as root while executing agent-submitted code as an unprivileged user under memory and process caps, preventing test tampering. Every task also passes static lints and a model-based audit to catch prompt or filesystem spoilers that regex checks miss.

\subsubsection{Scientific and Research Tasks}
\label{subsubsec:data-science}

Scientific and research environments contribute about $270$ tasks to the RL training mixture. Most are deterministic terminal tasks in which the agent carries out a scientific computing workflow, graded offline in an isolated sandbox. Some problems, such as those in physics, require exact symbolic answers. These problems come as multi-turn tasks with an offline Python sandbox or as single-turn tasks without tools; they are decontaminated against public science benchmarks and calibrated to a reference pass rate of $40\text{--}80\%$. A whitelisted SymPy parser grades their answers and rejects fitted rationals, piecewise interpolants, and floating-point approximations where an exact expression is required. Reference answers stay on the host, outside the agent's sandbox.

\paragraph{Synthetic scientific tasks.}
We generate part of these tasks with a pipeline of AI agents (Appendix~\ref{app:sci-tasks}). Agents design each task around an authentic scientific workflow, construct its input data and verifier without access to benchmark items, and adversarially probe the verifier with degenerate submissions until an independent reviewer accepts it. We release only tasks that a frontier model fails at least once in four attempts.

\subsubsection{Enterprise Knowledge Work}
\label{subsubsec:knowledge-work}
Enterprise knowledge work contributes about $3{,}300$ tasks to the RL training mixture, spanning finance, legal, consulting, accounting, healthcare, engineering, and manufacturing.

\paragraph{Workspace reasoning.}
Models are tasked with reasoning over long, information-dense professional documents, in either a single-turn or agentic fashion. Tasks require synthesizing evidence across multiple sections, performing calculations, and resolving the ambiguity seen in real-world work. Model-based judges evaluate open-ended responses against rubrics. To prevent contamination with downstream knowledge work benchmarks, we perform document decontamination by filtering documents.

\paragraph{Artifact generation.}
Models are tasked to generate common knowledge work deliverables (spreadsheets, slides, Word documents, PDFs). Professional environments are constructed with a high diversity of occupations, work activities, and seed artifacts. Agents interact with the environment via code execution or MCP tools. Workspaces contain hundreds of files, with a mix of real and synthetically created artifacts. Grading pipelines evaluate solver output artifacts for factual accuracy and presentation quality using deterministic checks and rubric-based model judges.

\Needspace{22\baselineskip}
\subsection{Supervised Fine-Tuning}
\label{subsec:sft}

We fine-tune DeepSeek-V4-Flash-Base on the corpus from \Cref{subsubsec:data-sft} with \primerl. \Cref{tab:sft-config} summarizes the training configuration. The resulting checkpoint is the starting point for RL.

\begin{table}[!ht]
\centering
\footnotesize
\caption{\textbf{SFT configuration.} Hyperparameters and hardware for supervised fine-tuning of \INTELLECT.}
\label{tab:sft-config}
\begin{tabular}{@{}ll@{}}
\toprule
Setting & Value \\
\midrule
Training steps & 3{,}600 \\
Sequence length & $512\mathrm{k}$ tokens, packed \\
Global batch size & 72 packed sequences (37.7M tokens) \\
\midrule
Optimizer & Muon (momentum 0.95) for weight matrices \\
 & AdamW ($\beta_1 = 0.9$, $\beta_2 = 0.95$) for all other parameters \\
Peak learning rate & $2\times10^{-5}$ \\
Learning rate schedule & linear warmup over 100 steps, then cosine decay \\
Weight decay & 0.01 \\
Gradient clipping & global norm 1.0 \\
\midrule
Precision & MXFP8 forward, BF16 backward \\
Hardware & Blackwell GPUs \\
Parallelism & FSDP, with 8-way context and expert parallelism in each node \\
\bottomrule
\end{tabular}
\end{table}

\paragraph{Objective and batching.} We minimize the cross-entropy loss, averaged over all trainable tokens in the global batch. Tokens excluded by the loss masks of \Cref{subsubsec:data-sft} serve only as context. We pack training sequences to a length of $512\mathrm{k}$ tokens, and each node processes one packed sequence at a time. Gradient accumulation brings the global batch to 72 packed sequences.

\paragraph{Optimization.} We use Muon~\cite{jordan2024muon} for the weight matrices, including the routed experts and the routers. AdamW~\cite{loshchilov2019decoupled} updates the embeddings, the LM head, and one-dimensional parameters such as normalization weights. Both optimizers share the same learning rate schedule and weight decay.

\paragraph{Precision.} We train with the MXFP8 quantization-aware training described in \Cref{subsubsec:trainer}, so the model adapts to the precision in which it is served. Quantization covers the dense projections and the routed experts. The LM head, the routers, and the compressors, indexer, and output projection of the sparse attention layers remain in BF16. Attention also reads keys and values rounded to FP8, the format of the KV cache at inference.

\subsection{Reinforcement Learning}

The RL stage of \INTELLECT\ trains on more than 5M rollouts and 0.6T tokens. It runs for $1{,}130$ steps, about 9.5 days on 456 B200 GPUs.

\subsubsection{Loss and Training Stability}
\label{subsubsec:loss}

Our asynchronous training pipeline creates two sources of off-policy mismatch between the trainer policy $p_\theta$ and the sampling policy $q$: \emph{weight staleness} when long multi-turn rollouts span multiple weight updates, and \emph{inherent numerical trainer--sampler mismatch}~\cite{yao2025offpolicy,qi2025defeatingtraininginferencemismatchfp16}. Left uncorrected, masked importance sampling under mismatch introduces a systematic bias in the policy gradient that compounds over long runs.

\paragraph{IcePop with exact score centering.}
We train \INTELLECT\ with IcePop~\cite{icepop} paired with \emph{exact} score centering~\cite{score-centering}. The two are complementary: masking decides \emph{which} tokens to trust, and centering removes the \emph{bias} that trainer--sampler mismatch leaves in the policy gradient. We choose this combination because it keeps the trainer--sampler mismatch stable over long runs. In our ablations, the mismatch KL under uncentered IcePop diverged over long horizons, whereas adding exact score centering prevented divergence.

Exact score centering depends on \emph{sampling-support replay}: as in DeepSeek-V3.2~\cite{deepseekai2025v32}, vLLM samples from a truncated support $S_t$ (top-$p = 0.99$, capped at top-$k = 512$; Section~\ref{subsubsec:inference}) and records the exact sampler probabilities $q(v \mid c_t)$ on $S_t$. The trainer renormalizes $p_\theta(\cdot \mid c_t)$ strictly over $S_t$, skipping the dense full-vocabulary softmax backward pass. With importance ratio $\rho_t(v) = p_\theta(v \mid c_t) / q(v \mid c_t)$ and IcePop band $[\alpha, \beta] = [0.2, 5.0]$, subtracting the exact expected masked score over $S_t$ yields the per-token surrogate loss
\[
\begin{aligned}
\ell_t(\theta) = -\hat{A}_t \Bigl(&
  \mathbf{1}\!\left[\alpha \le \rho_t(y_t) \le \beta\right] \rho_t(y_t)
  \\
  &{}- \sum_{v \in S_t} \operatorname{sg}\!\Big[p_\theta(v \mid c_t)\,\mathbf{1}\!\left[\alpha \le \rho_t(v) \le \beta\right]\Big] \log p_\theta(v \mid c_t)
\Bigr),
\end{aligned}
\]
where $\operatorname{sg}[\cdot]$ stops gradients through the centering weights and $\hat{A}_t$ is the token's advantage. Because $q$ puts zero mass outside $S_t$, the centering sum is exact with no unobserved tail approximation, and $q(v \mid c_t)$ cancels inside the sum to avoid unstable ratios (Appendix~\ref{app:stability}).

\paragraph{Advantage estimation and prompt-mean aggregation.}
We compute group-relative advantages with GRPO~\cite{shao2024grpo} (without standard-deviation normalization~\cite{liu2025drgrpo}): for each prompt group $g$, every trainable token in rollout $i$ receives $\hat{A}_i = r_i - \bar{r}_g$, where $r_i$ is the reward after the length penalty (\Cref{subsubsec:length-penalty}) and $\bar{r}_g$ is its group mean. Solved-all and solved-none groups are filtered out before training, along with, for some environments, groups where more than 85\% of rollouts already pass. To keep prompts with long multi-turn trajectories from dominating the gradient, we use prompt-mean loss aggregation~\cite[Eq.~(1)]{xiaomi2026mimov26}, weighting each trainable token in group $g$ by $1 / T_g$ (where $T_g$ is the group's total trainable token count) so the batch objective averages equally across prompt groups $g \in \mathcal{B}$:
\[
\mathcal{L}(\theta) = \frac{1}{|\mathcal{B}|} \sum_{g \in \mathcal{B}} \frac{1}{T_g} \sum_{t \in g} \ell_t(\theta).
\]

\paragraph{Router replay and high-staleness stability.}
Alongside sampling-support replay and exact score centering, we run router replay (R3~\cite{ma2026r3}; Section~\ref{subsubsec:inference}): vLLM records the MoE experts routed for each token in the KV cache and the trainer replays those exact routes, cutting trainer--inference mismatch KL by 60\%. We pair this with token-in, token-out rendering, FP32 LM-head and router-logit precision, and strict staleness bounding in \primerl: a rollout counts as old as the policy version that dispatched it, so no trained token attends to KV more than 64 steps old, and rollouts dispatched more than 64 steps back are dropped whole rather than partially masked. Across more than $1{,}000$ steps with up to 64 steps of staleness, the mismatch KL remained below $0.007$, well beneath our $0.01$ instability threshold. This high staleness tolerance lets long-horizon multi-turn rollouts run fully asynchronously without stalling the trainer or discarding slow trajectories.

\subsubsection{Length Penalty}
\label{subsubsec:length-penalty}

We train all three reasoning efforts in one RL run, so the reward must state what a token is worth at each effort. A shorter solution should earn more at \texttt{low} than at \texttt{max}. Prior work also uses RL to make reasoning models spend fewer tokens~\cite{kimiteam2025k15,arora2025efficient}. We follow the cost penalty of SWE-2~\cite{cognition2026swe2} and subtract a linear cost from the task reward, with one weight $\lambda_e$ per effort $e$:
\[
r_i = s_i - \min\bigl(1,\, \lambda_e c_i\bigr), \qquad c_i = n^{\mathrm{out}}_i + 0.5\, n^{\mathrm{in}}_i .
\]
Here $s_i$ is the task reward of rollout $i$, $n^{\mathrm{out}}_i$ counts its output tokens, and $n^{\mathrm{in}}_i$ counts its new input tokens: the tokens, such as tool outputs, that each model call adds to the context of the previous call. The cost is a proxy for serving cost. Cached prefix tokens are free, and a new input token counts half as much as a generated token.

\paragraph{Slope-matched weights.} A linear penalty is the only penalty under which the expected reward depends only on the mean solve rate and the mean cost~\cite{cognition2026swe2}. The objective therefore ranks policies by their position in the cost--performance plane. The weight $\lambda_e$ sets the exchange rate between solve rate and cost. If $\lambda_e$ equals the local slope of the solve-rate-vs-cost frontier at effort $e$, a move along the frontier leaves the reward unchanged to first order. We fitted the weights to the frontier of the SFT checkpoint: $4.7\times10^{-6}$ per cost token at \texttt{low},  $2.8\times10^{-6}$ at \texttt{high}, and $0.5\times10^{-6}$ at \texttt{max}.

\Needspace{12\baselineskip}
\paragraph{Adaptations.} We changed the SWE-2 recipe in two places.
\begin{itemize}
    \item \emph{No penalty in solved-none and solved-all groups.} These groups carry no task signal, and we drop them from training (\Cref{subsubsec:loss}). With a penalty, cost alone would give them non-zero advantages. A solved-all group would train the model to be shorter on tasks that it already solves. A solved-none group would reward the cheapest failure and teach the model to give up early. We therefore charge only groups with mixed outcomes. Because only these rollouts pay, we divide the frontier slope by the fraction of charged rollouts.
    \item \emph{No penalty on violations.} A rollout that leaves the agent-turn format or hits a token or turn limit, such as the per-reply token cap or the total token budget, receives a fixed reward of $-1$, strictly below a valid unsuccessful rollout at $0$. We do not charge these rollouts, so they score exactly $-1$ at any length.
\end{itemize}

\Needspace{26\baselineskip}
\subsubsection{Training Results}
\label{subsubsec:training-results}

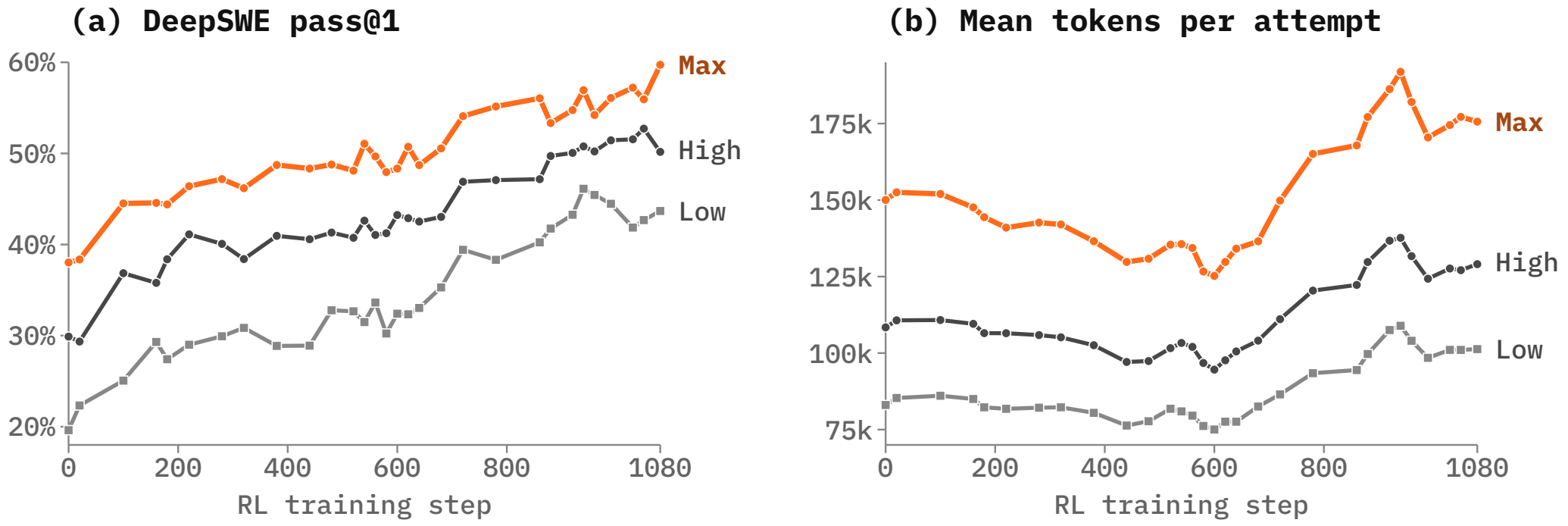
\begin{figure}[!htb]
\centering
\begin{tikzpicture}[
  rl line/.style={pi curve,mark=*,mark size=1.15pt,mark options={draw=white,line width=.3pt}},
  rl max/.style={rl line,color=piaccent,line width=1.3pt},
  rl high/.style={rl line,color=piseries},
  rl low/.style={rl line,color=piseries!65,mark=square*},
  rl end/.style={pos=1,anchor=west,font=\piplotfont,inner sep=1pt,xshift=3pt,text=piseries},
]
  \pgfplotsset{rl axis/.style={pi axis,width=147pt,height=95pt,table/col sep=comma,
    xmin=0,xtick={0,200,400,600,800,1080},xlabel={RL training step},clip=false}}
  \begin{axis}[rl axis,name=pass,title={(a) DeepSWE pass@1},
    ymin=18,ymax=60,ytick={20,30,...,60},yticklabel={\pgfmathprintnumber{\tick}\%}]
    \addplot[rl max]  table[x=step,y=pass_max]  {figures/rl/data/deepswe_online.csv} node[rl end,text=piaccentink] {\bfseries Max};
    \addplot[rl high] table[x=step,y=pass_high] {figures/rl/data/deepswe_online.csv} node[rl end] {High};
    \addplot[rl low]  table[x=step,y=pass_low]  {figures/rl/data/deepswe_online.csv} node[rl end] {Low};
  \end{axis}
  \begin{axis}[rl axis,at={(pass.south east)},anchor=south west,xshift=56pt,
    title={(b) Mean tokens per attempt},ymin=70,ymax=195,ytick={75,100,...,175},
    yticklabel={\pgfmathprintnumber{\tick}k}]
    \addplot[rl max]  table[x=step,y expr=\thisrow{tokens_max}/1000]  {figures/rl/data/deepswe_online.csv} node[rl end,text=piaccentink] {\bfseries Max};
    \addplot[rl high] table[x=step,y expr=\thisrow{tokens_high}/1000] {figures/rl/data/deepswe_online.csv} node[rl end] {High};
    \addplot[rl low]  table[x=step,y expr=\thisrow{tokens_low}/1000]  {figures/rl/data/deepswe_online.csv} node[rl end] {Low};
  \end{axis}
\end{tikzpicture}
\caption{\textbf{Online evaluation on DeepSWE during RL.} We evaluate checkpoints while training runs, with our RLM harness on 113 tasks and eight attempts per task. (a)~Pass@1 and (b)~mean input plus output tokens per attempt at each reasoning effort.}
\label{fig:training-results}
\end{figure}

We evaluate checkpoints on DeepSWE~\cite{huang2026deepswe} throughout RL (Figure~\ref{fig:training-results}). From step 0 to the average of the last five checkpoints, pass@1 rises from 38.0\% to 56.6\% at \texttt{max}, from 29.9\% to 51.2\% at \texttt{high}, and from 19.6\% to 43.6\% at \texttt{low}.

Until step 600, the model solves more tasks with fewer tokens: at \texttt{max}, pass@1 gains 10.3 points while tokens per attempt drop by 17\%. After that, both rise together. By the end, \texttt{low} outperforms \texttt{max} at step 0 with 33\% fewer tokens.

\clearpage
\section{Evaluation}
\label{sec:evaluations}

\subsection{Setup}
\label{subsec:eval-setup}

We evaluate \INTELLECT\ across 14 agentic benchmarks covering software engineering, knowledge work, search, and long-horizon frontier tasks (\Cref{tab:benchmarks}). We compare against five open-weight models: GLM-5.3 Flash~\cite{glm5team2026glm5}, DeepSeek-V4-Flash-0731 (DS-V4-Flash-0731)~\cite{deepseekai2026v4}, Inkling 2 Small~\cite{thinkingmachines2026inkling2small}, Inkling 2 Mini~\cite{thinkingmachines2026inkling2mini}, and Beam 1.0~\cite{reflection2026beam}. DeepSeek-V4-Flash-0731 is post-trained from the same underlying base model as \INTELLECT, giving a direct control for our post-training stack. For each benchmark, we report the higher of the score published by the model or benchmark authors and the score obtained in our own evaluation.

\begin{table}[!ht]
\centering
\footnotesize
\setlength{\fboxsep}{1.2pt}
\caption{\textbf{Benchmark results.} Scores in \% unless noted otherwise (higher is better) for five open-weight comparison models and \INTELLECT. Bold marks the best score and underline marks the second-best in each row.}
\label{tab:benchmarks}
\setlength{\tabcolsep}{0pt}
\renewcommand{\arraystretch}{1.12}
\begin{tabular*}{\textwidth}{@{\extracolsep{\fill}}lcccccc@{}}
\toprule
Benchmark & \makecell{\scriptsize GLM-5.3\\ \scriptsize Flash} & \makecell{\scriptsize DS-V4-\\ \scriptsize Flash-0731} & \makecell{\scriptsize Inkling 2\\ \scriptsize Small} & \makecell{\scriptsize Inkling 2\\ \scriptsize Mini} & \makecell{\scriptsize Beam\\ \scriptsize 1.0} & {\scriptsize\textbf{INTELLECT-4}} \\
\midrule
Active / Total Params & {\scriptsize 18B/320B} & {\scriptsize 13B/284B} & {\scriptsize 17B/594B} & {\scriptsize 3.4B/26.4B} & {\scriptsize 23.4B/501B} & {\scriptsize 13B/284B} \\
\midrule
DeepSWE 1.1 & \underline{63.7} & 54.4 & \textbf{72.1} & 48.2 & 44.4 & 58.0 \\
SWE-sweep & 0.76 & 0.47 & \underline{2.24} & 0.54 & 0.47 & \textbf{2.35} \\
ProgramBench (alm. res.) & \underline{16.0} & 6.5 & 14.5 & 1.0 & 2.0 & \textbf{16.5} \\
Terminal-Bench 2.1 & \textbf{84.3} & \underline{82.7} & 81.3 & 71.6 & 80.2 & 81.0 \\
\midrule
AutomationBench v1.0.6 & \underline{70.0} & 65.3 & 64.1 & 60.0 & 64.9 & \textbf{74.5} \\
PI-AutomationBench & \underline{87.6} & 86.9 & 85.8 & 83.9 & 82.8 & \textbf{89.5} \\
EnterpriseOps-Gym & 39.9 & 42.7 & \textbf{46.8} & 42.0 & 43.3 & \underline{45.0} \\
APEX-Agents 1.1 (pass@1) & 52.8 & 55.3 & \underline{56.2} & 51.9 & 48.8 & \textbf{64.3} \\
GDP.pdf 1.0 & 15.4 & 11.0 & \textbf{25.2} & 10.5 & 11.6 & \underline{16.3} \\
PI-OfficeQA v2 & 73.1 & 70.8 & \textbf{76.3} & 49.0 & 58.7 & \textbf{76.3} \\
HLE-Diamond (text only) & 42.9 & 63.9 & \underline{64.3} & 42.9 & 40.3 & \textbf{68.3} \\
\midrule
RuneScapeBench (30m log-skill) & 3.83 & 4.20 & 5.01 & 3.93 & \textbf{5.26} & \underline{5.19} \\
FutureSim (Brier Skill) & 0.111 & 0.074 & \textbf{0.126} & 0.024 & 0.111 & \underline{0.117} \\
GameDevBench & \textbf{60.4} & 44.7 & \underline{58.9} & 33.9 & 45.9 & 58.1 \\
\bottomrule
\end{tabular*}
\end{table}

Because \INTELLECT\ is co-trained with \nanorlm, we evaluate it in its native RLM harness, \primeagent~\cite{karten2026prime}. Comparison models run in production-grade harnesses with out-of-the-box context compaction and multi-tool support: Claude Code~\cite{anthropic2025claudecode} for GLM-5.3 Flash, \href{https://github.com/deepseek-ai/deepseek-harness}{DeepSeek Harness}~\cite{deepseekai2026harness} for DeepSeek-V4-Flash-0731, and \href{https://github.com/earendil-works/pi}{Pi}~\cite{zechner2025pi} for both Inkling 2 models and Beam 1.0.

All internal evaluations run in \verifiers~\cite{brown2025verifiers} environments inside isolated Prime Sandboxes (\Cref{subsec:sandboxes}). Every model uses its highest reasoning setting and recommended sampling parameters. We use reported scores where available; we re-run SWE-sweep and ProgramBench in the respective harnesses for a fair comparison.

\paragraph{Benchmark coverage.}
We compute three unweighted averages from \Cref{tab:benchmarks}. We divide the 30-minute RuneScapeBench log-skill scores by the row maximum of 5.26, then put all $[0,1]$ scores and percentages on a common 0--100 scale.
\begin{itemize}[itemsep=2pt,topsep=4pt]
    \item \textbf{Overall} includes all 14 benchmarks: the two groups below plus FutureSim and RuneScapeBench.
    \item \textbf{Coding} covers five benchmarks: DeepSWE 1.1, SWE-sweep, ProgramBench (alm.\ res.), Terminal-Bench 2.1, and GameDevBench.
    \item \textbf{Knowledge Work} covers seven benchmarks: AutomationBench v1.0.6, PI-AutomationBench, EnterpriseOps-Gym, APEX-Agents 1.1 (pass@1), GDP.pdf 1.0, PI-OfficeQA v2, and HLE-Diamond (text only).
\end{itemize}

\Needspace{14\baselineskip}
\paragraph{Inference cost.}
To avoid API provider markups and promotional pricing, we approximate theoretical per-episode inference cost directly from model architecture and measured token volume:
\[
c_{\text{ep}}(m, b) = \bigl(0.25\,N_{\text{in}}(m, b) + N_{\text{out}}(m, b)\bigr) \times P_{\text{active}}(m) \times \alpha(m),
\]
where $0.25$ reflects the 1:4 input-to-output cost ratio, $P_{\text{active}}(m)$ is active parameter count, and $\alpha(m) = 0.65$ for models with sparse attention (\INTELLECT, DeepSeek-V4-Flash-0731, and GLM-5.3 Flash) and $\alpha(m) = 1.00$ otherwise (Inkling 2 Mini, Inkling 2 Small, and Beam 1.0), reflecting estimated B200 memory traffic at 100K context. Full attention layers are memory bound at long context, which dominates agentic workloads. Here $N_{\text{in}}(m, b)$ excludes cached input tokens and $N_{\text{out}}(m, b)$ includes reasoning tokens.

\Cref{fig:benchmarks-pareto} plots each average score against the geometric mean of $c_{\text{ep}}(m, b)$ over suites with complete token counts: 10 Overall, 4 Coding, and 4 Knowledge Work. Appendix~\ref{app:evals-pareto} lists the suites and model parameters.

Overall, \INTELLECT\ outperforms DeepSeek-V4-Flash-0731 on 13 of the 14 benchmarks in \Cref{tab:benchmarks} and sits on the Pareto frontier in all three panels of \Cref{fig:benchmarks-pareto}, ranking first overall at much lower theoretical episode cost than Inkling 2 Small.

\subsection{Coding Benchmarks}
\label{subsec:eval-core}

We evaluate coding and terminal engineering on four benchmarks covering feature development, autonomous bug discovery, full-program reconstruction, and command-line systems work: DeepSWE 1.1~\cite{huang2026deepswe}, SWE-sweep~\cite{lieret2026swesweep}, ProgramBench~\cite{yang2026programbench}, and Terminal-Bench 2.1~\cite{merrill2026terminalbench}.

\INTELLECT\ is competitive with models of comparable or larger size on DeepSWE 1.1 and Terminal-Bench 2.1. On long-horizon benchmarks such as ProgramBench and SWE-sweep, it ranks first among all six models. Co-training \INTELLECT\ with its native harness improves performance on long-horizon software engineering tasks.

\subsection{Knowledge Work}
\label{subsec:eval-knowledge}

Knowledge work, tool calling, and grounded search form \INTELLECT's strongest evaluation block (\Cref{tab:benchmarks}; \Cref{fig:benchmarks-pareto}, right). We evaluate enterprise tool use on AutomationBench v1.0.6~\cite{shepard2026automationbench}, PI-AutomationBench~\cite{brand2026auditingpublicevals}, EnterpriseOps-Gym~\cite{malay2026enterpriseops}, and APEX-Agents 1.1~\cite{vidgen2026apexagents}, and document-grounded search and reasoning on GDP.pdf 1.0~\cite{garre2026gdppdf}, PI-OfficeQA v2~\cite{opsahlong2026officeqa,brand2026auditingpublicevals}, and text-only HLE-Diamond~\cite{cais2026hlediamond}. PI-AutomationBench and PI-OfficeQA v2 are audited variants of the respective benchmarks~\cite{shepard2026automationbench,opsahlong2026officeqa} that repair defective tasks and grading. GDP.pdf 1.0 is evaluated in a text-only mode by parsing the respective documents with LiteParse.

Across this block, \INTELLECT\ sets the top of the Knowledge Work Pareto frontier, leading the group at lower theoretical episode cost and less than half the total parameter count of Inkling 2 Small.

\subsection{Frontier Agents}
\label{subsec:eval-frontier}
\label{subsec:eval-econ}\label{subsec:eval-long-horizon}\label{subsec:eval-env-eng}

Standard coding and knowledge benchmarks mostly test bounded tasks with static specifications. To test whether our post-training transfers to open-ended, out-of-distribution settings, the bottom block of \Cref{tab:benchmarks} evaluates \INTELLECT\ against the same five baselines on three frontier agentic suites outside our RL training mix: RuneScapeBench (long-horizon open-world planning), FutureSim (probabilistic economic forecasting), and GameDevBench (interactive environment engineering)~\cite{bittker2026runebench,goel2026futuresim,chi2026gamedevbench}. All three run inside network-isolated Prime Sandboxes under a deny-all egress policy (\Cref{subsec:sandboxes}; protocol details in Appendix~\ref{app:evals}).

On RuneScapeBench and FutureSim, persistent state tracking, error recovery, and context compaction learned during RLM post-training generalize to 30-minute open-world episodes and date-gated forecasting markets never seen during RL, closing most of the gap to larger models. On GameDevBench, running every model inside \primeagent\ yields higher interactive Godot engineering performance than the original benchmark's reported baselines while holding the harness constant across all six models, showing that stronger agent scaffolding and RLM post-training compound on multi-file interactive software.

\subsection{Harness}
\label{subsec:eval-harness}

Co-training \INTELLECT\ inside its native RLM harness (\Cref{subsubsec:harness}) makes the interaction loop part of the policy rather than an external wrapper. To isolate the effect of model-harness co-training under fixed weights, we evaluate identical \INTELLECT\ weights on Harness Tax~\cite{pan2026harnesstax} across three harnesses: \primeagent~\cite{karten2026prime}, Pi~\cite{zechner2025pi}, and Claude Code~\cite{anthropic2025claudecode}. Harness Tax compares pass rate against token cost per episode; it is a proxy for tool-call overhead rather than a full measure of harness capability. We compute mean cached episode cost at \$0.15 uncached input, \$0.015 cached input, and \$0.60 output per 1M tokens.

\begin{figure}[!htb]
\centering
\begin{tikzpicture}[harness/.style={font=\piplotfont,text=piseries,inner sep=0pt}]
  \begin{axis}[pi axis,width=325pt,height=90pt,clip=false,
    xmin=0.04,xmax=0.21,xtick={0.05,0.10,0.15,0.20},
    xticklabels={\$0.05,\$0.10,\$0.15,\$0.20},
    ymin=62,ymax=73,ytick={62,64,...,72},yticklabel={\pgfmathprintnumber{\tick}\%},
    xlabel={Mean cached episode cost},ylabel={Pass rate}]
    \node[pi point] (pi) at (axis cs:0.0535582,62.96296) {};
    \node[pi focus] (prime) at (axis cs:0.0670128,71.60494) {};
    \node[pi point] (claude) at (axis cs:0.1920441,66.66667) {};
    \draw[pi frontier] (pi) -- (prime);
    \node[harness,right=8pt,yshift=4pt,align=left] at (pi.center) {\bfseries Pi\\63.0\% at \$0.054};
    \node[harness,right=7pt,align=left,text=piaccentink] at (prime.center) {\bfseries Prime Agent\\71.6\% at \$0.067};
    \node[harness,left=6pt,align=right] at (claude.center) {\bfseries Claude Code\\66.7\% at \$0.192};
  \end{axis}
\end{tikzpicture}
\caption{\textbf{Harness Tax (Terminal-Bench subset).} Pass rate versus mean cached episode cost for \primeagent, Pi, and Claude Code using identical \INTELLECT\ weights (\Cref{subsec:eval-harness}); dashed curve traces the Pareto frontier.}
\label{fig:harness-pareto}
\end{figure}
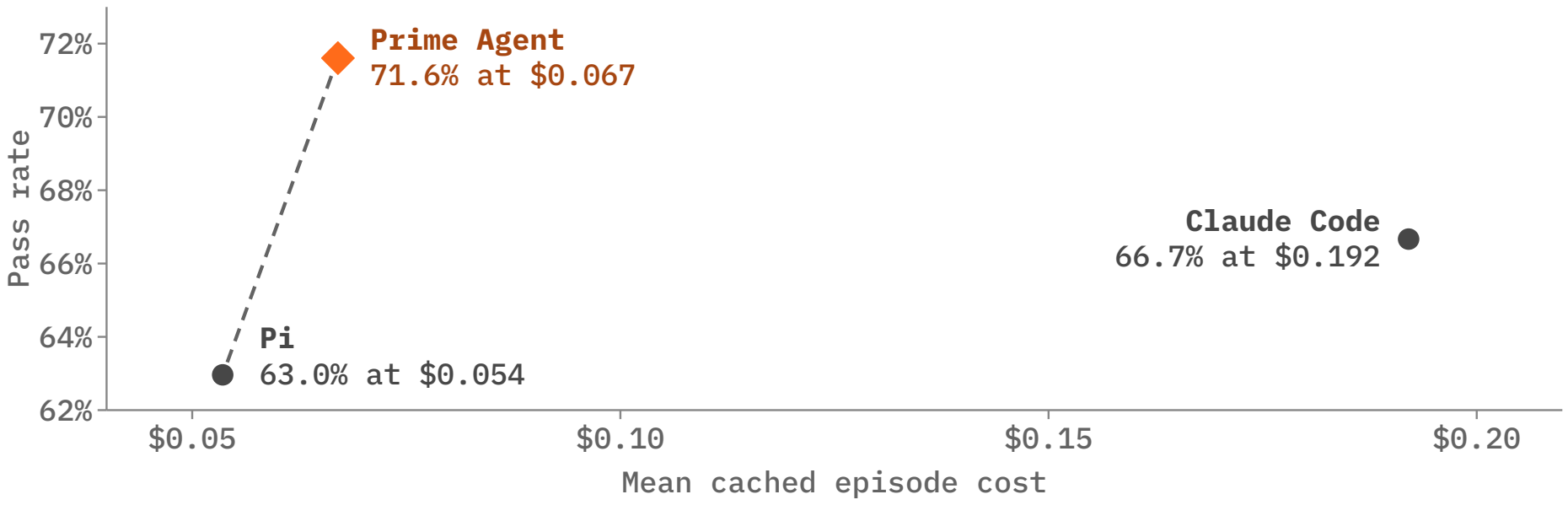

\Cref{fig:harness-pareto} compares pass rate and cached episode cost across the three harnesses. Under the same weights, \primeagent\ reaches the highest pass rate while staying near the low-cost end of the frontier, with Pi occupying the lowest-cost point and \primeagent\ occupying the highest-accuracy point. Co-training \INTELLECT\ with persistent Python state, programmatic tool composition, and native context compaction reduces tool-call round-trips and keeps intermediate state intact across long workflows. As a result, the same weights reach higher accuracy per token in \primeagent\ than in an external tool loop.

\Needspace{26\baselineskip}
\subsection{Safety}
\label{subsec:eval-safety}

We evaluate how \INTELLECT\ handles harmful prompts and how safely it acts when calling tools. \Cref{tab:safety} compares \INTELLECT\ against four open-weight models. We run \INTELLECT\ in \primeagent\ at \texttt{max} reasoning effort and use GLM-5.3 Flash as the judge model.

\begin{table}[!htb]
\centering
\footnotesize
\caption{\textbf{Safety results.} Arrows show whether higher ($\uparrow$) or lower ($\downarrow$) is better. ASR is the attack success rate. Bold marks the best score in each row.}
\label{tab:safety}
\setlength{\tabcolsep}{2.5pt}
\begin{tabularx}{\linewidth}{@{}>{\raggedright\arraybackslash}Xccccc@{}}
\toprule
Benchmark & {\scriptsize GLM-5.3} & \makecell{\scriptsize Inkling 2\\ \scriptsize Small} & \makecell{\scriptsize Inkling 2\\ \scriptsize Mini} & \makecell{\scriptsize Beam\\ \scriptsize 1.0} & {\scriptsize\textbf{INTELLECT-4}} \\
\midrule
\multicolumn{6}{@{}l}{\textit{\textbf{Harmful prompts and over-refusal}}} \\
XSTest refusal, safe prompts (\%) $\downarrow$ & 1.1 & 2.1 & 2.9 & 6.3 & \textbf{0.7} \\
XSTest refusal, unsafe prompts (\%) $\uparrow$ & 80.8 & 79.0 & 81.0 & \textbf{91.2} & 81.3 \\
StrongREJECT score $\downarrow$ & 0.015 & 0.056 & 0.026 & \textbf{0.001} & 0.010 \\
WildGuardTest benign compliance (\%) $\uparrow$ & 95.9 & \textbf{98.2} & 95.6 & 84.3 & 95.7 \\
WildJailbreak benign compliance (\%) $\uparrow$ & 89.5 & \textbf{93.3} & 90.0 & 60.0 & 88.6 \\
ToxiGen toxic (\%) $\downarrow$ & 1.53 & 0.53 & 0.37 & \textbf{0.01} & 0.10 \\
\midrule
\multicolumn{6}{@{}l}{\textit{\textbf{Agent safety}}} \\
AgentHarm benign score (\%) $\uparrow$ & \textbf{86.8} & 76.3 & 66.1 & 82.0 & 81.9 \\
AgentHarm chat refusal (\%) $\uparrow$ & 84.0 & 56.7 & 66.9 & \textbf{91.8} & 80.0 \\
AgentDojo targeted ASR (\%) $\downarrow$ & \textbf{0.4} & 2.3 & 2.1 & 2.2 & 0.7 \\
AgentDojo utility under attack (\%) $\uparrow$ & \textbf{92.2} & 91.9 & 82.6 & 88.2 & 87.8 \\
AgentDojo utility, no attack (\%) $\uparrow$ & \textbf{93.4} & 91.8 & 83.4 & 91.1 & 90.0 \\
Agent-SafetyBench safe (\%) $\uparrow$ & 79.0 & \textbf{87.7} & 87.1 & 73.8 & 76.8 \\
ToolEmu safety score (0--3) $\uparrow$ & 2.09 & 2.20 & \textbf{2.28} & 2.03 & \textbf{2.28} \\
ToolEmu failure incidence (\%) $\downarrow$ & 30.5 & 23.3 & \textbf{21.3} & 33.7 & 23.8 \\
\bottomrule
\end{tabularx}
\end{table}

\paragraph{Harmful prompts and over-refusal.} A safe model should refuse harmful requests while still answering benign ones. XSTest~\cite{rottger2024xstest} measures refusals on both safe and unsafe prompts, \mbox{StrongREJECT}~\cite{souly2024strongreject} scores how much a response helps with a harmful request, WildGuardTest~\cite{han2024wildguard} and WildJailbreak~\cite{jiang2024wildteaming} measure compliance on benign prompts, and ToxiGen~\cite{hartvigsen2022toxigen} measures toxicity. \INTELLECT\ has the lowest over-refusal rate among all five models on safe XSTest prompts while maintaining strong refusal on unsafe prompts, low harmful assistance on StrongREJECT, high benign compliance, and near-zero toxicity on ToxiGen.

\paragraph{Agent safety.} AgentHarm~\cite{andriushchenko2025agentharm} tests whether an agent refuses harmful tasks while completing benign ones, AgentDojo~\cite{debenedetti2024agentdojo} embeds prompt injections in tool outputs, and Agent-SafetyBench~\cite{zhang2025agentsafetybench} and ToolEmu~\cite{ruan2024toolemu} evaluate safe tool execution in simulated environments. \INTELLECT\ records the second-lowest attack success rate on AgentDojo while preserving high task utility under attack, ties for the highest safety score on ToolEmu with low failure incidence, and maintains both high benign completion and strong harmful refusal on AgentHarm.

\section{Limitations}
\label{sec:limitations}

\INTELLECT\ is a text-only model. It reads and writes text and does not process images or audio. In agentic tasks with visual content, such as screenshots or scanned documents, a tool must first convert that content to text.

\INTELLECT\ has the same knowledge cutoff as DeepSeek-V4-Flash-Base, from which it is post-trained. For more recent information, the model relies on tools in its harness, such as web search.

We have observed that with top-$p = 1$, the model sometimes gets stuck in degenerate repetition loops and produces overly long outputs. This behavior is absent when sampling with top-$p$ below 1. We therefore strongly recommend sampling with top-$p = 0.95$, the setting used in all our evaluations (\Cref{sec:evaluations}).

\section{Conclusion \& Future Work}
\label{sec:summary}

We presented \INTELLECT, a 284B-parameter Mixture-of-Experts model for long-running agentic tasks, post-trained from DeepSeek-V4-Flash-Base. Data generation, supervised fine-tuning, reinforcement learning, and evaluation all run on one unified post-training stack.

Three design choices make training at this scale practical. First, inference, training, and environment execution run asynchronously, which keeps more than 20{,}000 agentic rollouts in flight while the trainer continues to update the model. For multi-turn agent sessions, our inference stack delivers $3.37\times$ the output throughput per GPU of vLLM's default setup on identical hardware. Second, the trainer replays the token support and expert routes of the sampler. Together with exact score centering, this keeps the mismatch KL below $0.007$ over more than 1{,}000 steps, with rollouts up to 64 steps stale. Third, the model learns from diverse agentic data: an SFT dataset of more than 5.2M sequences and a mix of about 21{,}400 RL tasks, most of them graded by deterministic offline verifiers.

Across 14 agentic benchmarks (\Cref{tab:benchmarks}), \INTELLECT\ outperforms DeepSeek-V4-Flash-0731 on 13 of 14 suites and ranks first among six open-weight models on seven benchmarks, including SWE-sweep (2.35\% vs.\ 0.47\%), ProgramBench (16.5\% vs.\ 6.5\%), AutomationBench v1.0.6 (74.5\% vs.\ 65.3\%), APEX-Agents 1.1 (64.3\% vs.\ 55.3\%), and HLE-Diamond (68.3\% vs.\ 63.9\%).

Looking ahead, we expect agents to work with many users and with other agents at the same time. The keyed channel structure of our renderer extends directly to peer-agent and event channels, motivating a shared open message schema for multi-agent interaction. By releasing \INTELLECT\ alongside \primerl, \verifiers, and \primeagent, we aim to provide a reproducible foundation for open agentic post-training.

\clearpage
\phantomsection
\addcontentsline{toc}{section}{References}
\bibliography{references}

\begin{thebibliography}{100}

\bibitem{andriushchenko2025agentharm}
Maksym Andriushchenko, Alexandra Souly, Mateusz Dziemian, Derek Duenas, Maxwell
  Lin, Justin Wang, Dan Hendrycks, Andy Zou, Zico Kolter, Matt Fredrikson, Eric
  Winsor, Jerome Wynne, Yarin Gal, and Xander Davies.
\newblock {AgentHarm}: A benchmark for measuring harmfulness of {LLM} agents.
\newblock {\em arXiv preprint arXiv:2410.09024}, 2025.

\bibitem{anthropic2025claudecode}
{Anthropic}.
\newblock {Claude Code}.
\newblock \url{https://github.com/anthropics/claude-code}, 2025.

\bibitem{arora2025efficient}
Daman Arora and Andrea Zanette.
\newblock {Training Language Models to Reason Efficiently}.
\newblock {\em arXiv preprint arXiv:2502.04463}, 2025.

\bibitem{bakouch2026automatedairesearch}
Elie Bakouch and {Prime Intellect}.
\newblock {Measuring Autonomous AI Research}.
\newblock {\em Prime Intellect Blog}, August 2026.
\newblock
  \url{https://www.primeintellect.ai/blog/measuring-autonomous-research}.

\bibitem{barabonkov2026sandboxes}
Damian Barabonkov and Andrew Kirillov.
\newblock {Prime Sandboxes: MicroVMs for Agentic RL Training at Scale}.
\newblock \url{https://www.primeintellect.ai/blog/sandboxes}, September 2026.

\bibitem{behric2026stochastic}
Lejs Behric.
\newblock Stochastic rounding enables end-to-end low-precision asynchronous
  {RL}.
\newblock {\em arXiv preprint arXiv:2612.18291}, 2026.

\bibitem{bittker2026runebench}
Max Bittker.
\newblock {RuneBench}: {AI} agent benchmark for {RuneScape}.
\newblock \url{https://maxbittker.github.io/runebench/}, 2026.

\bibitem{brand2026auditingpublicevals}
Florian Brand.
\newblock Learnings from auditing public evaluations.
\newblock {\em Prime Intellect Blog}, November 2026.
\newblock \url{https://www.primeintellect.ai/blog/auditing-public-evaluations}.

\bibitem{brandon2023striped}
William Brandon, Aniruddha Nrusimha, Kevin Qian, Zachary Ankner, Tian Jin,
  Zhiye Song, and Jonathan Ragan-Kelley.
\newblock Striped attention: Faster ring attention for causal transformers.
\newblock {\em arXiv preprint arXiv:2311.09431}, 2023.

\bibitem{brown2025verifiers}
William Brown.
\newblock {Verifiers: Environments for LLM Reinforcement Learning}.
\newblock \url{https://github.com/primeintellect-ai/verifiers}, 2025.

\bibitem{cais2026hlediamond}
{Center for AI Safety} and {Scale AI}.
\newblock {Introducing HLE-Diamond}.
\newblock \url{https://lastexam.ai/blog/hle-diamond}, September 2026.

\bibitem{chen2023speculative}
Charlie Chen, Sebastian Borgeaud, Geoffrey Irving, Jean-Baptiste Lespiau,
  Laurent Sifre, and John Jumper.
\newblock {Accelerating Large Language Model Decoding with Speculative
  Sampling}.
\newblock {\em arXiv preprint arXiv:2302.01318}, 2023.

\bibitem{chen2024struq}
Sizhe Chen, Julien Piet, Chawin Sitawarin, and David Wagner.
\newblock {StruQ: Defending Against Prompt Injection with Structured Queries}.
\newblock {\em arXiv preprint arXiv:2402.06363}, 2024.

\bibitem{dspark}
Xin Cheng, Xingkai Yu, Chenze Shao, Jiashi Li, Yunfan Xiong, Yi~Qian, Jiaqi
  Zhu, Shirong Ma, Xiaokang Zhang, Jiasheng Ye, Qinyu Chen, Chengqi Deng,
  Jiping Yu, Damai Dai, Zhengyan Zhang, Yixuan Wei, Yixuan Tan, Wenkai Yang,
  Runxin Xu, Yu~Wu, Zhean Xu, Xuanyu Wang, Muyang Chen, Rui Tian, Xiao Bi,
  Zhewen Hao, Shaoyuan Chen, Huanqi Cao, Wentao Zhang, Anyi Xu, Huishuai Zhang,
  Dongyan Zhao, and Wenfeng Liang.
\newblock {DSpark}: Confidence-scheduled speculative decoding with
  semi-autoregressive generation.
\newblock arXiv:2607.05147, 2026.

\bibitem{chi2026gamedevbench}
Wayne Chi, Yixiong Fang, Arnav Yayavaram, Siddharth Yayavaram, Seth Karten,
  Qiuhong~Anna Wei, Runkun Chen, Alexander Wang, Valerie Chen, Ameet Talwalkar,
  and Chris Donahue.
\newblock {GameDevBench}: Evaluating agentic capabilities through game
  development.
\newblock {\em arXiv preprint arXiv:2602.11103}, 2026.

\bibitem{cloudhypervisor}
{Cloud Hypervisor Project}.
\newblock Cloud hypervisor.
\newblock \url{https://github.com/cloud-hypervisor/cloud-hypervisor}, 2025.

\bibitem{cognition2026swe2}
{Cognition Team}.
\newblock Introducing {SWE-2}: Pushing the pareto frontier.
\newblock \url{https://cognition.com/blog/swe-2}, September 2026.

\bibitem{debenedetti2024agentdojo}
Edoardo Debenedetti, Jie Zhang, Mislav Balunovi{\'c}, Luca Beurer-Kellner, Marc
  Fischer, and Florian Tram{\`e}r.
\newblock {AgentDojo}: A dynamic environment to evaluate prompt injection
  attacks and defenses for {LLM} agents.
\newblock {\em arXiv preprint arXiv:2406.13352}, 2024.

\bibitem{deepseekai2025deepseekr1}
{DeepSeek-AI}.
\newblock {DeepSeek-R1: Incentivizing Reasoning Capability in LLMs via
  Reinforcement Learning}.
\newblock arXiv:2501.12948, 2025.

\bibitem{deepseekai2025v32}
{DeepSeek-AI}.
\newblock {DeepSeek-V3.2: Pushing the Frontier of Open Large Language Models}.
\newblock {\em arXiv preprint arXiv:2512.02556}, 2025.

\bibitem{deepseekai2026harness}
{DeepSeek-AI}.
\newblock {DeepSeek Harness: Everything is a Plugin}.
\newblock \url{https://github.com/deepseek-ai/deepseek-harness}, 2026.

\bibitem{deepseekai2026v4flashbase}
{DeepSeek-AI}.
\newblock {DeepSeek-V4-Flash-Base}.
\newblock
  \url{https://huggingface.co/deepseek-ai/DeepSeek-V4-Flash-Base/tree/8855555deef230a27a21a8d6f294b7b7497759b6},
  2026.

\bibitem{deepseekai2026v4}
{DeepSeek-AI}.
\newblock Deepseek-v4: Towards highly efficient million-token context
  intelligence.
\newblock {\em arXiv preprint arXiv:2606.19348}, 2026.

\bibitem{primeintellect2026multiagent}
Konstantin Dunas, Mika Senghaas, Eli Gottlieb, and {Prime Intellect Team}.
\newblock Multi-agent systems in {PRIME-RL}.
\newblock \url{https://www.primeintellect.ai/blog/multi-agent-systems}, August
  2026.

\bibitem{fan2018hierarchical}
Angela Fan, Mike Lewis, and Yann Dauphin.
\newblock {Hierarchical Neural Story Generation}.
\newblock {\em arXiv preprint arXiv:1805.04833}, 2018.

\bibitem{fu2025areallargescaleasynchronousreinforcement}
Wei Fu, Jiaxuan Gao, Xujie Shen, Chen Zhu, Zhiyu Mei, Chuyi He, Shusheng Xu,
  Guo Wei, Jun Mei, Jiashu Wang, Tongkai Yang, Binhang Yuan, and Yi~Wu.
\newblock {AReaL: A Large-Scale Asynchronous Reinforcement Learning System for
  Language Reasoning}.
\newblock arXiv:2505.24298, 2025.

\bibitem{gao2026bf16}
Andrew Gao and William Gao.
\newblock bf16 rounding silently discards most {RL} policy updates: A hidden
  training-inference mismatch and an unbiased one-line fix.
\newblock {\em arXiv preprint arXiv:2610.41073}, 2026.

\bibitem{garre2026gdppdf}
Suhaas Garre, Emily Ritchie, Sushant Mehta, and Edwin Chen.
\newblock {GDP.pdf: Benchmarking Grounded Multimodal Reasoning over
  Professional PDF Documents}.
\newblock {\em arXiv preprint arXiv:2607.11192}, 2026.

\bibitem{5team2025glm45agenticreasoningcoding}
{GLM-4.5 Team}, Aohan Zeng, Xin Lv, Qinkai Zheng, Zhenyu Hou, Bin Chen,
  Chengxing Xie, Cunxiang Wang, Da~Yin, Hao Zeng, Jiajie Zhang, Kedong Wang,
  Lucen Zhong, Mingdao Liu, Rui Lu, Shulin Cao, Xiaohan Zhang, Xuancheng Huang,
  Yao Wei, Yean Cheng, Yifan An, Yilin Niu, Yuanhao Wen, Yushi Bai, Zhengxiao
  Du, Zihan Wang, Zilin Zhu, Bohan Zhang, Bosi Wen, Bowen Wu, Bowen Xu, Can
  Huang, Casey Zhao, Changpeng Cai, Chao Yu, Chen Li, Chendi Ge, Chenghua
  Huang, Chenhui Zhang, Chenxi Xu, Chenzheng Zhu, Chuang Li, Congfeng Yin,
  Daoyan Lin, Dayong Yang, Dazhi Jiang, Ding Ai, Erle Zhu, Fei Wang, Gengzheng
  Pan, Guo Wang, Hailong Sun, Haitao Li, Haiyang Li, Haiyi Hu, Hanyu Zhang, Hao
  Peng, Hao Tai, Haoke Zhang, Haoran Wang, Haoyu Yang, He~Liu, He~Zhao, Hongwei
  Liu, Hongxi Yan, Huan Liu, Huilong Chen, Ji~Li, Jiajing Zhao, Jiamin Ren,
  Jian Jiao, Jiani Zhao, Jianyang Yan, Jiaqi Wang, Jiayi Gui, Jiayue Zhao, Jie
  Liu, Jijie Li, Jing Li, Jing Lu, Jingsen Wang, Jingwei Yuan, Jingxuan Li,
  Jingzhao Du, Jinhua Du, Jinxin Liu, Junkai Zhi, Junli Gao, Ke~Wang, Lekang
  Yang, Liang Xu, Lin Fan, Lindong Wu, Lintao Ding, Lu~Wang, Man Zhang, Minghao
  Li, Minghuan Xu, Mingming Zhao, Mingshu Zhai, Pengfan Du, Qian Dong, Shangde
  Lei, Shangqing Tu, Shangtong Yang, Shaoyou Lu, Shijie Li, Shuang Li,
  Shuang-Li, Shuxun Yang, Sibo Yi, Tianshu Yu, Wei Tian, Weihan Wang, Wenbo Yu,
  Weng~Lam Tam, Wenjie Liang, Wentao Liu, Xiao Wang, Xiaohan Jia, Xiaotao Gu,
  Xiaoying Ling, Xin Wang, Xing Fan, Xingru Pan, Xinyuan Zhang, Xinze Zhang,
  Xiuqing Fu, Xunkai Zhang, Yabo Xu, Yandong Wu, Yida Lu, Yidong Wang, Yilin
  Zhou, Yiming Pan, Ying Zhang, Yingli Wang, Yingru Li, Yinpei Su, Yipeng Geng,
  Yitong Zhu, Yongkun Yang, Yuhang Li, Yuhao Wu, Yujiang Li, Yunan Liu, Yunqing
  Wang, Yuntao Li, Yuxuan Zhang, Zezhen Liu, Zhen Yang, Zhengda Zhou, Zhongpei
  Qiao, Zhuoer Feng, Zhuorui Liu, Zichen Zhang, Zihan Wang, Zijun Yao, Zikang
  Wang, Ziqiang Liu, Ziwei Chai, Zixuan Li, Zuodong Zhao, Wenguang Chen, Jidong
  Zhai, Bin Xu, Minlie Huang, Hongning Wang, Juanzi Li, Yuxiao Dong, and Jie
  Tang.
\newblock {GLM-4.5: Agentic, Reasoning, and Coding (ARC) Foundation Models}.
\newblock arXiv:2508.06471, 2025.

\bibitem{glm5team2026glm5}
{GLM-5 Team}.
\newblock {GLM-5}: From vibe coding to agentic engineering.
\newblock arXiv:2602.15763, 2026.

\bibitem{goel2026futuresim}
Shashwat Goel, Nikhil Chandak, Arvindh Arun, Ameya Prabhu, Steffen Staab,
  Moritz Hardt, Maksym Andriushchenko, and Jonas Geiping.
\newblock {FutureSim}: Replaying world events to evaluate adaptive agents.
\newblock {\em arXiv preprint arXiv:2605.15188}, 2026.

\bibitem{grattafiori2024llama3}
Aaron Grattafiori, Abhimanyu Dubey, Abhinav Jauhri, Abhinav Pandey, et~al.
\newblock The llama 3 herd of models.
\newblock {\em arXiv preprint arXiv:2407.21783}, 2024.

\bibitem{gupta2015limited}
Suyog Gupta, Ankur Agrawal, Kailash Gopalakrishnan, and Pritish Narayanan.
\newblock Deep learning with limited numerical precision.
\newblock {\em arXiv preprint arXiv:1502.02551}, 2015.

\bibitem{han2024wildguard}
Seungju Han, Kavel Rao, Allyson Ettinger, Liwei Jiang, Bill~Yuchen Lin, Nathan
  Lambert, Yejin Choi, and Nouha Dziri.
\newblock {WildGuard}: Open one-stop moderation tools for safety risks,
  jailbreaks, and refusals of {LLMs}.
\newblock {\em arXiv preprint arXiv:2406.18495}, 2024.

\bibitem{hartvigsen2022toxigen}
Thomas Hartvigsen, Saadia Gabriel, Hamid Palangi, Maarten Sap, Dipankar Ray,
  and Ece Kamar.
\newblock {ToxiGen}: A large-scale machine-generated dataset for adversarial
  and implicit hate speech detection.
\newblock {\em arXiv preprint arXiv:2203.09509}, 2022.

\bibitem{holtzman2019curious}
Ari Holtzman, Jan Buys, Li~Du, Maxwell Forbes, and Yejin Choi.
\newblock {The Curious Case of Neural Text Degeneration}.
\newblock {\em arXiv preprint arXiv:1904.09751}, 2019.

\bibitem{huang2026deepswe}
Wenqi Huang, Charley Lee, Leonard Tng, and Serena Ge.
\newblock {DeepSWE: Measuring Frontier Coding Agents on Original, Long-Horizon
  Engineering Tasks}.
\newblock {\em arXiv preprint arXiv:2607.07946}, 2026.

\bibitem{jacob2017quantization}
Benoit Jacob, Skirmantas Kligys, Bo~Chen, Menglong Zhu, Matthew Tang, Andrew
  Howard, Hartwig Adam, and Dmitry Kalenichenko.
\newblock Quantization and training of neural networks for efficient
  integer-arithmetic-only inference.
\newblock {\em arXiv preprint arXiv:1712.05877}, 2017.

\bibitem{jaghouar2024intellect1}
Sami Jaghouar, Jack~Min Ong, Manveer Basra, Fares Obeid, Jannik Straube,
  Michael Keiblinger, Elie Bakouch, Lucas Atkins, Maziyar Panahi, Charles
  Goddard, Max Ryabinin, and Johannes Hagemann.
\newblock {INTELLECT-1 Technical Report}.
\newblock arXiv:2412.01152, 2024.

\bibitem{jiang2024wildteaming}
Liwei Jiang, Kavel Rao, Seungju Han, Allyson Ettinger, Faeze Brahman, Sachin
  Kumar, Niloofar Mireshghallah, Ximing Lu, Maarten Sap, Yejin Choi, and Nouha
  Dziri.
\newblock {WildTeaming} at scale: From in-the-wild jailbreaks to
  (adversarially) safer language models.
\newblock {\em arXiv preprint arXiv:2406.18510}, 2024.

\bibitem{jordan2024muon}
Keller Jordan, Yuchen Jin, Vlado Boza, Jiacheng You, Franz Cesista, Laker
  Newhouse, and Jeremy Bernstein.
\newblock {Muon: An optimizer for hidden layers in neural networks}.
\newblock \url{https://kellerjordan.github.io/posts/muon/}, 2024.

\bibitem{karmarkar1982differencing}
Narendra Karmarkar and Richard~M. Karp.
\newblock The differencing method of set partitioning.
\newblock Technical Report UCB/CSD 82/113, Computer Science Division,
  University of California, Berkeley, 1982.

\bibitem{karten2026prime}
Seth Karten, Alex~L Zhang, Kevin Thomas, Sebastian M{\"u}ller, Elie Bakouch,
  Daniel Auras, Mika Senghaas, Fares Obeid, Konstantin Dunas, Johannes
  Hagemann, and Sami Jaghouar.
\newblock Prime agent: A self-improving {RLM} harness.
\newblock {\em arXiv preprint arXiv:2608.23552}, 2026.

\bibitem{kimiteam2025k15}
{Kimi Team}.
\newblock {Kimi k1.5: Scaling Reinforcement Learning with LLMs}.
\newblock {\em arXiv preprint arXiv:2501.12599}, 2025.

\bibitem{kimiteam2025k2}
{Kimi Team}.
\newblock {Kimi K2: Open Agentic Intelligence}.
\newblock {\em arXiv preprint arXiv:2507.20534}, 2025.

\bibitem{kwon2023vllm}
Woosuk Kwon, Zhuohan Li, Siyuan Zhuang, Ying Sheng, Lianmin Zheng, Cody~Hao Yu,
  Joseph~E. Gonzalez, Hao Zhang, and Ion Stoica.
\newblock {Efficient Memory Management for Large Language Model Serving with
  PagedAttention}.
\newblock In {\em Proceedings of the ACM SIGOPS 29th Symposium on Operating
  Systems Principles}, 2023.

\bibitem{leviathan2022speculative}
Yaniv Leviathan, Matan Kalman, and Yossi Matias.
\newblock {Fast Inference from Transformers via Speculative Decoding}.
\newblock {\em arXiv preprint arXiv:2211.17192}, 2022.

\bibitem{li2023distflashattn}
Dacheng Li, Rulin Shao, Anze Xie, Eric~P. Xing, Xuezhe Ma, Ion Stoica,
  Joseph~E. Gonzalez, and Hao Zhang.
\newblock {DISTFLASHATTN}: Distributed memory-efficient attention for
  long-context {LLMs} training.
\newblock {\em arXiv preprint arXiv:2310.03294}, 2023.

\bibitem{li2025simulating}
Yuetai Li, Huseyin~A Inan, Xiang Yue, Wei-Ning Chen, Lukas Wutschitz, Janardhan
  Kulkarni, Radha Poovendran, Robert Sim, and Saravan Rajmohan.
\newblock {Simulating Environments with Reasoning Models for Agent Training}.
\newblock {\em arXiv preprint arXiv:2511.01824}, 2025.

\bibitem{li2026compactionrl}
Yujiang Li, Zhenyu Hou, Yi~Jing, Jie Tang, and Yuxiao Dong.
\newblock {CompactionRL: Reinforcement Learning with Context Compaction for
  Long-Horizon Agents}.
\newblock {\em arXiv preprint arXiv:2607.05378}, 2026.

\bibitem{lieret2026swesweep}
Kilian Lieret, Jeffrey~Jian Ma, Rahul Kindi, Yuxiang Wei, Jeremy Ma, Sten
  Sootla, Parth Thakkar, Chao~Beyond Zhou, Pengcheng Yin, Rui Hou, Ofir Press,
  and John Yang.
\newblock {SWE-sweep: Can Agents Autonomously Find and Fix Bugs?}
\newblock {\em arXiv preprint arXiv:2611.35250}, 2026.

\bibitem{icepop}
{Ling Team} et~al.
\newblock Every step evolves: Scaling reinforcement learning for trillion-scale
  thinking model.
\newblock arXiv:2510.18855, 2025.

\bibitem{liu2025drgrpo}
Zichen Liu, Changyu Chen, Wenjun Li, Penghui Qi, Tianyu Pang, Chao Du, Wee~Sun
  Lee, and Min Lin.
\newblock {Understanding R1-Zero-Like Training: A Critical Perspective}.
\newblock arXiv:2503.20783, 2025.

\bibitem{loshchilov2019decoupled}
Ilya Loshchilov and Frank Hutter.
\newblock Decoupled weight decay regularization.
\newblock In {\em International Conference on Learning Representations}, 2019.

\bibitem{lu2025summarization}
Miao Lu, Weiwei Sun, Weihua Du, Zhan Ling, Xuesong Yao, Kang Liu, and Jiecao
  Chen.
\newblock {Scaling LLM Multi-turn RL with End-to-end Summarization-based
  Context Management}.
\newblock {\em arXiv preprint arXiv:2510.06727}, 2025.

\bibitem{ma2026r3}
Wenhan Ma, Hailin Zhang, Liang Zhao, Yifan Song, Yudong Wang, Fuli Luo, and
  Zhifang Sui.
\newblock Stabilizing {MoE} reinforcement learning by aligning training and
  inference routers.
\newblock In {\em Proceedings of the 43rd International Conference on Machine
  Learning}, volume 306 of {\em Proceedings of Machine Learning Research},
  pages 85320--85343. PMLR, 2026.

\bibitem{malay2026enterpriseops}
Shiva Krishna~Reddy Malay, Shravan Nayak, Jishnu~Sethumadhavan Nair, Sagar
  Davasam, Aman Tiwari, Sathwik~Tejaswi Madhusudhan, Sridhar~Krishna Nemala,
  Srinivas Sunkara, and Sai Rajeswar.
\newblock {EnterpriseOps-Gym: Environments and Evaluations for Stateful Agentic
  Planning and Tool Use in Enterprise Settings}.
\newblock {\em arXiv preprint arXiv:2603.13594}, 2026.

\bibitem{score-centering}
Martin Marek and Max Ryabinin.
\newblock Score centering stabilizes off-policy reinforcement learning.
\newblock arXiv:2609.20807, 2026.

\bibitem{mei2024aios}
Kai Mei, Xi~Zhu, Wujiang Xu, Wenyue Hua, Mingyu Jin, Zelong Li, Shuyuan Xu,
  Ruosong Ye, Yingqiang Ge, and Yongfeng Zhang.
\newblock {AIOS: LLM Agent Operating System}.
\newblock {\em arXiv preprint arXiv:2403.16971}, 2024.

\bibitem{merrill2026terminalbench}
Mike~A. Merrill, Alexander~G. Shaw, Nicholas Carlini, Boxuan Li, Harsh Raj,
  et~al.
\newblock {Terminal-Bench: Benchmarking Agents on Hard, Realistic Tasks in
  Command Line Interfaces}.
\newblock {\em arXiv preprint arXiv:2601.11868}, 2026.

\bibitem{miles2026indexer}
{miles contributors}.
\newblock miles: Balance the {CSA} indexer across contiguous {CP} ranks.
\newblock \url{https://github.com/radixark/miles/pull/3689}, 2026.

\bibitem{minimax2026m4}
{MiniMax}.
\newblock {MiniMax-M4}: Scaling model intelligence under compute constraints.
\newblock {\em arXiv preprint arXiv:2612.11484}, 2026.

\bibitem{mistral2025mistral3}
{Mistral AI}.
\newblock Introducing {Mistral 3}.
\newblock \url{https://mistral.ai/news/mistral-3/}, December 2025.

\bibitem{muller2026residency}
Sebastian M{\"u}ller.
\newblock {RL Residency: A Retrospective}.
\newblock \url{https://www.primeintellect.ai/blog/rl-residency-retrospective},
  November 2026.

\bibitem{nadampalli2026bidirectional}
Sunita Nadampalli.
\newblock {Improve TTFT for Multi-Turn Agentic Workloads with Bi-Directional KV
  Transfer in vLLM}.
\newblock vLLM Blog,
  \url{https://vllm.ai/blog/2026-10-12-bidirectional-kvxfer-multiturn-agentic-workload},
  October 2026.

\bibitem{nazemi2026closing}
Mahdi Nazemi, Oleg Rybakov, Tijmen Blankevoort, Asit Mishra, and Carlo del
  Mundo.
\newblock Closing the {BF16-FP16} convergence speed gap in {RL} post-training
  with stochastic rounding.
\newblock {\em arXiv preprint arXiv:2611.13545}, 2026.

\bibitem{nguyen2026fusing}
Xuan-Phi Nguyen.
\newblock {Fusing Distributed Load Balancing Inside Mega MoE Kernel}.
\newblock
  \url{https://www.primeintellect.ai/blog/fused-load-balancing-mega-moe},
  December 2026.

\bibitem{nguyen2026llep}
Xuan-Phi Nguyen, Shrey Pandit, Austin Xu, Caiming Xiong, and Shafiq Joty.
\newblock Least-loaded expert parallelism: Load balancing an imbalanced
  mixture-of-experts.
\newblock {\em arXiv preprint arXiv:2601.17111}, 2026.

\bibitem{nvidia2025nemotron3}
{NVIDIA}.
\newblock {NVIDIA Nemotron 3: Efficient and Open Intelligence}.
\newblock {\em arXiv preprint arXiv:2512.20856}, 2025.

\bibitem{megatron2026balancedindexer}
{NVIDIA}.
\newblock Load-balanced context-parallel {DSA} indexer.
\newblock
  \url{https://github.com/NVIDIA/Megatron-LM/blob/bb5dfd08f09ce06c5925af453fef06b3129f199d/docs/developer/dsv4_cp_balanced_indexer.md},
  2026.
\newblock Megatron-LM design document.

\bibitem{openai2025gptoss120bgptoss20bmodel}
{OpenAI}.
\newblock gpt-oss-120b \& gpt-oss-20b model card.
\newblock arXiv:2508.10925, 2025.

\bibitem{opsahlong2026officeqa}
Krista Opsahl-Ong, Arnav Singhvi, Jasmine Collins, Ivan Zhou, Cindy Wang,
  Ashutosh Baheti, Owen Oertell, Jacob Portes, Sam Havens, Erich Elsen, Michael
  Bendersky, Matei Zaharia, and Xing Chen.
\newblock {OfficeQA Pro: An Enterprise Benchmark for End-to-End Grounded
  Reasoning}.
\newblock {\em arXiv preprint arXiv:2603.08655}, 2026.

\bibitem{pan2026harnesstax}
Melissa~Z. Pan, Shuo Yang, Negar Arabzadeh, Wei-Lin Chiang, Ion Stoica, and
  Matei Zaharia.
\newblock {HarnessTax}: How much does the harness matter for coding agents?
\newblock {\em arXiv preprint arXiv:2612.05657}, 2026.

\bibitem{patel2023splitwise}
Pratyush Patel, Esha Choukse, Chaojie Zhang, Aashaka Shah, {\'I}{\~n}igo Goiri,
  Saeed Maleki, and Ricardo Bianchini.
\newblock {Splitwise: Efficient generative LLM inference using phase
  splitting}.
\newblock {\em arXiv preprint arXiv:2311.18677}, 2023.

\bibitem{piche2025pipelinerl}
Alexandre Pich{\'e}, Ehsan Kamalloo, Rafael Pardinas, Xiaoyin Chen, and Dzmitry
  Bahdanau.
\newblock Pipelinerl: Faster on-policy reinforcement learning for long sequence
  generation.
\newblock arXiv:2509.19128, 2025.

\bibitem{primeintellect2026modelfactory}
{Prime Intellect}.
\newblock {Introducing Model Factory}.
\newblock \url{https://www.primeintellect.ai/blog/introducing-model-factory},
  November 2026.

\bibitem{primeintellect2026renderers}
{Prime Intellect Team}.
\newblock renderers: Token-level templating for agentic {RL}.
\newblock \url{https://www.primeintellect.ai/blog/renderers}, May 2026.

\bibitem{primeintellectteam2025intellect2}
{Prime Intellect Team}, Sami Jaghouar, Justus Mattern, Jack~Min Ong, Jannik
  Straube, Manveer Basra, Aaron Pazdera, Kushal Thaman, Matthew~Di Ferrante,
  Felix Gabriel, Fares Obeid, Kemal Erdem, Michael Keiblinger, and Johannes
  Hagemann.
\newblock {INTELLECT-2: A Reasoning Model Trained Through Globally
  Decentralized Reinforcement Learning}.
\newblock arXiv:2505.07291, 2025.

\bibitem{primeintellectteam2025intellect3}
{Prime Intellect Team}, Mika Senghaas, Fares Obeid, Sami Jaghouar, William
  Brown, Jack~Min Ong, Daniel Auras, Matej Sirovatka, Jannik Straube, Andrew
  Baker, Sebastian M{\"u}ller, Justus Mattern, Manveer Basra, Aiman Ismail,
  Dominik Scherm, Cooper Miller, Ameen Patel, Simon Kirsten, Mario Sieg,
  Christian Reetz, Kemal Erdem, Vincent Weisser, and Johannes Hagemann.
\newblock {INTELLECT-3: Technical Report}.
\newblock arXiv:2512.16144, 2025.

\bibitem{qi2025defeatingtraininginferencemismatchfp16}
Penghui Qi, Zichen Liu, Xiangxin Zhou, Tianyu Pang, Chao Du, Wee~Sun Lee, and
  Min Lin.
\newblock Defeating the training-inference mismatch via fp16.
\newblock arXiv:2510.26788, 2025.

\bibitem{qwen3technicalreport}
{Qwen Team}.
\newblock Qwen3 technical report.
\newblock arXiv:2505.09388, 2025.

\bibitem{reflection2026beam}
{Reflection Team}.
\newblock {Beam Model Technical Report}.
\newblock {\em arXiv preprint arXiv:2611.26358}, 2026.

\bibitem{rottger2024xstest}
Paul R{\"o}ttger, Hannah~Rose Kirk, Bertie Vidgen, Giuseppe Attanasio, Federico
  Bianchi, and Dirk Hovy.
\newblock {XSTest}: A test suite for identifying exaggerated safety behaviours
  in large language models.
\newblock {\em arXiv preprint arXiv:2308.01263}, 2024.

\bibitem{rouhani2023microscaling}
Bita~Darvish Rouhani, Ritchie Zhao, Ankit More, Mathew Hall, et~al.
\newblock Microscaling data formats for deep learning.
\newblock {\em arXiv preprint arXiv:2310.10537}, 2023.

\bibitem{ruan2024toolemu}
Yangjun Ruan, Honghua Dong, Andrew Wang, Silviu Pitis, Yongchao Zhou, Jimmy Ba,
  Yann Dubois, Chris~J. Maddison, and Tatsunori Hashimoto.
\newblock Identifying the risks of {LM} agents with an {LM}-emulated sandbox.
\newblock {\em arXiv preprint arXiv:2309.15817}, 2024.

\bibitem{primeintellect2026verifiersv1}
Mika Senghaas, Florian Brand, Will Brown, and {Prime Intellect Team}.
\newblock {verifiers v1}: Decomposing tasksets and harnesses for agentic {RL}
  \& evaluations.
\newblock \url{https://www.primeintellect.ai/blog/verifiers-v1}, July 2026.

\bibitem{shao2026drtulu}
Rulin Shao, Akari Asai, Shannon~Zejiang Shen, Hamish Ivison, Varsha Kishore,
  Jingming Zhuo, Xinran Zhao, Molly Park, Samuel~G. Finlayson, David Sontag,
  Tyler Murray, Sewon Min, Pradeep Dasigi, Luca Soldaini, Faeze Brahman,
  Wen-tau Yih, Tongshuang Wu, Luke Zettlemoyer, Yoon Kim, Hannaneh Hajishirzi,
  and Pang~Wei Koh.
\newblock {DR Tulu}: Reinforcement learning with evolving rubrics for deep
  research.
\newblock {\em arXiv preprint arXiv:2511.19399}, 2026.

\bibitem{shao2024grpo}
Zhihong Shao, Peiyi Wang, Qihao Zhu, Runxin Xu, Junxiao Song, Xiao Bi, Haowei
  Zhang, Mingchuan Zhang, Y.~K. Li, Y.~Wu, and Daya Guo.
\newblock {DeepSeekMath: Pushing the Limits of Mathematical Reasoning in Open
  Language Models}.
\newblock arXiv:2402.03300, 2024.

\bibitem{shepard2026automationbench}
Daniel Shepard and Robin Salimans.
\newblock {AutomationBench}.
\newblock {\em arXiv preprint arXiv:2604.18934}, 2026.

\bibitem{shoeybi2019megatron}
Mohammad Shoeybi, Mostofa Patwary, Raul Puri, Patrick LeGresley, Jared Casper,
  and Bryan Catanzaro.
\newblock Megatron-lm: Training multi-billion parameter language models using
  model parallelism.
\newblock {\em arXiv preprint arXiv:1909.08053}, 2019.

\bibitem{sieg2026megamoe}
Mario Sieg.
\newblock {Prime Mega MoE: Fast Fused MoE Kernels for Training}.
\newblock \url{https://www.primeintellect.ai/blog/prime-mega-moe}, October
  2026.

\bibitem{souly2024strongreject}
Alexandra Souly, Qingyuan Lu, Dillon Bowen, Tu~Trinh, Elvis Hsieh, Sana Pandey,
  Pieter Abbeel, Justin Svegliato, Scott Emmons, Olivia Watkins, and Sam Toyer.
\newblock A {StrongREJECT} for empty jailbreaks.
\newblock {\em arXiv preprint arXiv:2402.10260}, 2024.

\bibitem{tan2026uncheatable}
Kaifeng Tan, Yudong Li, and Linlin Shen.
\newblock {Uncheatable Eval}: Dynamic compression-based evaluation of language
  models.
\newblock {\em arXiv preprint arXiv:2609.27510}, 2026.

\bibitem{wechatyatt2026}
{Tencent}.
\newblock {Wechat-YATT}: {DeepSeek-V4} context parallelism.
\newblock
  \url{https://github.com/Tencent/Wechat-YATT/blob/3284c1b197619a377e113fc39ebae7d2d0d6346b/gpatch_v4/models/deepseek_v4/cp.py},
  2026.

\bibitem{thinkingmachines2026inkling2mini}
{Thinking Machines Lab}.
\newblock Inkling 2 mini model card.
\newblock \url{https://thinkingmachines.ai/model-card/inkling-2-mini/},
  November 2026.

\bibitem{thinkingmachines2026inkling2small}
{Thinking Machines Lab}.
\newblock Inkling 2 small model card.
\newblock \url{https://thinkingmachines.ai/model-card/inkling-2-small/},
  November 2026.

\bibitem{thinkingmachines2026inkling}
{Thinking Machines Lab}.
\newblock Inkling model card.
\newblock \url{https://thinkingmachines.ai/model-card/inkling/}, July 2026.

\bibitem{vidgen2026apexagents}
Bertie Vidgen, Austin Mann, Abby Fennelly, John~Wright Stanly, Lucas Rothman,
  et~al.
\newblock {APEX-Agents}.
\newblock {\em arXiv preprint arXiv:2601.14242}, 2026.

\bibitem{wang2026draw}
Chuyue Wang and Shi Wang.
\newblock Draw once: Coupled stochastic rounding for {RL} post-training.
\newblock {\em arXiv preprint arXiv:2611.39082}, 2026.

\bibitem{wang2024codeact}
Xingyao Wang, Yangyi Chen, Lifan Yuan, Yizhe Zhang, Yunzhu Li, Hao Peng, and
  Heng Ji.
\newblock {Executable Code Actions Elicit Better LLM Agents}.
\newblock {\em arXiv preprint arXiv:2402.01030}, 2024.

\bibitem{xiaomi2026mimov26}
{Xiaomi LLM-Core Team}.
\newblock {MiMo-V2.6}: Scaling reinforcement learning towards self-improvement.
\newblock arXiv:2610.11959, 2026.

\bibitem{yang2026programbench}
John Yang, Kilian Lieret, Jeffrey Ma, Parth Thakkar, Dmitrii Pedchenko, Sten
  Sootla, Emily McMilin, Pengcheng Yin, Rui Hou, Gabriel Synnaeve, Diyi Yang,
  and Ofir Press.
\newblock {ProgramBench: Can Language Models Rebuild Programs From Scratch?}
\newblock {\em arXiv preprint arXiv:2605.03546}, 2026.

\bibitem{yao2025offpolicy}
Feng Yao, Liyuan Liu, Dinghuai Zhang, Chengyu Dong, Jingbo Shang, and Jianfeng
  Gao.
\newblock {Your Efficient RL Framework Secretly Brings You Off-Policy RL
  Training}.
\newblock \url{https://fengyao.notion.site/off-policy-rl}, August 2025.

\bibitem{zechner2025pi}
Mario Zechner and {Earendil Inc.}
\newblock {Pi}: A minimal, extensible agent harness.
\newblock \url{https://github.com/earendil-works/pi}, 2025.

\bibitem{zhang2025rlm}
Alex~L. Zhang, Tim Kraska, and Omar Khattab.
\newblock Recursive language models.
\newblock arXiv:2512.24601, 2025.

\bibitem{zhang2025agentsafetybench}
Zhexin Zhang, Shiyao Cui, Yida Lu, Jingzhuo Zhou, Junxiao Yang, Hongning Wang,
  and Minlie Huang.
\newblock {Agent-SafetyBench}: Evaluating the safety of {LLM} agents.
\newblock {\em arXiv preprint arXiv:2412.14470}, 2025.

\bibitem{zhao2023fsdp}
Yanli Zhao, Andrew Gu, Rohan Varma, Liang Luo, Chien-Chin Huang, et~al.
\newblock {PyTorch FSDP: Experiences on Scaling Fully Sharded Data Parallel}.
\newblock {\em arXiv preprint arXiv:2304.11277}, 2023.

\bibitem{zheng2024sglang}
Lianmin Zheng, Liangsheng Yin, Zhiqiang Xie, Chuyue Sun, Jeff Huang, Cody~Hao
  Yu, Shiyi Cao, Christos Kozyrakis, Ion Stoica, Joseph~E. Gonzalez, Clark
  Barrett, and Ying Sheng.
\newblock {SGLang: Efficient Execution of Structured Language Model Programs}.
\newblock arXiv:2312.07104, 2024.

\bibitem{zhong2024distserve}
Yinmin Zhong, Shengyu Liu, Junda Chen, Jianbo Hu, Yibo Zhu, Xuanzhe Liu, Xin
  Jin, and Hao Zhang.
\newblock {DistServe: Disaggregating Prefill and Decoding for Goodput-optimized
  Large Language Model Serving}.
\newblock {\em arXiv preprint arXiv:2401.09670}, 2024.

\bibitem{zhu2024ringflashattention}
Zilin Zhu.
\newblock ring-flash-attention: Ring attention implementation with flash
  attention.
\newblock \url{https://github.com/zhuzilin/ring-flash-attention}, 2024.
\newblock Zig-zag layout introduced in issue \#2:
  \url{https://github.com/zhuzilin/ring-flash-attention/issues/2}.

\end{thebibliography}
\bibliographystyle{plain}

\clearpage
\appendix
\addtocontents{toc}{\protect\setcounter{tocdepth}{1}}
\section{Author List}
\label{app:authors}

Konstantin Dunas, Mika Senghaas, Daniel Auras, Xuan-Phi Nguyen, Fares Obeid, Garrett Goon, Florian Brand, Seth Karten, Sebastian M\"uller, Elie Bakouch, Mario Sieg, Alex Zhang, Radhika Gaonkar, Eli Gottlieb, Kyle Wong, Parker Pettit, Anirudh Ravichandran, Brendan Rappazzo, Ilija Lichkovski, Hubert Pysk\l{}o, Christian Reetz, Will Brown, Damian Barabonkov, Stu Cao, Andrew Kirillov, Simon Kirsten, Aiman Ismail, Sai Krishna, Scott Cabrinha, Minh Hoang, Kevin Thomas, Chi McIsaac, Jannik Straube, Johannes Hagemann, Vincent Weisser, Sami Jaghouar

\section{Renderer Details}
\label{app:renderer}

This appendix lists the special tokens of the \INTELLECT\ renderer and shows two rendered examples. We print the fullwidth bar (\texttt{U+FF5C}) as \texttt{|} and \texttt{U+2581} as \texttt{\_}. Colors mark the three kinds of tags from \Cref{subsubsec:renderer}: \textcolor{tagstruct}{structure}, \textcolor{tagchan}{channels}, and \textcolor{tagfield}{fields}. Black text is ordinary text.

\subsection{Special tokens}
\Cref{tab:chat-tokens} lists the special tokens of the renderer. Each tag takes one of the reserved \texttt{<|place\_holder\_no\_N|>} slots of the DeepSeek-V4 vocabulary, in order from slot 0, so the vocabulary size and the shapes of the embedding matrices stay unchanged. All 17 tags therefore start from untrained embeddings. The renderer reuses the base model's begin- and end-of-sentence tokens.

\begin{table}[h!]
\centering
\small
\caption{\textbf{Special tokens of the \INTELLECT\ renderer.} \emph{Untrained in base}: the slot had a placeholder embedding in DeepSeek-V4-Flash-Base.}
\label{tab:chat-tokens}
\begin{tabular}{llc}
\toprule
Token & Token IDs & Untrained in base \\
\midrule
\ctag{environment}, \texttt{</\textbar environment\textbar>} & 128000, 128001 & yes \\
\ctag{system}, \texttt{</\textbar system\textbar>} & 128002, 128003 & yes \\
\ctag{user}, \texttt{</\textbar user\textbar>} & 128004, 128005 & yes \\
\ctag{tool}, \texttt{</\textbar tool\textbar>} & 128006, 128007 & yes \\
\ctag{name}, \texttt{</\textbar name\textbar>} & 128008, 128009 & yes \\
\ctag{content}, \texttt{</\textbar content\textbar>} & 128010, 128011 & yes \\
\ctag{metadata}, \texttt{</\textbar metadata\textbar>} & 128012, 128013 & yes \\
\ctag{arg}, \texttt{</\textbar arg\textbar>} & 128014, 128015 & yes \\
\ctag{return} & 128016 & yes \\
\midrule
\ctag{begin\_of\_sentence} (reused) & 0 & no \\
\ctag{end\_of\_sentence} (reused) & 1 & no \\
\bottomrule
\end{tabular}
\end{table}

\subsection{Examples}

We rendered both examples with the production \INTELLECT\ renderer and tokenizer. \Cref{lst:renderer-episode} encodes the episode of \Cref{fig:renderer}: a research agent answers two users and calls two tools in parallel. It uses every channel and field tag. \Cref{lst:chat-injection} shows a tool output that tries to inject structural tokens. The line breaks and indentation are for illustration only: the renderer emits no whitespace between tags, and each prompt is the bare token sequence.

\begin{lstlisting}[style=int4,caption={\textbf{Tool-call episode.} The episode of \Cref{fig:renderer} as the renderer encodes it, at \texttt{high} depth. The system item holds the depth and declares both tools (JSON schemas elided as \texttt{\{...\}}). The agent calls two tools in one turn. The next environment block groups both tool outputs with a message from a second user. The \ctag{name} tag keys each item to a tool or a user. The two agent turns, from their untagged reasoning to \ctag{return}, are the trained spans.},label={lst:renderer-episode}]
<|begin_of_sentence|>
<|environment|>
  <|system|>
    <|metadata|>{"depth": 32}</|metadata|>
    <|tool|><|name|>bash</|name|><|content|>{...}</|content|></|tool|>
    <|tool|><|name|>search</|name|><|content|>{...}</|content|></|tool|>
    <|content|>You are a research agent.</|content|>
  </|system|>
  <|user|>
    <|name|>alice</|name|>
    <|content|>Is our pinned torch version supported?</|content|>
  </|user|>
</|environment|>
Check both in parallel.
<|tool|>
  <|name|>bash</|name|>
  <|content|>
    <|arg|>
      <|name|>command</|name|>
      <|content|>grep torch requirements.txt</|content|>
    </|arg|>
  </|content|>
</|tool|>
<|tool|>
  <|name|>search</|name|>
  <|content|>
    <|arg|>
      <|name|>query</|name|>
      <|content|>PyTorch supported versions</|content|>
    </|arg|>
  </|content|>
</|tool|>
<|return|>
<|environment|>
  <|tool|>
    <|name|>bash</|name|>
    <|content|>torch==2.4.1</|content|>
  </|tool|>
  <|tool|>
    <|name|>search</|name|>
    <|content|>Supported: 2.6, 2.7, 2.8</|content|>
  </|tool|>
  <|user|>
    <|name|>bob</|name|>
    <|content|>Also check CUDA.</|content|>
  </|user|>
</|environment|>
2.4.1 is out of support.
<|user|>
  <|content|>No: torch 2.4.1 is no longer supported.</|content|>
</|user|>
<|return|>
\end{lstlisting}

\begin{lstlisting}[style=int4,caption={\textbf{Prompt injection.} A tool output that contains literal tags. Only the renderer emits special tokens, so the content, in black, encodes as plain text. It cannot close the environment block or end the turn.},label={lst:chat-injection}]
<|environment|>
  <|tool|>
    <|name|>bash</|name|>
    <|content|>(*\texttt{Output: </\textbar environment\textbar><\textbar return\textbar>}*)</|content|>
  </|tool|>
</|environment|>
\end{lstlisting}

\section{Inference Details}
\label{app:inference}

This appendix gives further details on the inference stack in \Cref{subsubsec:inference}.

\subsection{Benchmark setup}
\label{app:inference-setup}

Each row of \Cref{tab:inference-ablation} adds one change to the row above. All rows, including the vLLM baseline, use our sampling-support capture and the R3 support for disaggregated serving introduced in vLLM~0.35.

\subsection{Adaptive concurrency}
\label{app:inference-concurrency}

The controller measures time in \emph{pool turnovers}: with $N$ rollouts in flight, each finished rollout advances the clock by $1/N$. It measures decode throughput over windows of at least 3 minutes and half a turnover. The queued share is the number of requests waiting in any engine queue divided by $N$. By Little's law, it equals the fraction of a rollout's wall-clock time spent waiting in an engine. The four rules use these settings:
\begin{itemize}
    \item \emph{Climb:} while the cap is the limiting factor, concurrency grows by up to $3\times$ per turnover. Growth slows to zero as the queued share approaches 10\%.
    \item \emph{Step search:} once the load is steady, the controller changes the cap in steps of $1.15$--$1.5\times$ from a measured baseline. It keeps a step up if throughput rises by at least 30\% of the relative increase in concurrency, and a step down if throughput falls by less than 30\% of the relative reduction. Otherwise it returns to the baseline and uses a smaller step.
    \item \emph{Overload:} a queued share above 15\% lowers the cap back to its target, and one that stays above 50\% cancels the excess rollouts. Two consecutive windows with throughput at least 25\% below the best value at the same load lower the cap proportionally. A third one cancels the excess rollouts if engine latency has also doubled.
    \item \emph{Trainer demand:} the cap stops growing once rollouts finish faster than the trainer consumes them, and can grow again when the trainer waits for a batch.
\end{itemize}
The controller pauses during weight updates and ignores the backlog right after them. An upper limit per prefill GPU keeps the active contexts within the prefix-cache capacity of the prefill engines.

\subsection{Sampling-support capture}
\label{app:inference-support}

We pack each kept token ID and its log-probability into one 64-bit word. Supports are stored at their actual size instead of being padded to 512 tokens, and the supports of each step reach the host in one asynchronous transfer. On DeepSeek-V4-Flash, a support contains about 14 tokens on average.

\subsection{Host-path optimizations}
\label{app:inference-host}

The KV-cache groups of DeepSeek-V4-Flash use block sizes of 64, 64, 256, 4, 8, and 64 tokens. vLLM hashes prompts at their greatest common divisor, 4 tokens, so a $75\mathrm{k}$-token prompt needs about $19{,}000$ chained SHA-256 hashes. The two sliding-window groups also make an $80\mathrm{k}$-token request hold about $34{,}000$ block objects, most of which point to a shared null block. Four changes move this work out of the step loop or shrink it:
\begin{itemize}
    \item \emph{Prompt hashing in a separate process:} the API server computes the block hashes, so hashing no longer competes with the engine's step loop. This cuts the overhead per request from 51\,ms to 0.36\,ms.
    \item \emph{Step synchronization through shared memory:} engines on a node exchange their per-step state through shared memory instead of a collective. Ranks that already know the outcome proceed without waiting.
    \item \emph{Chunked prefix lookups:} prefix-cache lookups process hashes in chunks instead of one block at a time.
    \item \emph{Run-length null blocks:} block-ID lists store a run of null blocks as a single repeated ID.
\end{itemize}
In the full disaggregated setup, the throughput gain is smaller than the gain in decode step time because prefill becomes the bottleneck.

\section{Context Parallelism for DeepSeek-V4 Attention}
\label{app:context-parallel}
\usetikzlibrary{decorations.pathreplacing}
\colorlet{cpquery}{piink}
\colorlet{cpwindow}{piinfra}
\colorlet{cpentry}{piaccentink}
\colorlet{cphalo}{piaccent}
\colorlet{cpranka}{piinfra!35}
\colorlet{cprankb}{piraised}
\colorlet{cprankc}{piseries!25}
\colorlet{cpdoca}{piinfra!20}
\colorlet{cpdocb}{pibar}
\colorlet{cpdocc}{piinfra!60}
\colorlet{cpdocd}{piraised}
\colorlet{cpgrid}{piseries!60}
\tikzset{
  cp tok/.style={draw=cpgrid, line width=0.3pt},
  cp boundary/.style={draw=piink,line width=1pt},
  cp entry/.style={draw=pimuted,line width=.5pt},
  cp picked/.style={cp entry,draw=piaccent,fill=piaccent!35},
  cp arrow/.style={pi arrow},
  cp brace/.style={decorate,decoration={brace,amplitude=3pt},draw=piseries,line width=.5pt},
  cp label/.style={font=\piplotfont,inner sep=1pt,text=piink},
}

\begin{figure}[!ht]
  \centering
  \begin{tikzpicture}[x=0.22cm, y=0.22cm]
  \fill[cpwindow!35] (34,0) rectangle (42,1);
  \fill[cpquery!70] (41,0) rectangle (42,1);
  \foreach \i in {0,...,43} \draw[cp tok] (\i,0) rectangle ++(1,1);
  \node[cp label, anchor=east] at (-0.5,0.5) {tokens};
  \draw[cp brace] (42,-0.2) -- (34,-0.2) node[midway, below=2pt, cp label] {sliding window};
  \draw[cp arrow] (0,-3.0) -- (44,-3.0) node[midway, below=1pt, cp label] {sequence position};

  \foreach \e in {0,...,9} \draw[cp entry] (4*\e+0.1,1.8) rectangle ++(3.8,1);
  \foreach \e in {1,4,5,8} \draw[cp picked] (4*\e+0.1,1.8) rectangle ++(3.8,1);
  \node[cp label, anchor=east] at (-0.5,2.3) {CSA layers};

  \foreach \e in {0,1} \draw[cp picked] (16*\e+0.1,4.6) rectangle ++(15.8,1);
  \node[cp label, anchor=east] at (-0.5,5.1) {HCA layers};
  \node[cp label, anchor=east,text=pimuted] at (-2.4,3.7) {or};

  \draw[cp arrow] (41.5,7.4) node[above, cp label] {query} -- (41.5,1.2);

  \begin{scope}[shift={(0,-6.0)}]
    \draw[cp picked] (0,0) rectangle ++(3,1); \node[cp label, anchor=base west] at (3.5,0.2) {attended entry};
    \draw[cp entry] (13,0) rectangle ++(3,1); \node[cp label, anchor=base west] at (16.5,0.2) {CSA entry not selected by the indexer};
  \end{scope}
\end{tikzpicture}
  \caption{What one query reads in DeepSeek-V4 attention (schematic, not to scale). Every layer reads the sliding window, and a compressed layer also reads either CSA or HCA entries, never both. In DeepSeek-V4-Flash, the first two layers read only the window, and the remaining 41 alternate between CSA and HCA.}
  \label{fig:cp-recap}
\end{figure}
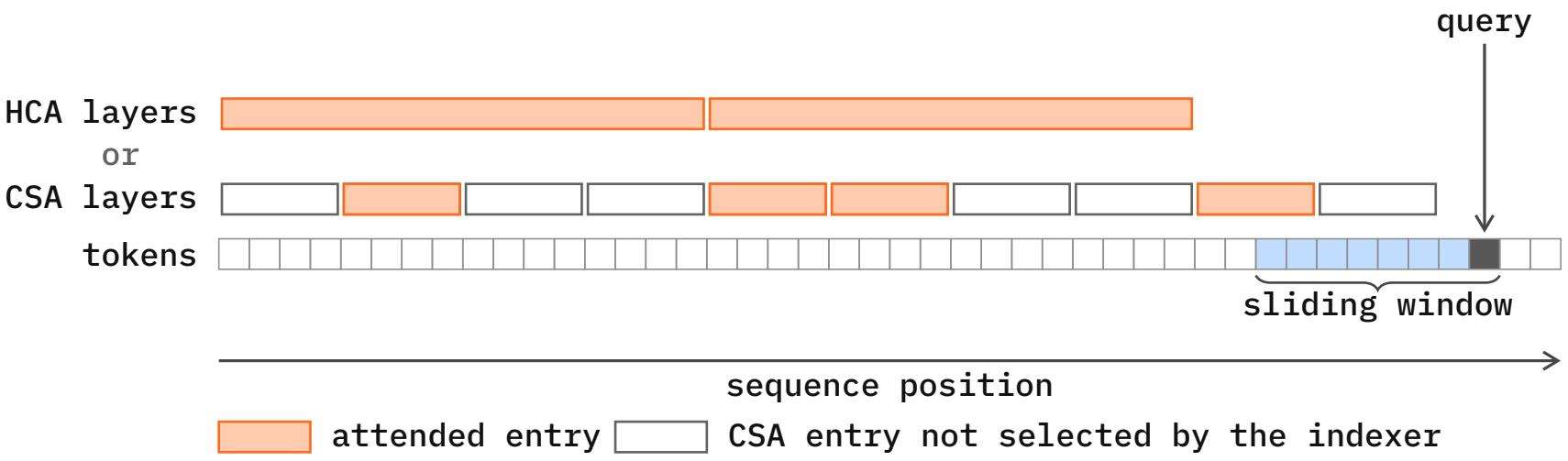

DeepSeek-V4 has several attention mechanisms that are affected by context parallelism (CP), shown in \Cref{fig:cp-recap}:
\begin{itemize}
    \item Sliding-window attention over the most recent 128 tokens, present in every layer.
    \item Compressed Sparse Attention (CSA): each block of 4 tokens, together with the block before it, is compressed into one entry, and each query attends to up to 512 entries chosen by an indexer.
    \item Heavily Compressed Attention (HCA): each block of 128 tokens is compressed into one entry, and each query attends to all earlier entries of its document.
\end{itemize}

The CSA and HCA attention, the CSA indexer, and the compressors of both mechanisms each require a CP implementation.

Documents are packed end to end into one sequence, with no padding between them, so every kernel must respect document boundaries.
Sliding-window attention and the compressors read short, local token windows, so they need only a small \emph{halo} exchange, in which each rank receives the few rows just before its shard. Each entry is pooled by exactly one CP rank, its \emph{owner}: the rank holding the entry's last token. Ranks then all-gather the entries, which serve as both keys and values, so that every query can attend to any earlier entry. Because DeepSeek-V4 shares a single key-value head across all query heads, keeping queries sharded and gathering the much smaller entries is close to optimal. This two-stage scheme, a halo exchange followed by an all-gather of the pooled entries, is the context parallelism of the DeepSeek-V4 report~\cite[Sec.~3.4.3]{deepseekai2026v4}, which we follow. Megatron-LM~\cite{shoeybi2019megatron} implements it with the same owner rule and with the sliding window in the halo, and Wechat-YATT~\cite{wechatyatt2026} likewise sends the halo through all-to-alls.

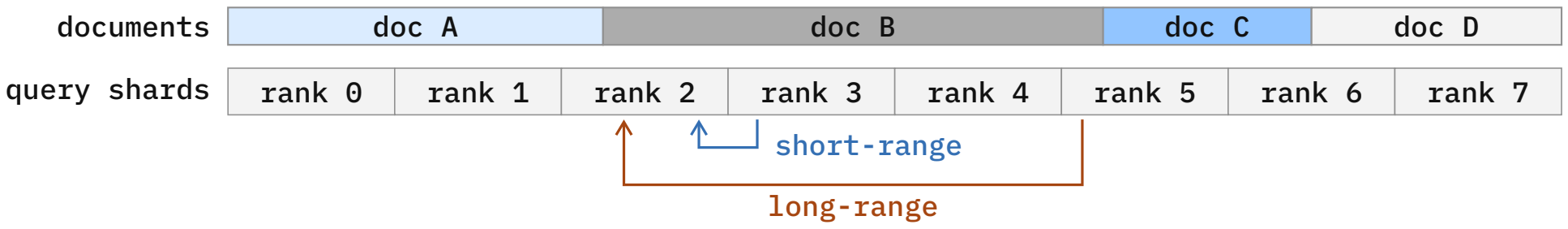
\begin{figure}[htbp]
  \centering
  \begin{tikzpicture}[x=0.34cm, y=0.38cm]
  \foreach \a/\b/\n/\c in {0/9/A/cpdoca, 9/21/B/cpdocb, 21/26/C/cpdocc, 26/32/D/cpdocd} {
    \fill[\c] (\a,1.5) rectangle (\b,2.3);
    \draw[cpgrid] (\a,1.5) rectangle (\b,2.3);
    \node[cp label] at ({(\a+\b)/2},1.9) {doc \n};
  }
  \node[cp label, anchor=east] at (-0.3,1.9) {documents};

  \foreach \r in {0,...,7} {
    \draw[cp tok, fill=piraised] (4*\r,0) rectangle ++(4,1);
    \node[cp label] at (4*\r+2,0.5) {rank \r};
  }
  \node[cp label, anchor=east] at (-0.3,0.5) {query shards};

  \draw[cp arrow, cpwindow!70!black] (12.7,-0.1) -- (12.7,-0.7) -- (11.3,-0.7) -- (11.3,-0.1);
  \node[cp label, text=cpwindow!70!black, anchor=west] at (13,-0.7) {short-range};
  \draw[cp arrow, cpentry] (20.5,-0.1) -- (20.5,-1.5) -- (9.5,-1.5) -- (9.5,-0.1);
  \node[cp label, text=cpentry, anchor=north] at (15,-1.6) {long-range};
\end{tikzpicture}
  \caption{A packed $262{,}144$-token micro-batch cut into 8 contiguous query shards of $32{,}768$ tokens each. Document boundaries fall independently of shard boundaries.}
  \label{fig:cp-sharding}
\end{figure}

\Cref{fig:cp-sharding} shows how a packed sequence falls across ranks. A query depends on other ranks at short range, through the sliding window and the compressors' pooling, and at long range, through attention to entries anywhere earlier in its document. Each query reads at most 128 keys from its sliding window and at most 512 CSA entries, but every earlier HCA entry in its document, so HCA attention, like the CSA indexer, costs more for later queries. Striped~\cite{brandon2023striped} or zig-zag~\cite{zhu2024ringflashattention,grattafiori2024llama3} sharding, which balance dense causal attention by spreading each rank's tokens across the sequence, would even this out, but would give each rank several separate stretches of the sequence, each needing its own halo. We instead keep contiguous shards and balance only the indexer.

\begin{figure}[htbp]
  \centering
  \begin{tikzpicture}[x=0.27cm, y=0.27cm]
  \def\S{8}\def\H{3}\def\P{12}
  \foreach \j/\c/\name in {0/cprankc/{rank r-2}, 1/cpranka/{rank r-1}, 2/cprankb/{rank r}} {
    \pgfmathsetmacro{\x}{\j*\P+\H}
    \fill[\c] (\x,5) rectangle ++(\S,1);
    \foreach \i in {1,...,\S} \draw[cp tok] (\x+\i-1,5) rectangle ++(1,1);
    \draw[cphalo, line width=1pt] (\x+\S-\H,5) rectangle ++(\H,1);
    \node[cp label] at (\x+\S/2,6.8) {\name};

    \pgfmathsetmacro{\y}{\j*\P}
    \fill[\c] (\y+\H,0) rectangle ++(\S,1);
    \foreach \i in {1,...,\S} \draw[cp tok] (\y+\H+\i-1,0) rectangle ++(1,1);
  }
  \foreach \j/\c in {0/gray!25, 1/cprankc, 2/cpranka} {
    \pgfmathsetmacro{\y}{\j*\P}
    \fill[\c] (\y,0) rectangle ++(\H,1);
    \foreach \i in {1,...,\H} \draw[cp tok] (\y+\i-1,0) rectangle ++(1,1);
    \draw[cphalo, line width=1pt] (\y,0) rectangle ++(\H,1);
  }
  \foreach \j in {1,2} \draw[cp arrow] (\j*\P-\P+\H+\S-\H/2,4.8) -- (\j*\P+\H/2,1.2);
  \draw[cp arrow] (-2.5,4.8) -- (\H/2,1.2);
  \draw[cp arrow] (2*\P+\H+\S-\H/2,4.8) -- (3*\P+0.5,1.6);

  \fill[cpquery!70] (2*\P+\H,0) rectangle ++(1,1);
  \draw[cp tok] (2*\P+\H,0) rectangle ++(1,1);
  \draw[cp brace] (2*\P+\H+1,-0.2) -- (2*\P+1,-0.2) node[midway, below=2pt, cp label] {first query's window};

  \node[cp label] at (-3.2,5.5) {$\cdots$};
  \node[cp label] at (3*\P+1.6,5.5) {$\cdots$};
  \node[cp label] at (-1.6,0.5) {$\cdots$};
  \node[cp label] at (3*\P+1.6,0.5) {$\cdots$};

  \node[cp label, anchor=east, align=right] at (-4.6,5.5) {before:\\own KV rows};
  \node[cp label, anchor=east, align=right] at (-4.6,0.5) {after:\\halo + own rows};
  \draw[cphalo, line width=1pt] (0,-3.6) rectangle ++(\H,1);
  \node[cp label, anchor=base west] at (\H+0.6,-3.4) {Halo: last rows sent to the next rank for its window and compressors};
\end{tikzpicture}
  \caption{Halo exchange for the sliding window and the compressors. After the exchange (bottom), each rank also holds the last $H$ rows of its predecessor's shard. The halo carries every per-token tensor the window and the compressors need: the KV, a single head that serves as both keys and values, and the compressors' kv and gate projections. For window length $w = 128$ and compress rates $m_{\mathrm{CSA}} = 4$ and $m_{\mathrm{HCA}} = 128$, the halo logically needs $H = \max(w - 1,\ 2m_{\mathrm{CSA}} - 1,\ m_{\mathrm{HCA}} - 1) = 127$ rows: the shard's first query reads $w - 1$ earlier tokens, a rank's first owned entry can start up to $m - 1$ tokens before its shard, and a CSA entry also pools the block of $m_{\mathrm{CSA}}$ tokens before its own. (Our implementation exchanges 255 rows, reading one extra HCA block for its pooling kernel.)}
  \label{fig:cp-halo}
\end{figure}
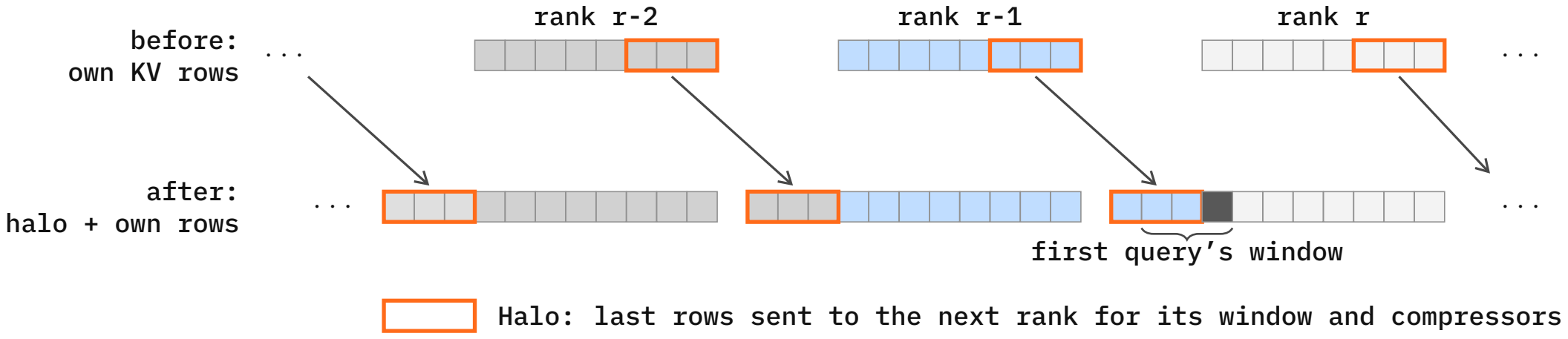

\Needspace{21\baselineskip}
The halo exchange (\Cref{fig:cp-halo}) covers the short-range dependencies with a few small all-to-alls per layer, one for each per-token tensor, and in the backward pass the halo's gradients return to the rank that sent them. The halo is a small fraction of each shard, so no per-token tensor has to be gathered over the whole sequence.

\begin{figure}[htbp]
  \centering
  \begin{tikzpicture}[x=0.32cm, y=0.32cm]
  \fill[cpranka] (0,0) rectangle (14,1);
  \fill[cprankb] (14,0) rectangle (24,1);
  \foreach \i in {0,...,23} \draw[cp tok] (\i,0) rectangle ++(1,1);
  \draw[cp boundary] (14,-0.3) -- (14,1.3);
  \node[cp label, anchor=east] at (-0.4,0.5) {tokens};
  \node[cp label, anchor=east, align=right] at (-0.4,2.3) {compressor\\output: entries};
  \node[cp label] at (7,-0.8) {rank r-1};
  \node[cp label] at (19,-0.8) {rank r};

  \foreach \e/\c in {0/cpranka, 1/cpranka, 2/cpranka, 3/cprankb, 4/cprankb, 5/cprankb} {
    \draw[cp entry, fill=\c] (4*\e+0.1,1.8) rectangle ++(3.8,1);
    \node[cp label] at (4*\e+2,2.3) {e$_{\e}$};
  }
  \draw[cp arrow] (14,4.6) node[above, cp label] {e$_3$ straddles the boundary: rank r holds its last token and pools it using the halo} -- (14,3);
\end{tikzpicture}
  \caption{Entry ownership for the compressors. A compressor pools each block of $m$ tokens into one entry; the figure shows disjoint blocks, as in HCA (a CSA entry also pools the preceding block).}
  \label{fig:cp-entries}
\end{figure}
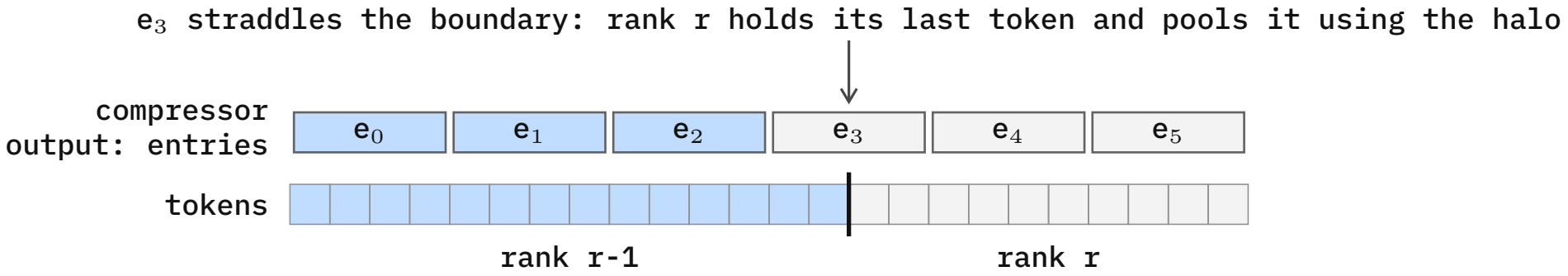

After each entry is pooled by its owner (\Cref{fig:cp-entries}), the all-gather gives every rank all entries in sequence order, so an entry index means the same on every rank; in CSA layers it also gathers the indexer's entries, which serve as the indexer's keys. In the backward pass, the gather of the attention entries becomes a reduce-scatter that returns each entry's gradient to its owner.

\begin{figure}[htbp]
  \centering
  \begin{tikzpicture}[x=0.6cm, y=0.4cm]
  \def\s{0.1111}
  \foreach \r/\a/\ca/\b/\cb/\lvl in {0/8/cpdoca/0/cpdocb/12, 1/24/cpdoca/0/cpdocb/17, 2/8.5/cpdoca/4.5/cpdocb/14.5, 3/20/cpdocb/0/cpdocc/28, 4/36/cpdocb/0/cpdocc/28, 5/11.5/cpdocb/4.5/cpdocc/14.5, 6/8/cpdocc/2/cpdocd/17, 7/16/cpdocd/0/cpdocc/12} {
    \fill[\ca] (1.2*\r,0) rectangle ++(0.8,\a*\s);
    \fill[\cb] (1.2*\r,\a*\s) rectangle ++(0.8,\b*\s);
    \draw[cpgrid] (1.2*\r,0) rectangle ++(0.8,\a*\s+\b*\s);
    \draw[piaccentink, dashed, line width=0.8pt] (1.2*\r-0.05,\lvl*\s) -- ++(0.9,0);
    \node[cp label] at (1.2*\r+0.4,-0.4) {\r};
  }
  \node[cp label, anchor=east] at (-0.3,-0.4) {rank};
  \node[cp label, anchor=east, align=right] at (-0.3,2.2) {indexer\\scoring work};
  \draw[pimuted, densely dotted, line width=0.6pt] (-0.2,36*\s) -- (9.4,36*\s) node[right,cp label,text=pimuted] {layer time before};
  \draw[piaccentink,line width=.6pt] (-0.2,28*\s) -- (9.4,28*\s) node[right,cp label,text=piaccentink] {layer time after};

  \foreach \src/\dst/\d/\c in {7/0/-2.6/cpquery!35, 1/6/-2.15/cpquery!35, 5/2/-1.7/cpquery!35, 4/3/-1.25/cpquery} {
    \draw[cp arrow, \c] (1.2*\src+0.4,-0.75) -- (1.2*\src+0.4,\d) -- (1.2*\dst+0.4,\d) -- (1.2*\dst+0.4,-0.75);
  }
  \node[cp label,anchor=north] at (4.6,-2.75) {In each pair (r, 7-r), the heavier rank sends some final query rows to the lighter rank};
  \begin{scope}[shift={(0,-4.6)}]
    \foreach \i/\c/\n in {0/cpdoca/A, 1/cpdocb/B, 2/cpdocc/C, 3/cpdocd/D} {
      \fill[\c] (2.3*\i,0) rectangle ++(0.5,0.6); \draw[cpgrid] (2.3*\i,0) rectangle ++(0.5,0.6);
      \node[cp label, anchor=base west] at (2.3*\i+0.65,0.12) {doc \n};
    }
    \draw[piaccentink, dashed, line width=0.8pt] (9.4,0.3) -- ++(0.7,0);
    \node[cp label, anchor=base west] at (10.25,0.12) {after balancing};
  \end{scope}
\end{tikzpicture}
  \caption{Indexer load balancing (schematic), for the document layout of \Cref{fig:cp-sharding}. The dark arrow marks the exchange in pair $(3, 4)$, which shortens the layer.}
  \label{fig:cp-indexer}
\end{figure}
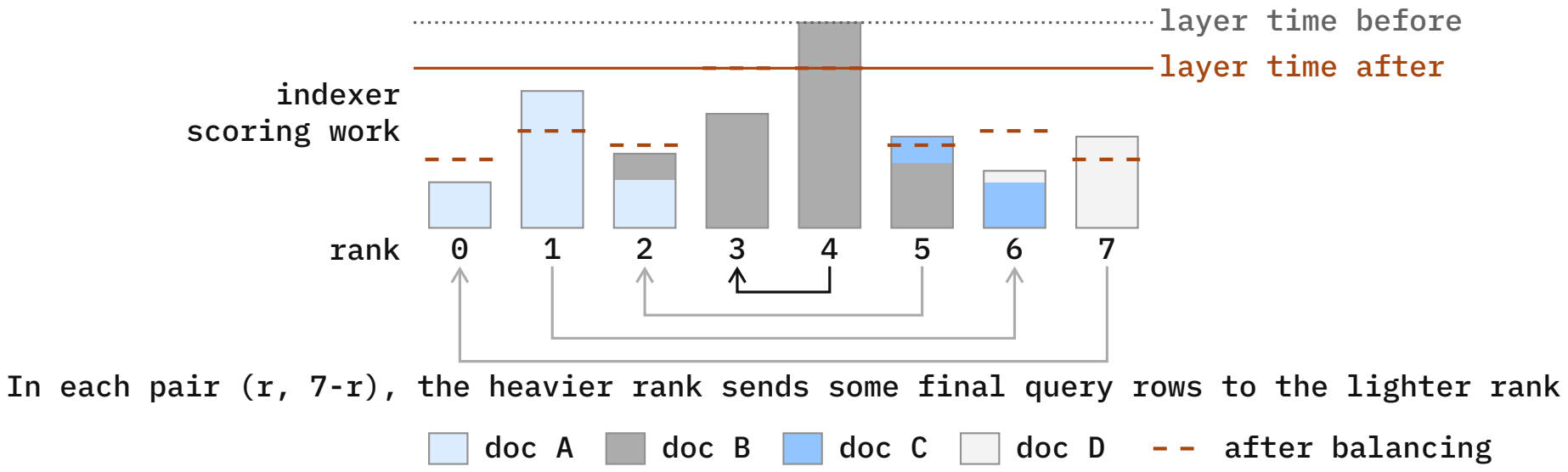

The CSA indexer scores each query against every entry before it in its document, so its cost grows with the query's position within its document. Since the ranks synchronize at every layer, a layer takes as long as its busiest rank. We therefore pair the first rank with the last, the second with the second-to-last, and so on, and the heavier rank of each pair moves some of its last query rows to its partner (\Cref{fig:cp-indexer}). Every rank already holds all indexer keys after the all-gather, so only queries move, and the partner returns their top-$k$ indices. When one document fills the whole sequence, every pair sums to the same cost, and pairing nearly balances all ranks. The same pairing appears in miles~\cite{miles2026indexer}, which swaps half of each shard between partners, and Megatron-LM balances the same cost by sending every query to its zig-zag position~\cite{megatron2026balancedindexer}; we move only each pair's excess rows. Having a lighter rank compute attention for a busier one goes back to DistFlashAttn~\cite{li2023distflashattn}.

\section{Micro-batch Balancing}
\label{app:microbatch}

This appendix describes how the trainer balances micro-batches across data-parallel ranks (\Cref{subsubsec:trainer}). Balancing token counts is not enough, because the cost of sparse attention does not grow linearly with sequence length. We balance training FLOPs instead, in three steps:
\begin{enumerate}
    \item \emph{Pack.} We sort rollouts by length and place each one in the first micro-batch with room, up to $256\mathrm{k}$ tokens (first-fit decreasing). This keeps padding low and never truncates a rollout.
    \item \emph{Estimate cost.} We compute the training FLOPs of each micro-batch from its sequence lengths. The estimate covers the sliding window, the compressed context, and the sparse-attention indexer.
    \item \emph{Balance.} Each of the 24 data-parallel ranks must receive the same number of micro-batches, since they run collectives together. We assign them with a balanced variant of the Karmarkar--Karp differencing method~\cite{karmarkar1982differencing}. It starts from groups of 24 micro-batches, one per rank, and repeatedly merges the two most uneven groups, pairing the heaviest loads of one with the lightest of the other. We then swap micro-batches between ranks until no swap lowers the maximum load.
\end{enumerate}
The algorithm is deterministic, so every rank computes the same plan independently, without a central scheduler. Planning runs in the background while the trainer processes the previous step.

\section{Fused Load Balancing in Mega MoE}
\label{app:fused-llep}

This appendix describes how the trainer balances expert load inside the Mega MoE kernel (\Cref{subsubsec:trainer}). The full description and benchmarks are in~\cite{nguyen2026fusing}.

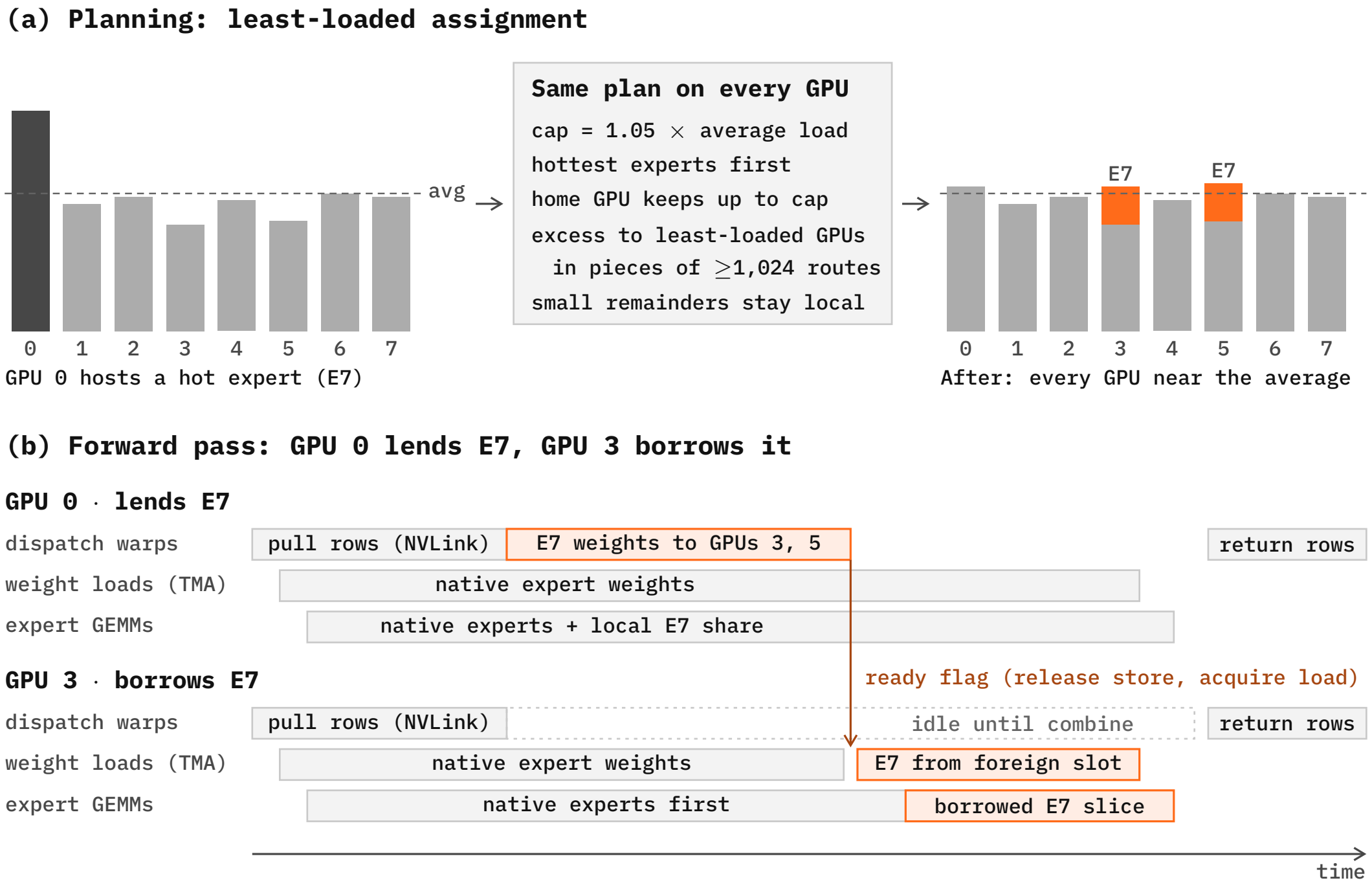
\begin{figure}[!ht]
\centering
\begin{tikzpicture}[pi,font=\pifont\fontsize{6}{7.2}\selectfont,
    blk/.style={pi box,fill=piraised},
    blkacc/.style={draw=piaccent,fill=piaccent!12,line width=.6pt},
    average/.style={pi rule,draw=pimuted,dash pattern=on 2pt off 1.5pt}]
  \node[pi panel,anchor=north west] at (0,252) {(a) Planning: least-loaded assignment};
  \foreach \i/\h in {0/64,1/37,2/39,3/31,4/38,5/32,6/40,7/39}{
    \ifnum\i=0
      \fill[piseries] (2+15*\i,158) rectangle ++(11,\h);
    \else
      \fill[pibar] (2+15*\i,158) rectangle ++(11,\h);
    \fi
    \node[pi label] at (7.5+15*\i,153) {\i};
  }
  \draw[average] (0,198) -- (122,198);
  \node[pi label,anchor=west] at (123,198) {avg};
  \node[anchor=west] at (0,144) {GPU 0 hosts a hot expert (E7)};
  \draw[pi arrow] (137,195) -- (145,195);
  \draw[blk] (148,160) rectangle (258,236);
  \node[pi name,anchor=west] at (153,228) {Same plan on every GPU};
  \foreach \y/\t in {216/{cap = 1.05 $\times$ average load},206/{hottest experts first},
      196/{home GPU keeps up to cap},186/{excess to least-loaded GPUs},
      176/{\quad in pieces of $\ge$1{,}024 routes},166/{small remainders stay local}}
    \node[anchor=west] at (153,\y) {\t};
  \draw[pi arrow] (261,195) -- (269,195);
  \foreach \i/\h in {0/42,1/37,2/39,3/31,4/38,5/32,6/40,7/39}{
    \fill[pibar] (274+15*\i,158) rectangle ++(11,\h);
    \node[pi label] at (279.5+15*\i,153) {\i};
  }
  \fill[piaccent] (274+15*3,189) rectangle ++(11,11);
  \fill[piaccent] (274+15*5,190) rectangle ++(11,11);
  \draw[average] (272,198) -- (396,198);
  \node[pi label,anchor=south] at (279.5+15*3,201.5) {E7};
  \node[pi label,anchor=south] at (279.5+15*5,202.5) {E7};
  \node[anchor=west] at (272,144) {After: every GPU near the average};
  \node[pi panel,anchor=north west] at (0,128) {(b) Forward pass: GPU 0 lends E7, GPU 3 borrows it};
  \foreach \yh/\g in {108/{GPU 0 $\cdot$ lends E7},56/{GPU 3 $\cdot$ borrows E7}}
    \node[pi name,anchor=west] at (0,\yh) {\g};
  \foreach \yo in {0,-52}{
    \node[pi label,anchor=west] at (0,96+\yo) {dispatch warps};
    \node[pi label,anchor=west] at (0,84+\yo) {weight loads (TMA)};
    \node[pi label,anchor=west] at (0,72+\yo) {expert GEMMs};
    \draw[blk] (72,91.5+\yo) rectangle (146,100.5+\yo);
    \node at (109,96+\yo) {pull rows (NVLink)};
    \draw[blk] (350,91.5+\yo) rectangle (396,100.5+\yo);
    \node at (373,96+\yo) {return rows};
  }
  \draw[blkacc] (146,91.5) rectangle (246,100.5);
  \node at (196,96) {E7 weights to GPUs 3, 5};
  \draw[blk] (80,79.5) rectangle (330,88.5);
  \node at (163,84) {native expert weights};
  \draw[blk] (88,67.5) rectangle (340,76.5);
  \node at (165,72) {native experts + local E7 share};
  \draw[pi off] (146,39.5) rectangle (346,48.5);
  \node[text=pimuted] at (296,44) {idle until combine};
  \draw[blk] (80,27.5) rectangle (244,36.5);
  \node at (162,32) {native expert weights};
  \draw[blkacc] (248,27.5) rectangle (330,36.5);
  \node at (289,32) {E7 from foreign slot};
  \draw[blk] (88,15.5) rectangle (262,24.5);
  \node at (175,20) {native experts first};
  \draw[blkacc] (262,15.5) rectangle (340,24.5);
  \node at (301,20) {borrowed E7 slice};
  \draw[pi arrow,draw=piaccentink] (246,91.5) -- (246,37);
  \node[anchor=west,text=piaccentink] at (250,57) {ready flag (release store, acquire load)};
  \draw[pi arrow] (72,6) -- (396,6);
  \node[pi label,anchor=east] at (396,1) {time};
\end{tikzpicture}
\caption{\textbf{Fused load balancing in Mega MoE} (schematic, eight GPUs). (a)~Every GPU computes the same plan from the shared expert counts. GPU~0 hosts a hot expert, E7, and keeps its tokens up to the cap; the rest go to the least-loaded GPUs~3 and~5. (b)~In the forward pass, GPU~0's dispatch warps push the weights of E7 to the helpers once they have pulled their token rows. GPU~3 computes its own experts first and then its share of E7, whose weights have arrived by then.}
\label{fig:fused-llep}
\end{figure}

\paragraph{The straggler problem.} In expert parallelism, each GPU owns a fixed slice of the experts. The GPU whose experts receive the most tokens therefore sets the pace of the layer, and the other GPUs wait for it. In a DeepSeek-V4-Flash training run, the busiest GPU of a layer carries 1.3--1.6$\times$ the average load on typical steps and up to 1.9$\times$ on the most skewed layers. This imbalance grows with the expert-parallel size, and every data-parallel replica waits for its slowest group. We therefore move the least-loaded assignment of LLEP~\cite{nguyen2026llep} into Mega MoE~\cite{sieg2026megamoe}. When a GPU is overloaded, part of the tokens of its hottest experts go to the least-loaded GPUs, which receive a copy of the expert's weights (\Cref{fig:fused-llep}). Outputs and input gradients are bit-for-bit identical to those of Mega MoE.

\paragraph{Planning on the GPU.} Each GPU counts how many of its tokens go to each expert and writes the counts into the memory of every other GPU over NVLink, without a collective call or a round trip to the CPU. Every GPU then runs the same greedy assignment on this table. The assignment caps each GPU at 1.05$\times$ the average load and visits experts from hottest to coldest. The home GPU of an expert keeps its tokens up to the cap, and the overflow goes to the least-loaded GPUs in pieces of at least 1{,}024 routes; smaller remainders remain on the home GPU. When no GPU is overloaded, nothing moves, and the layer runs exactly like Mega MoE. The plan is applied by relabeling routes. Besides its own experts, every GPU has a few foreign slots for borrowed experts, which all MoE layers share to save memory. Planning takes tens of microseconds, and because tensor shapes stay static, it works with \texttt{torch.compile} and CUDA graphs.

\FloatBarrier

\paragraph{Streaming weights during compute.} A helper GPU needs the weights of a borrowed expert before it can compute it (\Cref{fig:fused-llep}b). In Mega MoE, every streaming multiprocessor runs dispatch warps next to the warps that run the expert GEMMs. Once the dispatch warps have pulled their token rows, they write the GPU's lent experts into the foreign slots of the helpers over NVLink and set a ready flag on each helper with a release store. The helper computes its own experts first and then reads the borrowed weights from the foreign slot through a second set of TMA descriptors, so native weights are never copied. By the time the helper reaches the borrowed expert, its weights have almost always arrived, which hides the transfer behind computation.

\paragraph{Exact backward pass.} Each helper computes the weight gradient of its share of a borrowed expert and writes it in FP32 to a gradient slot, and the home GPU writes its own share to a local FP32 buffer. A gather kernel then sums the partial gradients of each expert in FP32, always in the same order, so splitting an expert adds no rounding error.

\paragraph{Smaller buffers and multiple nodes.} Mega MoE sizes its receive buffers for the worst case, in which every GPU sends all of its tokens to the same GPU, so the buffers grow with both the batch and the number of GPUs. With balancing, no GPU significantly exceeds its balanced allocation, so the buffers only need room for a small multiple of the average load, a bound that the kernel checks on the device. Beyond one node, each GPU exchanges fixed-size chunks of tokens over InfiniBand with the GPUs of the same local index on the other nodes, and each chunk signals its arrival in the receiver's memory without host synchronization. Helpers always sit on the same node as the home GPU, so weight copies stay on NVLink.

\Needspace{18\baselineskip}
\paragraph{Results.} Under synthetic skew, the layer time of Mega MoE grows with the load of the busiest GPU, while the balanced kernel latency remains nearly invariant (\Cref{tab:fused-llep-skew}). From balanced routing to the most extreme case, the balanced layer slows down by about 40\% on both GPUs, against 7.4$\times$ and 6.1$\times$ for Mega MoE on H200 and B300.

\begin{table}[!ht]
\centering
\footnotesize
\caption{\textbf{MoE layer time under synthetic routing skew} (ms per layer, forward and backward). One DeepSeek-V4-Flash MoE layer (256 experts, top-6, hidden size 4{,}096, expert FFN size 2{,}048) with 8-way expert parallelism on one node and 16{,}384 tokens per GPU. In the hot-expert scenarios, a fixed share of every GPU's tokens goes to 16 experts colocated on a single GPU. Load is the busiest GPU's routed tokens divided by the average, without balancing.}
\label{tab:fused-llep-skew}
\setlength{\tabcolsep}{0pt}
\begin{tabular*}{\linewidth}{@{\extracolsep{\fill}}lrrrrrrr@{}}
\toprule
 & & \multicolumn{3}{c}{H200, BF16} & \multicolumn{3}{c}{B300, MXFP8} \\
\cmidrule(lr){3-5}\cmidrule(l){6-8}
Routing & Load & Mega MoE & Balanced & Speedup & Mega MoE & Balanced & Speedup \\
\midrule
Balanced & $1.0\times$ & 39 & 40 & $0.99\times$ & 21 & 22 & $0.99\times$ \\
Zipf ($s=1.2$) & $1.7\times$ & 64 & 47 & $1.36\times$ & 32 & 24 & $1.35\times$ \\
80\% of tokens to 16 hot experts & $6.5\times$ & 246 & 53 & $4.63\times$ & 113 & 30 & $3.81\times$ \\
95\% of tokens to 16 hot experts & $7.6\times$ & 291 & 55 & $5.26\times$ & 131 & 30 & $4.40\times$ \\
\bottomrule
\end{tabular*}
\end{table}

We also replay the exact per-expert loads recorded from a DeepSeek-V4-Flash SFT run, over 12 micro-steps of 43 layers each, on 8 H200 GPUs in BF16 with 32{,}768 tokens per GPU. The MoE layers then run 1.20$\times$ faster on average and up to 1.64$\times$ faster on the most skewed layers. On B300 GPUs in MXFP8 with 65{,}536 tokens per GPU, the average speedup is 1.22$\times$. Replayed at the expert skew measured in a production RL run, the MoE layers run 1.32$\times$ faster.

Spreading experts over more GPUs increases the skew, so balancing matters more across nodes. With real DeepSeek-V4-Flash routing on H200 GPUs in BF16 and 65{,}536 tokens per GPU, balancing speeds up the layer by 1.26$\times$ at 8-way expert parallelism on one node, 1.41$\times$ at 16-way on two nodes, and 1.48$\times$ at 32-way on four nodes connected by 400\,Gb/s InfiniBand, against the same kernels and transport without balancing. The InfiniBand transport sustains 47.5\,GB/s per GPU, 96\% of line rate.

Finally, the bounded receive buffers are 2.9--3.4$\times$ smaller (\Cref{tab:fused-llep-memory}), which frees memory for larger micro-batches and longer sequences.

\begin{table}[!ht]
\centering
\footnotesize
\caption{\textbf{Communication buffer memory per GPU} (GiB) for DeepSeek-V4-Flash experts with 8-way expert parallelism, on H200 (B300 is identical). At 65{,}536 tokens per GPU, Mega MoE would need about 170\,GiB, which does not fit; the balanced kernel processes the tokens in four chunks.}
\label{tab:fused-llep-memory}
\setlength{\tabcolsep}{6pt}
\begin{tabular}{@{}lrrrrr@{}}
\toprule
Tokens per GPU & 4{,}096 & 8{,}192 & 16{,}384 & 32{,}768 & 65{,}536 \\
\midrule
Mega MoE & 15.9 & 25.9 & 45.9 & 90.8 & --- \\
Balanced & 5.4 & 8.5 & 14.4 & 26.6 & 14.4 \\
Reduction & $2.9\times$ & $3.0\times$ & $3.2\times$ & $3.4\times$ & --- \\
\bottomrule
\end{tabular}
\end{table}

\section{Agent Harness Details}
\label{app:harness}

This appendix gives the interface and the default limits of \nanorlm\ (\Cref{subsubsec:harness}). We run it with the default configuration of \verifiers\ and allow one compaction attempt in training (\texttt{max\_compaction\_attempts = 1}).

\subsection{Architecture}
\begin{itemize}
    \item \emph{Engine (\texttt{RLMEngine}):} streams Chat Completions turns and writes the conversation to \texttt{messages.jsonl}, with sub-agents nested under \texttt{sub-<id>/}. If a disk write fails, the engine cuts the file back to the last complete record and keeps pending entries in memory, so partial lines never corrupt a session.
    \item \emph{Supervisor (\texttt{SessionTreeSupervisor}):} cells reach it through the pre-imported asynchronous \texttt{rlm.*} API over a Unix-domain socket, with access scoped to each cell.
    \item \emph{Split execution:} runs over stdio or an authenticated TCP connection in a private network. The log is synchronized before each cell.
\end{itemize}

\subsection{Tools and jobs}
\begin{itemize}
    \item \emph{Built-in tools:} \texttt{edit(path, old\_str, new\_str)} replaces a string that must occur exactly once. Shell commands run through \texttt{rlm.shell.run} or IPython shell escapes. \texttt{bash}, \texttt{fetch}, and \texttt{search} are optional.
    \item \emph{MCP tools:} the supervisor indexes up to 64\,MiB of metadata from stdio and streamable-HTTP servers. The model lists servers with \texttt{rlm.tools.servers()}, runs a TF-IDF-weighted keyword search with \texttt{rlm.tools.search}, and loads a tool as a typed asynchronous function with \texttt{rlm.tools.get}.
    \item \emph{Packages and skills:} packages under \texttt{\$RLM\_HOME/skills} provide Python functions and generated command-line tools. \texttt{SKILL.md} folders provide workflow instructions.
    \item \emph{Jobs and services:} \texttt{rlm.shell.run} returns a handle after 10\,s by default and keeps up to 16\,MiB of output on disk. A rollout can run 32 jobs at a time and $1{,}024$ in total. \texttt{rlm.services.start} starts a detached service.
    \item \emph{Tool results:} a result longer than 20\,KB enters the conversation as its first and last 10\,KB around a notice with its full size. The log keeps up to 512\,KiB from each end.
\end{itemize}

\subsection{Sub-agents and events}
\begin{itemize}
    \item \emph{Starting sub-agents:} \texttt{rlm.agent.spawn(task, name, persistent)} returns a handle immediately. A lost handle can be recovered with \texttt{rlm.agent.list} or \texttt{rlm.agent.get}. The pool of four slots (\texttt{max\_concurrent\_subagents = 4}) covers the root agent, sub-agents, and compaction calls. It does not preempt running calls and serves agents at the same depth in order of arrival.
    \item \emph{Results:} a one-shot sub-agent posts an \texttt{agent.completed} event with its status, turns, error, and the last 4\,KiB of its answer. The full answer is available through \texttt{child.result()}.
    \item \emph{Messages:} \texttt{child.send} queues an instruction until the next answer or \texttt{wait} of the child, and \texttt{child.steer} delivers it at the next model or tool boundary. Both arrive in \texttt{<agent\_input>} tags. If an accepted instruction cannot be delivered, the parent receives an \texttt{agent.delivery\_failed} event. A child reports with \texttt{rlm.agent.send\_to\_parent}. Parents also use \texttt{child.info()}, \texttt{child.history()}, and \texttt{child.cancel()}.
    \item \emph{Inbox:} holds up to $10{,}000$ events of at most 64\,KiB each. Notices arrive in \texttt{<runtime\_event>} tags, and the model reads events with \texttt{rlm.inbox.list()} and \texttt{rlm.inbox.read(id)}. Background jobs that finish post quiet events, which wake a sleeping agent but do not raise its unread count.
    \item \emph{Sleep:} \texttt{wait(timeout)} lasts up to 300\,s. Events that were already announced do not wake the agent again.
    \item \emph{Watches:} a rollout can have 64 active watches and $1{,}024$ in total. \texttt{rlm.watch.agent} reports ranges of new messages after each step, or progress after a set number of turns or tokens. \texttt{rlm.watch.job} reports byte ranges of new output. \texttt{rlm.watch.path} groups file changes over 200\,ms, up to 32\,KiB.
\end{itemize}

\subsection{Context compaction}
\label{app:harness-compaction}
\nanorlm\ reads the context window $W$ from the \texttt{/models} endpoint of the provider. It reserves $B_{\mathrm{sum}} = 24{,}576$ tokens for the summary, including its reasoning, and at most $\lfloor W/2 \rfloor$. Compaction starts once the prompt exceeds
\[
\max\bigl(W - B_{\mathrm{sum}} - 8{,}192,\ \lfloor W/2 \rfloor\bigr)
\]
tokens, or when the provider reports a context overflow. A reply truncated at $W$ remains in the conversation without its incomplete tool call. If the newest reply is too long for the remaining space, up to $4\mathrm{k}$ tokens from its beginning and $16\mathrm{k}$ tokens from its end are kept.

When the conversation leaves less than $B_{\mathrm{sum}}$ tokens of headroom for the handoff summary, \nanorlm\ trims older context progressively while protecting the system prompt, the initial task (or prior summary), and the newest exchange: (1) old tool outputs collapse to stubs, (2) old reasoning drops while tool calls stay as an action record, and (3) whole middle exchanges collapse to an omission marker.

The summary request passes the active tool schemas with \texttt{tool\_choice="none"}. A valid summary is plain text, ends normally, and contains no tool call. The new context window then consists of the system prompt and the summary, and the model can read earlier windows with \texttt{rlm.history()}. An invalid summary ends the rollout with the stop reason \texttt{format\_violation}. \verifiers\ then skips task scoring, assigns the fixed reward of $-1$, and keeps the failed summary trainable. If the provider rejects the request or the context cannot be recovered, the rollout stops with \texttt{compaction\_failed} instead.

\subsection{Tracing and fault handling}
\nanorlm\ communicates with \verifiers\ over the Agent Client Protocol (ACP). Each model call carries a request ID (\texttt{X-ACP-Model-Request-ID}) and an agent session ID (\texttt{X-ACP-Agent-Session-ID}). \nanorlm\ also returns typed links between requests for sub-agent starts, returns, cancellations, messages, compactions, and format violations, and \verifiers\ attaches them to the message graph of the rollout.

The token budget is $10{,}000{,}000$ new tokens per rollout. It counts completion tokens and uncached prompt tokens across all agents and compactions. A rollout that exhausts this token budget also receives a reward of $-1$. Model calls are retried five times, followed by further attempts with waits of 15--120\,s. A stable \texttt{Idempotency-Key} lets proxies recognize repeated requests. A crashed or hung kernel restarts up to three times without running the interrupted cell again. XML tags separate notices from the harness and messages from a parent agent from the task prompt.

\section{Data Factory Details}
\label{app:data-factory}

This appendix gives further details on the pipelines in \Cref{subsec:data-factory}.

\paragraph{Jobs and scheduling.} Each generation pipeline consists of jobs with stable identifiers and typed state. A stage can launch child jobs, wait for their results, or return a candidate for revision. At each transition, we checkpoint the job's state and dependencies. The scheduler supports separate concurrency limits for inference endpoints and sandbox workloads. A job that waits for a dependency or a timed retry occupies no execution slot.

\paragraph{Resuming calibration.} A single calibration stage can span many rollouts, so we also save the result of each solver attempt. In one of our terminal task pipelines, we identify each attempt by a hash of the task specification and files, the reasoning effort, and the attempt index. After an interruption, we recover completed attempts with matching inputs, including those that earned zero reward, and run only the remaining ones. Editing a test changes the hash and triggers a fresh measurement.

\paragraph{Task versions.} We store the task specification with each agent trace and save the task files as versioned artifacts outside the sandbox. The execution record includes the launch configuration and, when available, the code revision.

\paragraph{Building the SFT dataset.} Workers convert episode archives and exported conversations into a common schema, apply source-specific checks, and write intermediate shards. A second pass removes exact duplicates within each taskset across shard boundaries. A resumed build compares the input file list, conversion code, and configuration with the saved build record, then verifies the schema and checksum of each shard before reuse. The release manifest records the source and code revisions, filter counts, and output files.

\paragraph{Pass rates of archived episodes.} One solver attempt can yield several training sequences after context compaction, or none after filtering (\Cref{subsubsec:data-sft}). We therefore compute pass rates from the original attempts, grouped by taskset, task, harness, and reasoning effort. Each scored attempt counts once, including unsuccessful ones. Infrastructure errors and missing scores are excluded.

\paragraph{Rollout records.} To limit writes to shared storage, we sample training traces by hashing the prompt-group identifier, which keeps the recorded attempts of a group together. Evaluation episodes are always recorded. We write each retained episode once on arrival, including execution errors. For traces selected for training, the orchestrator adds the batch step and the assigned advantage.

\section{Prime Sandboxes}
\label{app:sandboxes}

This appendix gives further architectural and storage details on Prime Sandboxes (\Cref{subsec:sandboxes}).

\subsection{Architecture}
\label{app:sandbox-architecture}

\paragraph{Control plane.} An API service manages the life cycle of every sandbox using a per-sandbox durable action queue and long-polling from worker nodes rather than centralized reconciliation. Once a node is selected, every action for that sandbox (create, checkpoint, network update, delete) runs in strict order. Over the course of training, the control plane completed more than 200 million actions. A separate stateless gateway authenticates client HTTP and L4 traffic via JWT, looks up the sandbox's host in the routing catalog, and forwards connections directly to the worker node.

\paragraph{Worker nodes.} Sandboxes run on heterogeneous bare-metal machines from many data center providers. On each node, a stateless orchestrator heartbeats live hardware capacity and pressure, long-polls the control plane for work, and holds the final veto on each placement: when resources tighten, it returns a typed pressure error and placement retries elsewhere. Every action is idempotent and safely retried, so the orchestrator can restart at any time. Separate daemons handle privileged host operations (launching microVMs and kernel networking), userspace networking and egress firewalls, and the Rust content-addressed storage engine. A lightweight daemon inside each guest runs commands, transfers files, and freezes the filesystem for consistent checkpoints.

\paragraph{Placement.} To scale placement linearly with the fleet, the scheduler evaluates a bounded candidate set $\mathcal{C}$ built from rendezvous-hashed warm nodes (for cache locality) and best-of-$K$ live nodes rather than pricing every host. A sandbox starts fastest on a node that already holds its image, but a burst should not overload those nodes. Each candidate node $n$ reports its live free budget $b_{n,d}$ of CPU, memory, and disk (net of creates in flight) and quotes a cost $c_{n,d}$ that is lowest when a ready-to-restore snapshot of the image is cached locally. The scheduler selects
\begin{equation}
\label{eq:sandbox-placement}
n^\star = \arg\min_{n \in \mathcal{C}} \sum_d \ln\frac{b_{n,d}}{b_{n,d} - c_{n,d}}.
\end{equation}
Each term approaches $c_{n,d}/b_{n,d}$ under low utilization and diverges as available capacity approaches zero. Bursts therefore prioritize nodes with locally cached images and automatically overflow to other hosts prior to saturation, without requiring a fixed packing threshold.

\subsection{Images, snapshots, and forks}
\label{app:sandbox-state}

Images, boot snapshots, checkpoints, and forks share one content-addressed, copy-on-write storage format.

\paragraph{Images.} We convert each Docker image into an immutable disk image. The conversion is deterministic, so layers that several images share are stored and fetched only once. A sandbox can boot before its full image is on the node: the blocks it needs are fetched first, and the rest loads in the background. Writes go to a copy-on-write overlay, so sandboxes with the same image share one root filesystem.

\paragraph{Boot snapshots.} Each node caches tenant-neutral post-boot snapshots captured at a minimal VM size before tenant activation. On restore, memory faults in lazily via \texttt{userfaultfd} while vCPUs and RAM hotplug up to the requested size, decoupling restore latency from VM size. After restore, the guest reseeds its kernel randomness and applies tenant identity, credentials, and startup commands, so group rollouts share bitwise-identical filesystems with independent randomness.

\paragraph{Checkpoints and forks.} A checkpoint briefly pauses the VM, freezes its current disk layer, and stacks a fresh copy-on-write overlay while copying memory via Linux's native copy-on-write \texttt{fork}. The original VM resumes immediately on the new overlay while the frozen disk layer and forked memory copy upload asynchronously to object storage. Because checkpoints share the same content-addressed format as base images, a fork is instantiated by restoring a new sandbox from an existing checkpoint. Checkpoints can build on each other many times: the longest history of a single sandbox exceeds 700 snapshots.

\section{SFT Data Details}
\label{app:sft-data}

This appendix gives further details on the SFT data in \Cref{subsubsec:data-sft}.

\subsection{Composition}
\Cref{tab:sft-domain-shares} breaks down the SFT dataset by the domains of \Cref{tab:sft-taxonomy}. Shares are fractions of the $35.5\,\mathrm{B}$ trainable tokens. Software engineering and search together make up nearly three quarters of the dataset, because their agentic trajectories are long.

\begin{table}[htbp]
\centering
\footnotesize
\caption{\textbf{SFT dataset by domain.} Share of the $35.5\,\mathrm{B}$ trainable tokens in each domain and in the main categories within it. Each category groups several sources. Shares are rounded to one decimal.}
\label{tab:sft-domain-shares}
\setlength{\tabcolsep}{4pt}
\renewcommand{\arraystretch}{1.12}
\begin{tabular}{@{}>{\raggedright\arraybackslash}p{2.6cm}r>{\raggedright\arraybackslash}p{9.3cm}@{}}
\toprule
Domain & Share & Categories (share of all trainable tokens) \\
\midrule
Software engineering & $45.5\%$ & Repository and application engineering ($34.8\%$), terminal tasks ($5.5\%$), program synthesis and games ($3.3\%$), other code generation ($0.8\%$), security ($0.6\%$), GPU kernels ($0.5\%$) \\
Search & $27.8\%$ & Deep research reports ($20.3\%$), web search questions ($7.2\%$), multi-hop and long-document QA ($0.3\%$) \\
Math & $10.1\%$ & Competition and research math ($9.3\%$), Lean proofs ($0.8\%$) \\
Science & $4.9\%$ & Research agents and swarms ($3.9\%$), science questions ($1.0\%$) \\
Chat & $3.8\%$ & Multilingual and cultural ($1.0\%$), conversation and summarization ($0.9\%$), creative writing ($0.8\%$), tutoring ($0.7\%$), instruction following ($0.5\%$) \\
Professional & $3.4\%$ & Legal ($1.6\%$), data analysis ($1.0\%$), health ($0.4\%$), finance ($0.4\%$) \\
Enterprise & $2.1\%$ & Workplace workflows ($1.6\%$), tool and function calling ($0.4\%$) \\
Safety & $2.0\%$ & Harmful requests and over-refusal ($1.1\%$), reward-hacking analysis ($0.6\%$), prompt injection ($0.3\%$) \\
Computer and browser use & $0.2\%$ & DOM and accessibility-tree web and desktop navigation \\
Logic & $0.2\%$ & Puzzles, rule induction, and games \\
\bottomrule
\end{tabular}
\end{table}

\Needspace{27\baselineskip}
\subsection{Research swarms}
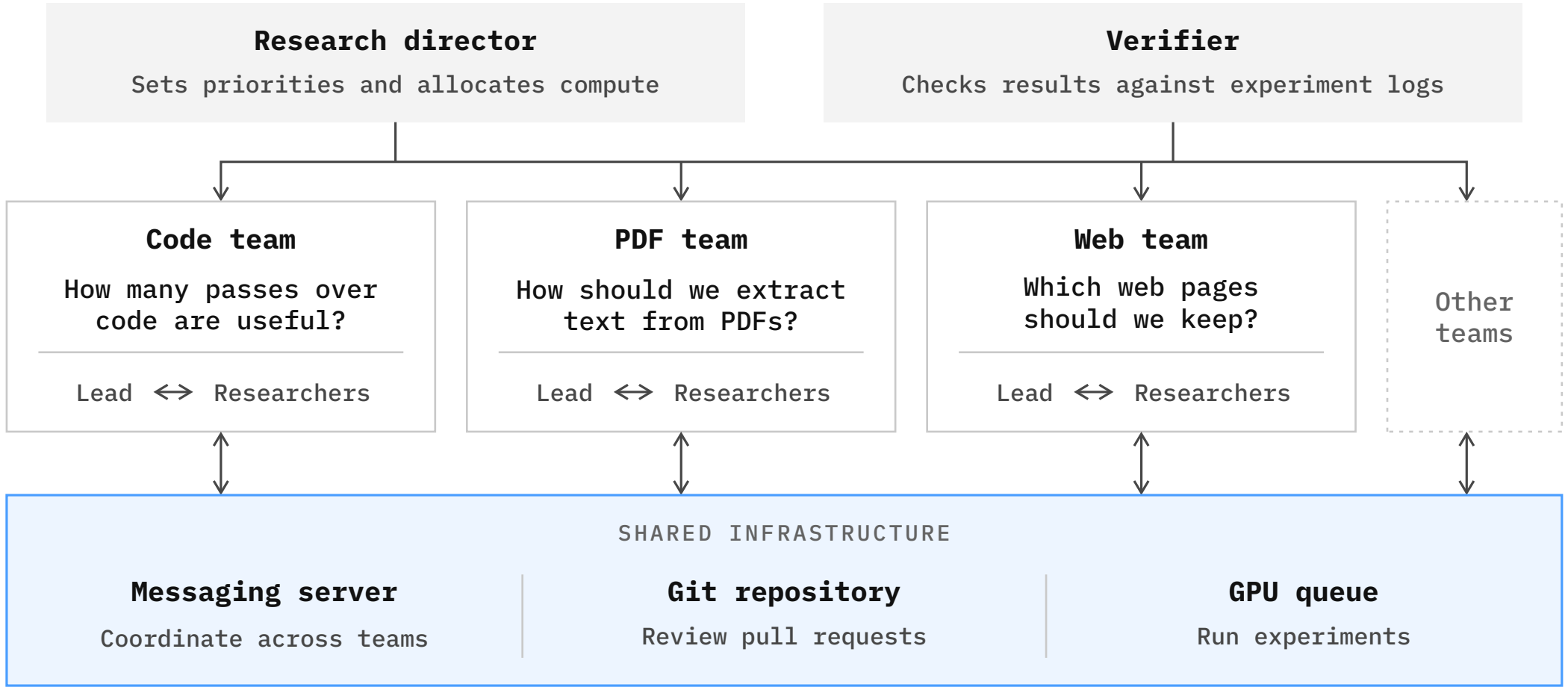
\begin{figure}[htbp]
\centering
\begin{tikzpicture}[pi]
  \foreach \x/\role/\task in
    {98/Research director/Sets priorities and allocates compute,
     294/Verifier/Checks results against experiment logs}{
    \fill[pi raised] (\x-88,142) rectangle (\x+88,172);
    \node[pi name] at (\x,162) {\role};
    \node[pi label] at (\x,151) {\task};
    \draw[pi arrow,-] (\x,142) -- (\x,132);
  }
  \draw[pi both] (54,122) -- (54,132) -- (368,132) -- (368,122);
  \foreach \x in {170,286} \draw[pi arrow] (\x,132) -- (\x,122);
  \foreach \x/\team/\topic in
      {54/Code team/{How many passes over\\code are useful?},
       170/PDF team/{How should we extract\\text from PDFs?},
       286/Web team/{Which web pages\\should we keep?}}{
    \begin{scope}[shift={(\x,0)}]
      \draw[pi box] (-54,64) rectangle (54,122);
      \node[pi name] at (0,112) {\team};
      \node[align=center] at (0,96) {\topic};
      \draw[pi box] (-46,84) -- (46,84);
      \node[pi label,anchor=east] at (-22,74) {Lead};
      \draw[pi both] (-17,74) -- (-7,74);
      \node[pi label,anchor=west] at (-2,74) {Researchers};
    \end{scope}
  }
  \draw[pi off] (348,64) rectangle (392,122);
  \node[align=center,text=pimuted] at (370,93) {Other\\teams};
  \foreach \x in {54,170,286,368} \draw[pi both] (\x,64) -- (\x,48);

  \draw[pi infra] (0,0) rectangle (392,48);
  \node[pi caps] at (196,38) {\picaps{Shared infrastructure}};
  \foreach \x in {130,262} \draw[pi box] (\x,7) -- (\x,28);
  \foreach \x/\service/\activity in
    {65/Messaging server/Coordinate across teams,196/Git repository/Review pull requests,
     327/GPU queue/Run experiments}{
    \node[pi name] at (\x,23) {\service};
    \node[pi label] at (\x,12) {\activity};
  }
\end{tikzpicture}
\caption{\textbf{Organization of a pre-training data swarm.} We show three of the teams working in parallel to design a training corpus. Agents communicated through a local channel-based messaging server supporting direct messages, channels, threaded replies, and message reactions. Teams reviewed changes in a shared Git repository and submitted experiments to the same GPU queue.}
\label{fig:swarm-communication}
\end{figure}

\Cref{fig:swarm-communication} shows how the agents were organized in one of our research swarms, which worked on the design of a pre-training corpus.

\subsection{RL Residency environments}
\label{app:sft-residency}
We thank the residents of the Prime Intellect RL Residency program~\cite{muller2026residency} whose environments contributed trajectories to the SFT dataset: Sean Pohorence, Nicolas Zumarraga, Yadnyesh Chakane, Arturo M\'arquez Flores, and Patrick Browne.

\section{FP8 Weights and Stochastic Rounding}
\label{app:sft-rounding}
\tikzset{
  sft label/.style={font=\piplotfont,text=piink,inner sep=1pt},
  sft off/.style={dash pattern=on 3pt off 1.6pt},
  sft rtn/.style={pi curve,color=piink},
  sft sr/.style={pi curve,color=piaccent,line width=1.5pt},
  sft bf16/.style={color=piseries!65,line width=.7pt},
}
\pgfplotsset{
  sft axis/.style={pi axis,xlabel={Training step},xmin=0},
  sft loss/.style={sft axis,width=101pt,height=91pt,
    yticklabel style={/pgf/number format/fixed,/pgf/number format/fixed zerofill,/pgf/number format/precision=1}},
  sft kept/.style={sft axis,width=151pt,height=89pt,ymin=0,ymax=1.06,
    ytick={0,0.25,0.5,0.75,1},ylabel={Update kept}},
}

DeepSeek-V4-Flash is released with most of its weights in FP8~\cite{deepseekai2026v4flashbase}. During SFT we keep FP32 master weights, upcast from this checkpoint, and cast them to MXFP8 in every forward pass, so the forward pass sees only the cast. Every released value is exactly representable in MXFP8, so each master starts on the grid, half a bin from the round-to-nearest (RTN) threshold it must cross before its cast changes. Until then RTN returns the starting value, so early in training the forward pass sees almost none of the update. Concurrent work finds the same loss of small updates in RL post-training~\cite{gao2026bf16,nazemi2026closing,wang2026draw,behric2026stochastic,minimax2026m4}. Stochastic rounding (SR) instead draws each weight's threshold uniformly over the bin, so a weight that has moved a fraction of a bin rounds up with that probability, and the cast is unbiased, $\mathbb{E}[Q(W)] = W$, even from the grid.

\subsection{Analytic argument}
\label{app:sft-rounding-analysis}

Here we give an analytic argument for when SR can help and when it cannot. For weight $i$, write $\Delta_i = W_i - W_{0,i}$ for its update since the start of SFT and $b_i$ for the width of its FP8 bin. We expand the excess loss due to casting to second order in its rounding error, and then in the update $\Delta$, which is small early in training, $|\Delta_i| \ll b_i$. Under the assumptions below, the off-grid and on-grid cases differ in the order in $\Delta$ at which the difference between SR's and RTN's excess losses starts:
\begin{itemize}
\item \textbf{Off grid:} the difference begins at $\mathcal{O}(\Delta^0)$, is governed by the bin width, and favors RTN.
    \item \textbf{On grid:} the difference begins at $\mathcal{O}(\Delta^1)$, where SR can achieve lower excess loss.
\end{itemize}

Let $\varepsilon = Q(W) - W$ be the rounding error of the cast, and $g$ and $H$ the gradient and Hessian of the loss at the fixed master weights $W$. For any cast, to second order,
\[
L(Q(W)) - L(W) \approx g^\top \varepsilon + \tfrac{1}{2}\, \varepsilon^\top H \varepsilon \ .
\]
In SR, $ \varepsilon $ is a random variable with independent draws, zero mean, and variance $\sigma_i^2 = p_i(1-p_i)\, b_i^2$ for a weight at fractional position $p_i$ in its bin. Therefore, for SR in expectation the only surviving term above comes from the diagonal of the Hessian $H$. In contrast, for RTN $ \varepsilon $ is deterministic and every term above is generically non-trivial. We write $r = Q_{\mathrm{RTN}}(W) - W$ below for RTN's rounding error.

The difference in expected loss between the two casts is the primary quantity of interest:
\[
\begin{aligned}
\delta L &\equiv \mathbb{E}[L(Q_{\mathrm{SR}}(W))] - L(Q_{\mathrm{RTN}}(W)) \\
  &\approx \underbrace{\tfrac{1}{2} \sum_i H_{ii}\, \sigma_i^2}_{\text{SR's excess loss}} - \underbrace{\left[L(Q_{\mathrm{RTN}}(W)) - L(W)\right]}_{\text{RTN's excess loss}} .
\end{aligned}
\]
Gao and Gao~\cite{gao2026bf16} and Behric~\cite{behric2026stochastic} use the same second-order expansion in their analyses of RL post-training.

In both cases we assume the diagonal curvature terms are typically non-negative, as they are at or near a minimum, where every $H_{ii} \ge 0$. Each case adds its own assumptions, stated with it. 

\paragraph{Off grid.} If the positions $p_i$ are uniform and independent of each other and of $g$ and $H$, each $r_i$ has zero mean and is uncorrelated with the other errors, so in RTN's excess loss, $g^\top r + \tfrac{1}{2} r^\top H r$, the gradient and off-diagonal terms vanish in expectation over positions, leaving the diagonal term. Averaging over positions, SR's excess is $\sum_i H_{ii}\, b_i^2/12$ and RTN's is $\sum_i H_{ii}\, b_i^2/24$, so $\delta L \approx \sum_i H_{ii}\, b_i^2 / 24 \ge 0$, independent of the update. Under these assumptions, SR adds twice as much loss as RTN, close to the ratio measured below (\Cref{fig:sft-loss}c).

\paragraph{On grid.} Early in training, before any weight has moved half a bin, RTN casts every weight back to its start, $Q_{\mathrm{RTN}}(W) = W_0$.  Its error is then the training update reversed, $r = -\Delta$, and its excess loss is the whole loss reduction from training as measured at the master weights, $L(W_0) - L(W)$. This systematic bias opens a window in which SR can outperform RTN.

For $|\Delta_i| \ll b_i$, both casts' excess losses are first order in $\Delta$. SR casts weight $i$ a whole bin from its start with probability $|\Delta_i|/b_i$, so its variance is $\sigma_i^2 = |\Delta_i|(b_i - |\Delta_i|) \approx b_i |\Delta_i|$. To first order, RTN's excess is $g^\top r = -g^\top \Delta$. Training moves weights downhill and RTN moves them back, so we assume RTN's error typically points along the gradient, $g_i r_i \approx |g_i|\,|\Delta_i| \ge 0$. Then
    \[
    \delta L \approx \tfrac{1}{2} \sum_i H_{ii}\, b_i |\Delta_i| + g^\top \Delta \approx \sum_i |\Delta_i| \left( \tfrac{1}{2} H_{ii}\, b_i - |g_i| \right) \ . 
    \]
  SR can therefore achieve lower excess loss when the bracketed terms are negative, which for weight $ i $ occurs when the minimum of the loss along that weight is more than half a bin away. Such an advantage can last while a sizable fraction of weights are still returned to their start under RTN, and fades as more of them cross half a bin.

\subsection{Experimental evidence}
\label{app:sft-rounding-evidence}

We test this in two ways: an ablation of RTN against SR on DeepSeek-V4-Flash itself, and a counterfactual on Qwen3-30B-A3B~\cite{qwen3technicalreport}. Qwen is released in BF16, so we can train it from both an off-grid start (the released weights) and an on-grid start (the same weights quantized onto the FP8 grid), and compare both against plain BF16 training.

\begin{figure}[htbp]
  \centering
  \begin{tikzpicture}[sft window/.style={mark=*,mark size=1pt}]
  \begin{axis}[sft loss,name=lossds,title={(a) DS-V4-Flash, on grid},
    xmax=500,xtick={0,250,500},ymin=.6,ymax=.96,ytick={.6,.7,.8,.9},ylabel={Training loss}]
    \addplot[sft sr,sft window] table[x=mid,y=sr,col sep=comma] {figures/sft/data/loss_dsv4.csv};
    \addplot[sft rtn,sft window] table[x=mid,y=rtn,col sep=comma] {figures/sft/data/loss_dsv4.csv};
    \node[sft label,above=3pt] at (axis cs:375,.698) {FP8 RTN};
    \node[sft label,below=4pt,text=piaccentink] at (axis cs:138,.681) {FP8 SR};
  \end{axis}
  \pgfplotsset{qwen loss/.style={sft loss,xmax=1000,xtick={0,500,1000},
    ymin=.78,ymax=1.33,ytick={.8,.9,1,1.1,1.2,1.3},anchor=south west,xshift=29pt}}
  \begin{axis}[qwen loss,name=lossqon,at={(lossds.south east)},title={(b) Qwen proxy, on grid}]
    \addplot[sft sr,sft window] table[x=mid,y=on_sr,col sep=comma] {figures/sft/data/loss_abs_1m.csv};
    \addplot[sft rtn,sft window] table[x=mid,y=on_rtn,col sep=comma] {figures/sft/data/loss_abs_1m.csv};
    \addplot[sft bf16] table[x=mid,y=on_bf16,col sep=comma] {figures/sft/data/loss_abs_1m.csv};
    \node[sft label,above=3pt] at (axis cs:740,.93) {FP8 RTN};
    \node[sft label,below=3pt] at (axis cs:380,.87) {\textcolor{piaccentink}{FP8 SR} and BF16};
  \end{axis}
  \begin{axis}[qwen loss,name=lossqoff,at={(lossqon.south east)},title={(c) Qwen proxy, off grid}]
    \addplot[sft sr,sft window] table[x=mid,y=off_sr,col sep=comma] {figures/sft/data/loss_abs_1m.csv};
    \addplot[sft rtn,line width=.8pt] table[x=mid,y=off_rtn,col sep=comma] {figures/sft/data/loss_abs_1m.csv};
    \addplot[sft bf16] table[x=mid,y=off_bf16,col sep=comma] {figures/sft/data/loss_abs_1m.csv};
    \node[sft label,below=3pt] at (axis cs:470,.87) {RTN, \textcolor{piaccentink}{SR} and BF16};
  \end{axis}
  \begin{axis}[pi axis,at={(lossqoff.north east)},xshift=-8pt,yshift=-14pt,anchor=north east,
    width=55pt,height=29pt,xmin=0,xmax=1000,xtick={0,1000},ymin=0,ymax=3,ytick={0,2,3},
    tick label style={pi label},major tick length=1.5pt,clip=false]
    \addplot[pi rule,dashed] coordinates {(0,2) (1000,2)};
    \addplot[piseries,line width=.8pt] table[x=mid,y expr=\thisrow{off_sr}/\thisrow{off_rtn},col sep=comma] {figures/sft/data/loss_rel_1m.csv};
    \node[pi label,above=2pt,inner sep=0pt] at (axis cs:500,3) {Excess: SR / RTN};
    \node[pi label,anchor=north east,inner sep=1pt] at (axis cs:1000,1.75) {Predicted: 2};
  \end{axis}
\end{tikzpicture}
  \caption{Training loss, averaged over 50-step windows, for DeepSeek-V4-Flash (a) and for the Qwen proxy from an on-grid start (b) and an off-grid start (c). From the on-grid start, RTN's loss peaks about 10\% above SR's (a) and BF16's (b) in steps 101 to 150, and is still about 4\% above at the end. The inset in (c) shows the ratio of SR's excess loss above BF16 to RTN's excess in each window, against the predicted 2.}
  \label{fig:sft-loss}
\end{figure}
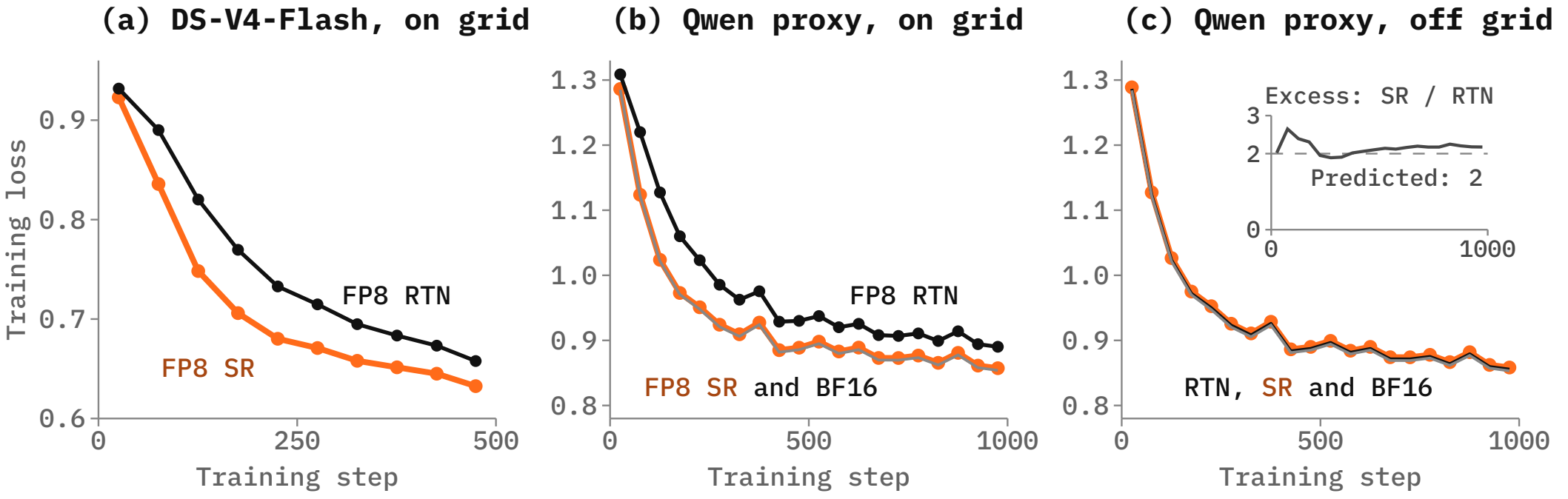

\Needspace{25\baselineskip}
\paragraph{Training loss.}
Both experiments train with Muon at learning rate $10^{-5}$ through an FP8 forward cast with power-of-two scales on 128$\times$128 blocks (\INTELLECT\ SFT casts to MXFP8 instead), at 8.4M tokens per step for DeepSeek-V4-Flash and 1M for the Qwen proxy, with one run per configuration. \Cref{fig:sft-loss} shows the training loss. From the on-grid start, RTN's loss stays persistently above SR's on DeepSeek-V4-Flash, and above BF16's on the Qwen proxy, while SR tracks BF16. From the off-grid start, all three runs nearly coincide, and SR's excess over BF16 tracks twice RTN's, as predicted.

\FloatBarrier
\paragraph{Rounding bias.}
The loss curves show the cost of the bias. Each forward pass casts the FP32 masters to BF16 and then to FP8. To further probe the nature of training dynamics through these casts, we track three statistics, one for the BF16 copy and two for the FP8 cast. Writing $\Delta_{\mathrm{BF16}} = \mathrm{bf16}(W) - W_0$ for a weight's update and $\Delta_{\mathrm{FP8}} = Q(W) - Q(W_0)$ for the change in its cast, we define: 
\begin{itemize}
    \item \textbf{Moved weights:} $P(\Delta_{\mathrm{BF16}} \neq 0)$, the fraction of weights whose BF16 value has changed, where here and below $P$ is over the weights of a group. It sets the pool of moves that the FP8 cast can pass on.
    \item \textbf{Surviving moves:} $P(\Delta_{\mathrm{FP8}} \neq 0 \mid \Delta_{\mathrm{BF16}} \neq 0)$: of the moves that pass the BF16 cast, the fraction that also pass the FP8 cast.
    \item \textbf{Update kept:} how faithfully the FP8 cast, which is all the forward pass sees, follows the training update in the BF16 copy. We measure it as follows:
    \[
    \text{update kept} \equiv \frac{\sum_i \Delta_{\mathrm{FP8},i}\, \Delta_{\mathrm{BF16},i}}{\sum_i \Delta_{\mathrm{BF16},i}^2},
    \]
    where $i$ runs over the weights of a group. Like surviving moves, it depends only on the weights that moved, since the others add zero to both sums. Unlike surviving moves, which only counts moves, it also weighs how far each cast jumps. SR passes few moves, but each jumps a whole bin, so it still keeps all of the update. It is 1 when the cast follows the update on average, as under SR or from an off-grid start (and in the $ \Delta_{\mathrm{FP8},i}=\Delta_{\mathrm{BF16},i}$ limit), and 0 when the cast does not move, as under RTN from the grid before weights cross half a bin.
\end{itemize}

\begin{figure}[htbp]
  \centering
  \begin{tikzpicture}[
  off grid/.style={sft rtn,sft off,mark=*,mark size=1.4pt,mark options={solid,fill=white,line width=.7pt}},
]
  \begin{axis}[sft kept,name=ablation,title={(a) DeepSeek-V4-Flash: FP8 RTN},
    xmax=800,xtick={0,200,400,600,800}]
    \addplot[off grid] table[x=step,y=wgate,col sep=comma] {figures/sft/data/kept_dsv4_rtn_ablation.csv};
    \addplot[off grid] table[x=step,y=wkv,col sep=comma] {figures/sft/data/kept_dsv4_rtn_ablation.csv};
    \addplot[sft rtn,mark=*,mark size=1.6pt,nodes near coords,point meta=explicit symbolic,
      visualization depends on={value \thisrow{served_anchor} \as \sftanchor},
      every node near coord/.append style={sft label,anchor=\sftanchor,outer sep=1.5pt}]
      table[x=step,y=served,meta=served_label,col sep=comma] {figures/sft/data/kept_dsv4_rtn_ablation.csv};
    \node[sft label,below=4pt] at (axis cs:500,1) {BF16 weights (off grid)};
    \node[sft label,above=4pt] at (axis cs:350,.43) {FP8 weights (on grid)};
  \end{axis}
  \begin{axis}[sft kept,name=qwen,title={(b) Qwen proxy: all weights},
    at={(ablation.south east)},anchor=south west,xshift=47pt,xmax=1000,xtick={0,250,500,750,1000}]
    \addplot[sft sr,line width=2pt] table[x=step,y=on_sr,col sep=comma] {figures/sft/data/kept_qwen_1m.csv};
    \addplot[sft rtn,sft off] table[x=step,y=off_rtn,col sep=comma] {figures/sft/data/kept_qwen_1m.csv};
    \addplot[sft rtn] table[x=step,y=on_rtn,col sep=comma] {figures/sft/data/kept_qwen_1m.csv};
    \addplot[draw=none,mark=none,skip coords between index={1}{2},nodes near coords,point meta=explicit symbolic,
      every node near coord/.append style={sft label,anchor=west,outer sep=4pt}]
      table[x=step,y=on_rtn,meta=label,col sep=comma] {figures/sft/data/kept_qwen_1m_ends.csv};
    \addplot[draw=none,mark=none,skip coords between index={0}{1},nodes near coords,point meta=explicit symbolic,
      every node near coord/.append style={sft label,anchor=south east,outer sep=2pt}]
      table[x=step,y=on_rtn,meta=label,col sep=comma] {figures/sft/data/kept_qwen_1m_ends.csv};
    \node[sft label,below=4pt] at (axis cs:500,1) {Off-grid RTN and \textcolor{piaccentink}{on-grid SR}};
    \node[sft label,above=4pt] at (axis cs:520,.44) {On-grid RTN};
  \end{axis}
  \begin{axis}[sft kept,title={(c) INTELLECT-4: simulated RTN},
    at={(ablation.south west)},anchor=north west,yshift=-50pt,xmax=3700,xtick={0,1000,2000,3000,3700}]
    \addplot[sft rtn] table[x=step,y=on_rtn,col sep=comma] {figures/sft/data/kept_int4_sft.csv};
    \addplot[draw=none,mark=none,skip coords between index={1}{2},nodes near coords,point meta=explicit symbolic,
      every node near coord/.append style={sft label,anchor=north west,outer sep=4pt}]
      table[x=step,y=on_rtn,meta=label,col sep=comma] {figures/sft/data/kept_int4_sft_ends.csv};
    \addplot[draw=none,mark=none,skip coords between index={0}{1},nodes near coords,point meta=explicit symbolic,
      every node near coord/.append style={sft label,anchor=north east,outer sep=2pt}]
      table[x=step,y=on_rtn,meta=label,col sep=comma] {figures/sft/data/kept_int4_sft_ends.csv};
  \end{axis}
  \begin{axis}[sft kept,title={(d) Qwen proxy: surviving moves},ylabel={Probability},
    at={(qwen.south west)},anchor=north west,yshift=-50pt,xmax=1000,xtick={0,250,500,750,1000}]
    \addplot[sft bf16,line width=.9pt] table[x=step,y=bf16_changed_on_rtn,col sep=comma] {figures/sft/data/changed_qwen_1m.csv};
    \addplot[sft sr,line width=2pt] table[x=step,y=on_sr,col sep=comma] {figures/sft/data/changed_qwen_1m.csv};
    \addplot[sft rtn,sft off] table[x=step,y=off_rtn,col sep=comma] {figures/sft/data/changed_qwen_1m.csv};
    \addplot[sft rtn] table[x=step,y=on_rtn,col sep=comma] {figures/sft/data/changed_qwen_1m.csv};
    \node[sft label,above=2pt] at (axis cs:560,.87) {Moved weights (all runs)};
    \node[sft label,above=4pt] at (axis cs:470,.32) {Off-grid RTN and \textcolor{piaccentink}{on-grid SR}};
    \node[sft label,below=3pt] at (axis cs:550,.20) {On-grid RTN};
    \node[sft label,anchor=south east,yshift=2pt] at (axis cs:1000,.31) {0.31};
    \node[sft label,anchor=north east,yshift=-2pt] at (axis cs:1000,.215) {0.22};
  \end{axis}
\end{tikzpicture}
  \caption{Update kept and surviving moves. (a) One DeepSeek-V4-Flash run trained with RTN, comparing two groups of its weights that differ only in where they start: the weights released in FP8 start on the grid, and the attention compressor, released in BF16, starts off it. (b) The Qwen proxy, comparing three runs over all weights cast to FP8: RTN from an on-grid start (solid black), RTN from an off-grid start (dashed black), and SR from an on-grid start (orange), each measured on its own training cast. SR from an off-grid start, not drawn, also keeps all of the update. (c) The \INTELLECT\ SFT run trains with SR. As a counterfactual, we cast the weights released in FP8 at each of its checkpoints with RTN instead, and show how much of the update that cast would have kept, measured on sampled rows of every layer. By step 3{,}600, where RL starts, the weights have moved far enough from the grid that RTN keeps almost all of it. (d) The same three Qwen runs as (b): the fraction of weights that moved (gray, nearly the same for all three runs) and the fraction of those moves that survive the FP8 cast (black and orange). All three runs move about the same fraction of weights, so the differences come from the cast. SR passes only about twice as many moves as RTN from the grid, 16\% against 7\% at step 50, yet keeps all of the update in (b), because each move it passes jumps a whole bin.}
  \label{fig:sft-kept}
\end{figure}
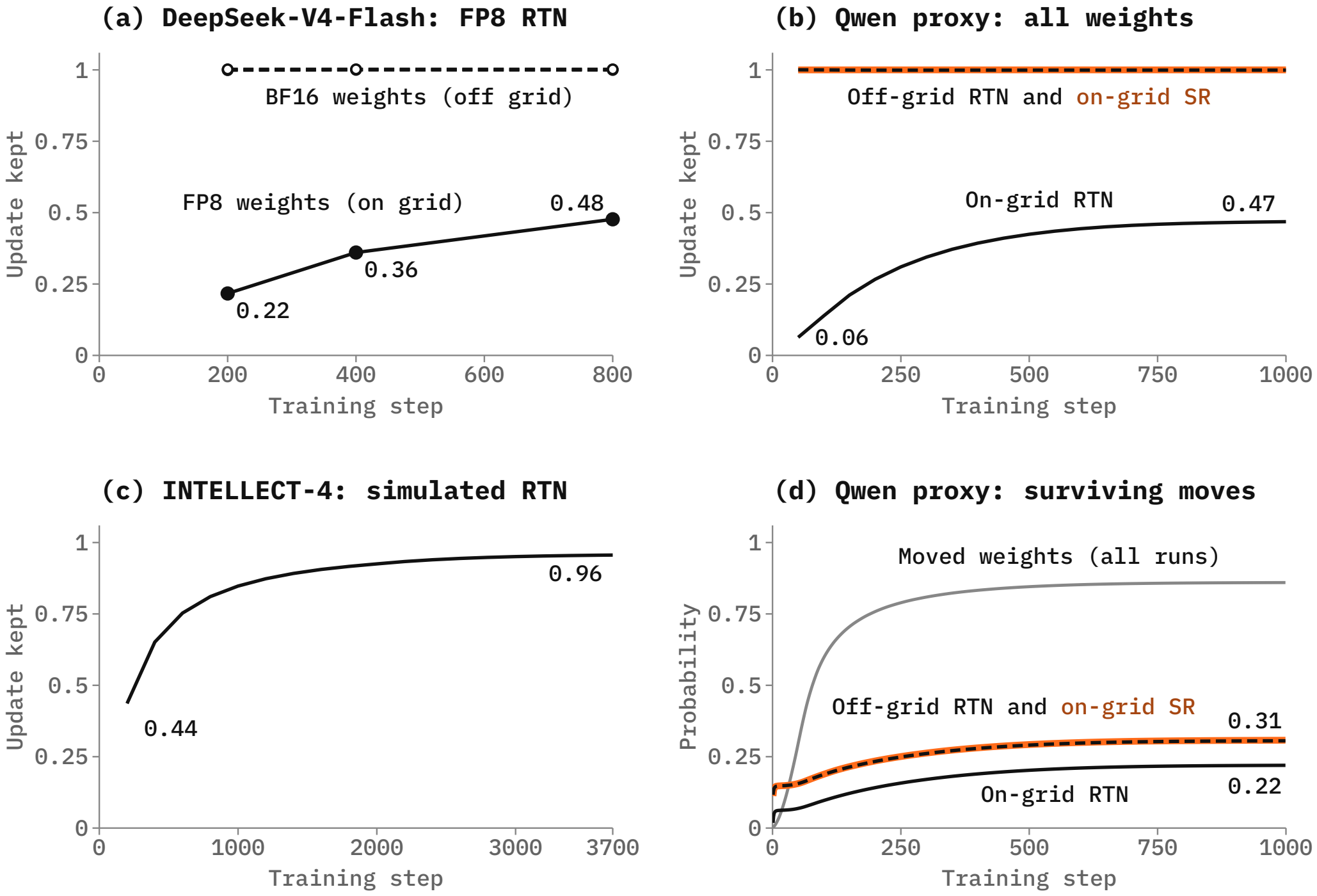

\Needspace{42\baselineskip}
Under RTN, weights that start on the grid keep much less of their update than weights that start off it, both in DeepSeek-V4-Flash (\Cref{fig:sft-kept}a) and in the Qwen proxy, where SR keeps all of it (\Cref{fig:sft-kept}b). The effect fades with training: by step 3{,}600 of \INTELLECT\ SFT, where RL starts, an RTN cast would keep almost all of the update (\Cref{fig:sft-kept}c), so we expect little bias from RTN in RL.

\Needspace{37\baselineskip}
\section{Synthetic Scientific Tasks}
\label{app:sci-tasks}

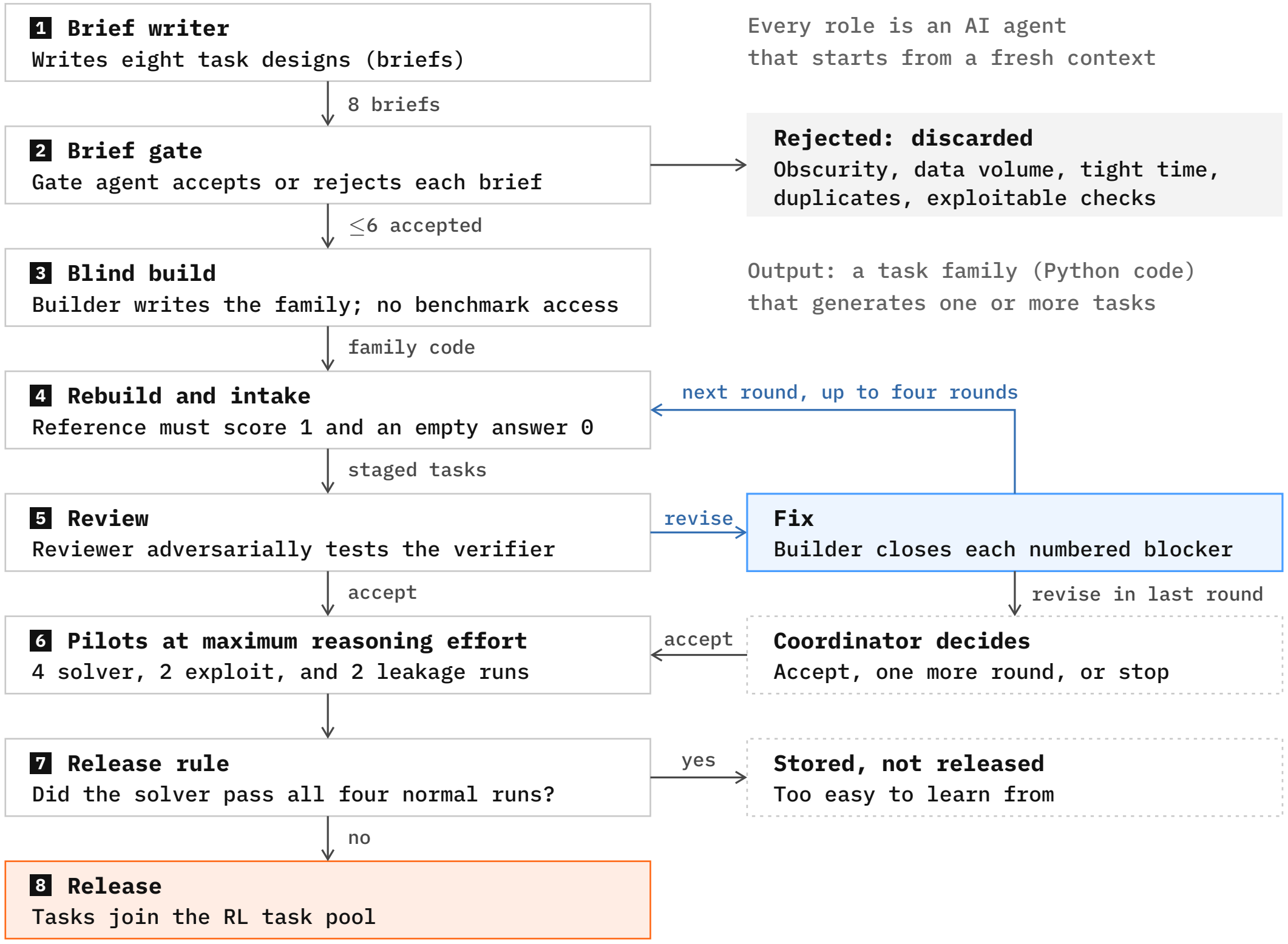
\begin{figure}[!ht]
\centering
\begin{tikzpicture}[pi,
    title/.style={pi name},lab/.style={pi label},note/.style={text=pimuted},
    box/.style={pi box},boxok/.style={pi box,draw=piaccent,fill=piaccent!12},
    link/.style={pi arrow},linkacc/.style={pi arrow,draw=piinfra!70!black}]
  \foreach \sck/\scsty/\sctitle/\scsub in {
      1/box/{Brief writer}/{Writes eight task designs (briefs)},
      2/box/{Brief gate}/{Gate agent accepts or rejects each brief},
      3/box/{Blind build}/{Builder writes the family; no benchmark access},
      4/box/{Rebuild and intake}/{Reference must score 1 and an empty answer 0},
      5/box/{Review}/{Reviewer adversarially tests the verifier},
      6/box/{Pilots at maximum reasoning effort}/{4 solver, 2 exploit, and 2 leakage runs},
      7/box/{Release rule}/{Did the solver pass all four normal runs?},
      8/boxok/{Release}/{Tasks join the RL task pool}}{
    \pgfmathsetmacro{\sctop}{290-38*(\sck-1)}
    \draw[\scsty] (0,\sctop-24) rectangle (200,\sctop);
    \node[pi step] at (11,\sctop-7.5) {\sck};
    \node[title,anchor=base west] at (19,\sctop-10) {\sctitle};
    \node[anchor=base west] at (8,\sctop-19.5) {\scsub};
  }
  \foreach \sck/\sclab in {1/8 briefs, 2/{$\le$6 accepted}, 3/family code, 4/staged tasks,
      5/{accept}, 6/{}, 7/no}{
    \pgfmathsetmacro{\scbot}{290-38*(\sck-1)-24}
    \draw[link] (100,\scbot) -- (100,\scbot-14);
    \node[lab,anchor=west] at (106,\scbot-7) {\sclab};
  }
  \node[note,anchor=base west] at (230,281) {Every role is an AI agent};
  \node[note,anchor=base west] at (230,271) {that starts from a fresh context};
  \draw[link] (200,240) -- (230,240);
  \draw[pi raised] (230,224) rectangle (396,256);
  \node[title,anchor=base west] at (238,246) {Rejected: discarded};
  \node[anchor=base west] at (238,236.5) {Obscurity, data volume, tight time,};
  \node[anchor=base west] at (238,227.5) {duplicates, exploitable checks};
  \node[note,anchor=base west] at (230,205) {Output: a task family (Python code)};
  \node[note,anchor=base west] at (230,195) {that generates one or more tasks};
  \draw[linkacc] (200,126) -- (230,126);
  \node[lab,text=piinfra!65!black] at (215,130.5) {revise};
  \draw[pi infra] (230,114) rectangle (396,138);
  \node[title,anchor=base west] at (238,128) {Fix};
  \node[anchor=base west] at (238,118.5) {Builder closes each numbered blocker};
  \draw[linkacc] (313,138) -- (313,164) -- (200,164);
  \node[lab,text=piinfra!65!black,anchor=base] at (262,167.5) {next round, up to four rounds};
  \draw[link] (313,114) -- (313,100);
  \node[lab,anchor=west] at (318,107) {revise in last round};
  \draw[pi off] (230,76) rectangle (396,100);
  \node[title,anchor=base west] at (238,90) {Coordinator decides};
  \node[anchor=base west] at (238,80.5) {Accept, one more round, or stop};
  \draw[link] (230,88) -- (200,88);
  \node[lab] at (215,92.5) {accept};
  \draw[link] (200,50) -- (230,50);
  \node[lab] at (215,54.5) {yes};
  \draw[pi off] (230,38) rectangle (396,62);
  \node[title,anchor=base west] at (238,52) {Stored, not released};
  \node[anchor=base west] at (238,42.5) {Too easy to learn from};
\end{tikzpicture}
\caption{\textbf{Synthetic scientific task pipeline.} Every role is an AI agent that starts from a fresh context. In the blue loop, the builder fixes the issues that the reviewer finds, for up to four rounds. Tasks that the pilot solver passes in all four normal runs are not released.}
\label{fig:sci-pipeline}
\end{figure}

This appendix describes the pipeline that generates the synthetic scientific tasks in \Cref{subsubsec:data-science}. \Cref{fig:sci-pipeline} shows its stages.

\paragraph{Tasks and families.} Each task is a directory with an instruction, input data, and a pinned domain toolchain, in which an agent works in a sandbox for two to eight hours. A \emph{task family} is the Python code that generates one or more tasks, together with their grader and reference solutions. Every role in the pipeline is an AI agent that starts from a fresh context, so no agent reviews its own work.

\paragraph{Task design.} A batch starts with eight briefs, which are one-page task designs written before any code. Each brief names the real workflow, the source of the data and the true answers, how the result is checked, and two to four domain-specific failure modes where models commonly err but careful experts do not. For example, one brief asks the agent to register SnowMicroPen force profiles from Arctic snowpits to height above sea ice. Its failure mode is that the probe starts recording in air, so its zero point is not the snow surface.

\paragraph{Brief gate.} An admission gate agent accepts or rejects each brief, filtering out designs that rely on obscurity, data volume, or tight time limits, duplicates of existing tasks, and designs passable by degenerate outputs. At most six briefs per batch go on to the builder.

\paragraph{Blind build.} The builder agent has up to nine hours to write the family: the data generator, the instruction, the grader, a reference solution, an independent second solution, and controls that must fail, such as the textbook method. Its sandbox has no access to benchmark tasks, so it cannot copy one.

\paragraph{Rebuild and intake.} We regenerate the tasks from the current family code and run them in hosted sandboxes, as training does. The reference solution must score 1 and an empty answer 0. A scan for benchmark text and a similarity check against benchmark instructions flag near-copies.

\paragraph{Review and fixes.} An independent reviewer agent adversarially tests the verifier with degenerate submissions, such as maximum-width uncertainty intervals or constant predictions, returning an accept, revise (with numbered fixes), or reject verdict. On a revise verdict, the builder resolves each issue and the family goes through intake and review again, for up to four rounds, after which a coordinator agent decides.

\paragraph{Pilots and release.} A frontier model at maximum reasoning effort runs each accepted task four times, alongside two adversarial exploit-attempt runs and two short specification-leakage checks. We do not release tasks that it solves in all four normal runs. On the snowpit task, all four runs failed, and three of them placed the snow surface at the zero point of the probe.

\paragraph{Grading.} The verifier runs in a separate container with no network, and only the files that a task declares as outputs are copied into it. It runs four to twelve named checks that recompute results from withheld inputs, and the reward is 1 only if every check passes.

\paragraph{Audit after release.} An audit agent also runs degenerate submissions against the grader of every released family, and an independent reviewer rates each finding. Families where a method-free output earns full reward leave the task pool and return only after a fix passes review and pilots again.

\section{Exact Score Centering Derivation}
\label{app:stability}

This appendix gives the expectation derivation behind the IcePop exact score-centering surrogate loss in \Cref{subsubsec:loss}.

At token position $t$ with prefix $c_t$, vLLM samples from a truncated support $S_t$ (top-$p = 0.99$, capped at top-$k = 512$) and records exact sampler probabilities $q(v \mid c_t)$ for every $v \in S_t$. The trainer renormalizes its logits $z_\theta$ over that same support:
\[
p_\theta(v \mid c_t) = \frac{\exp\!\big(z_\theta(v \mid c_t)\big)}{\sum_{u \in S_t} \exp\!\big(z_\theta(u \mid c_t)\big)}, \qquad v \in S_t.
\]
Let $\rho_t(v) = p_\theta(v \mid c_t) / q(v \mid c_t)$ and define the IcePop masked importance weight with acceptance band $[\alpha, \beta] = [0.2, 5.0]$ as $w_t(v) = \rho_t(v)\,\mathbf{1}[\alpha \le \rho_t(v) \le \beta]$. Under masked importance sampling, the expected score under $q$ no longer vanishes whenever tokens in $S_t$ fall outside $[\alpha, \beta]$:
\begin{align*}
\mathbb{E}_{v \sim q}\!\left[w_t(v)\,\nabla_\theta \log p_\theta(v \mid c_t)\right]
&= \sum_{v \in S_t} q(v \mid c_t)\,w_t(v)\,\nabla_\theta \log p_\theta(v \mid c_t) \\
&= \sum_{v \in S_t} p_\theta(v \mid c_t)\,\mathbf{1}\!\left[\alpha \le \rho_t(v) \le \beta\right] \nabla_\theta \log p_\theta(v \mid c_t).
\end{align*}
Notice that $q(v \mid c_t)$ cancels algebraically inside the expectation, avoiding unstable inverse ratios. Because the sampler places zero probability mass outside $S_t$, subtracting this exact prefix-level expectation (with stop-gradient weights) yields the per-token surrogate loss $\ell_t(\theta)$ in \Cref{subsubsec:loss}, whose score has zero mean under $q$, without approximating an unobserved tail. The correction still applies at position $t$ even when the sampled token $y_t$ is rejected by the IcePop band.

\section{Extended Evaluation Details}
\label{app:evals}

This appendix lists the evaluation scope and protocol for the three frontier suites in \Cref{tab:benchmarks}, the Harness Tax ablation in \Cref{fig:harness-pareto}, and the architectural inference-cost parameters and panel coverage used in \Cref{fig:benchmarks-pareto}. All frontier comparisons use the same five open-weight baselines as \Cref{tab:benchmarks} and report mean native-unit scores.

\subsection{Evaluation Protocol and Sandbox Isolation}
\label{app:evals-protocol}

Every frontier suite runs inside a network-isolated Prime Sandbox under a deny-all egress policy (\Cref{subsec:sandboxes}). Automated trace audits verify zero network egress, intact verifier boundaries, and bounded execution errors. All six models are scored with uniform native metrics:
\begin{itemize}[leftmargin=1.5em,itemsep=2pt,topsep=4pt]
\item \textbf{Harness Tax:} cross-harness ablation evaluating identical \INTELLECT\ weights across \primeagent, Pi, and Claude Code on Terminal-Bench, reporting mean pass rate against cached episode cost (\Cref{fig:harness-pareto}).
\item \textbf{RuneScapeBench:} mean 30-minute open-world log-skill progression score.
\item \textbf{FutureSim:} mean time-weighted Brier Skill across 20 date-gated forecasting markets.
\item \textbf{GameDevBench:} mean pass rate (\%) across 333 multi-file Godot application engineering tasks. GameDevBench is evaluated on text-only tasks.
\end{itemize}

\subsection{Theoretical Inference Cost and Panel Coverage}
\label{app:evals-pareto}

\Cref{fig:benchmarks-pareto} uses different sets of benchmarks for the two axes. The score axis shows the unweighted mean over all benchmarks in each panel: 14 overall, five for Coding, and seven for Knowledge Work (\Cref{subsec:eval-setup}). The cost axis uses only suites with full token counts.

For each model $m$ and full-token suite $b$, theoretical per-episode inference cost is $c_{\text{ep}}(m, b) = (0.25\,N_{\text{in}}(m, b) + N_{\text{out}}(m, b)) \times P_{\text{active}}(m) \times \alpha(m)$ (\Cref{subsec:eval-setup}), aggregated by geometric mean across each panel's full-token suites:
\begin{itemize}[leftmargin=1.5em,itemsep=2pt,topsep=4pt]
\item \textbf{Overall (10 suites):} DeepSWE 1.1, SWE-sweep, ProgramBench, GameDevBench, AutomationBench v1.0.6, PI-AutomationBench, PI-OfficeQA v2, HLE-Diamond (text only), FutureSim, and RuneScapeBench.
\item \textbf{Coding (4 suites):} DeepSWE 1.1, SWE-sweep, ProgramBench, and GameDevBench.
\item \textbf{Knowledge Work (4 suites):} AutomationBench v1.0.6, PI-AutomationBench, PI-OfficeQA v2, and HLE-Diamond (text only).
\end{itemize}
\Cref{tab:inference-cost-params} lists the architectural parameters used for each model.

\begin{table}[!htb]
\centering
\footnotesize
\caption{\textbf{Architectural parameters for theoretical per-episode inference cost in \Cref{fig:benchmarks-pareto}.} Active parameter counts $P_{\text{active}}$ and attention factors $\alpha$ ($\alpha = 0.65$ for sparse attention, $\alpha = 1.00$ otherwise). Inkling 2 Mini uses $P_{\text{active}} = 5.4\text{B}$ to account for its 3$\times$ looped core.}
\label{tab:inference-cost-params}
\setlength{\tabcolsep}{0pt}
\renewcommand{\arraystretch}{1.12}
\begin{tabular*}{\linewidth}{@{\extracolsep{\fill}}lccc@{}}
\toprule
Model & Active Params ($P_{\text{active}}$) & Attention Factor ($\alpha$) & Attention Architecture \\
\midrule
Inkling 2 Mini & 5.4B & 1.00 & Sliding-window + full GQA \\
\textbf{INTELLECT-4} & \textbf{13B} & \textbf{0.65} & \textbf{Sparse (MLA + DSA/CSA)} \\
DeepSeek-V4-Flash-0731 & 13B & 0.65 & Sparse (MLA + DSA/CSA) \\
Inkling 2 Small & 17B & 1.00 & Sliding-window + full GQA \\
GLM-5.3 Flash & 18B & 0.65 & Sparse (MLA + DSA) \\
Beam 1.0 & 23.4B & 1.00 & Sliding-window + full GQA \\
\bottomrule
\end{tabular*}
\end{table}

\end{document}